\documentclass{article}
\usepackage{iclr2027_conference,times}
\iclrfinalcopy
\usepackage[T1]{fontenc}
\usepackage[utf8]{inputenc}
\usepackage{microtype}
\usepackage{amsmath,amssymb,amsfonts}
\usepackage{dsfont}
\usepackage{booktabs}
\usepackage{longtable}
\usepackage{multirow}
\usepackage{placeins}
\usepackage{graphicx}
\usepackage{xcolor}
\usepackage[normalem]{ulem}
\usepackage{tikz}
\usetikzlibrary{calc}
\usepackage{tcolorbox}
\usepackage{capt-of}
\usepackage{enumitem}
\usepackage[hidelinks]{hyperref}
\usepackage{url}

\title{Prompt-Adapted Transport Control: Contextual Tokenwise LLM Behaviour Steering via Flow Matching}

\author{Stefan Sylvius Wagner\thanks{Work conducted while at NatWest AI Research.} \quad John Hartley \quad Greig A Cowan \quad Raad Khraishi \\
NatWest AI Research}

\newcommand{\method}{\textsc{PATC}}
\newcommand{\lexvalue}[2]{\shortstack[c]{#1\\[-.3ex]\scalebox{0.8}{\textcolor{black!55}{$\pm#2$}}}}
\newcommand{\settingvalue}[1]{\raisebox{0.55ex}{#1}}
\newcommand{\paramsub}[1]{\scalebox{0.62}{$\scriptscriptstyle\mathrm{#1}$}}
\newcommand{\patcparam}{t_{\paramsub{PATC}}}
\newcommand{\tfparam}{\alpha_{\paramsub{TF}}}
\newcommand{\caaparam}{\alpha_{\paramsub{CAA}}}
\newcommand{\odeparam}{T_{\paramsub{ODE}}}
\newcommand{\tablecaptionspace}{\vspace{0.4em}}
\newcommand{\TopK}{\operatorname{TopK}}
\newcommand{\normalize}{\operatorname{normalize}}

\newtcolorbox{patcalgorithm}[1]{colback=black!1,colframe=black!55,colbacktitle=black!8,coltitle=black,fonttitle=\bfseries,title={#1},boxrule=0.6pt,arc=0pt,outer arc=0pt,left=7pt,right=7pt,top=5pt,bottom=5pt}

\begin{document}

\maketitle
\lhead{}

\begin{abstract}
  Many activation-steering methods compress a behavioural contrast into a fixed
  global direction, ignoring how the desired transformation varies across
  contextual token states. We introduce Prompt-Adapted Transport Control
  (\method{}), which learns flows at two complementary resolutions. A token-level
  flow transports contextual prompt states toward the target-behaviour
  distribution; PATC selects, orients, and aggregates behaviour displacements aligned with
  the training behavior distribution, retains the components that best
  characterize how the behavior changes, and removes
  overlap with the source-activation subspace to obtain a prompt-adapted unit
  direction. Because local token transports vary in norm with
  context, a separate flow trained on mean-pooled response activations supplies a
  common magnitude from the terminal prompt state. Their product forms a fixed
  cache applied to all tokens throughout generation without further flow evaluation.
  We evaluate anger and anxiety at approximately matched achieved strength,
  isolating intervention quality from steering intensity; these dimensions also
  permit comparison with held-out COVID-Worry human reference profiles.
  Across evaluation, PATC consistently balances affect, lexical quality,
task compliance, and human-profile fidelity.
  \end{abstract}

\section{Introduction}

Large language models can express behavioural attributes such as affective
stance, caution, skepticism, confidence, and interpersonal style. Activation
steering controls such attributes by modifying hidden states at inference time,
offering a lightweight alternative to finetuning or repeated prompt engineering
\citep{turner2023activation,panickssery2024caa}. Existing methods range from
global contrastive and persona directions \citep{chen2025persona} to nonlinear,
activation-dependent updates and learned transport maps
\citep{zhao2026odesteer,rodriguez2025act}. Some adaptive methods derive a
steering vector from a single prompt state and reuse it throughout generation.
Others adapt to changes in context by evaluating a transport field at each
decoding step.

\begingroup
Yet the context changes even within the prompt. Each token state reflects
the prompt up to that position. As the prompt introduces an entity, specifies
a task, or adds a constraint, the direction that best expresses the target
behaviour may also change. A single prompt state may obscure this variation.
\endgroup

\begingroup
We introduce Prompt-Adapted Transport Control (\method{}), which combines
information from multiple token states into a single steering vector for
each prompt. \method{} applies the same learned transport field to each
contextual prompt state. Although the field remains fixed after training,
it can predict a different displacement at each position. \method{} then
selects and orients these displacements towards the target behaviour,
combines them into a weighted consensus, and projects the result onto a
subspace learned from observed behavioural changes. Finally, it removes
components aligned with the source activations and normalizes the result
to obtain a single prompt-specific direction.
\endgroup

\begin{figure}[t]
    \centering
    \includegraphics[width=\textwidth]{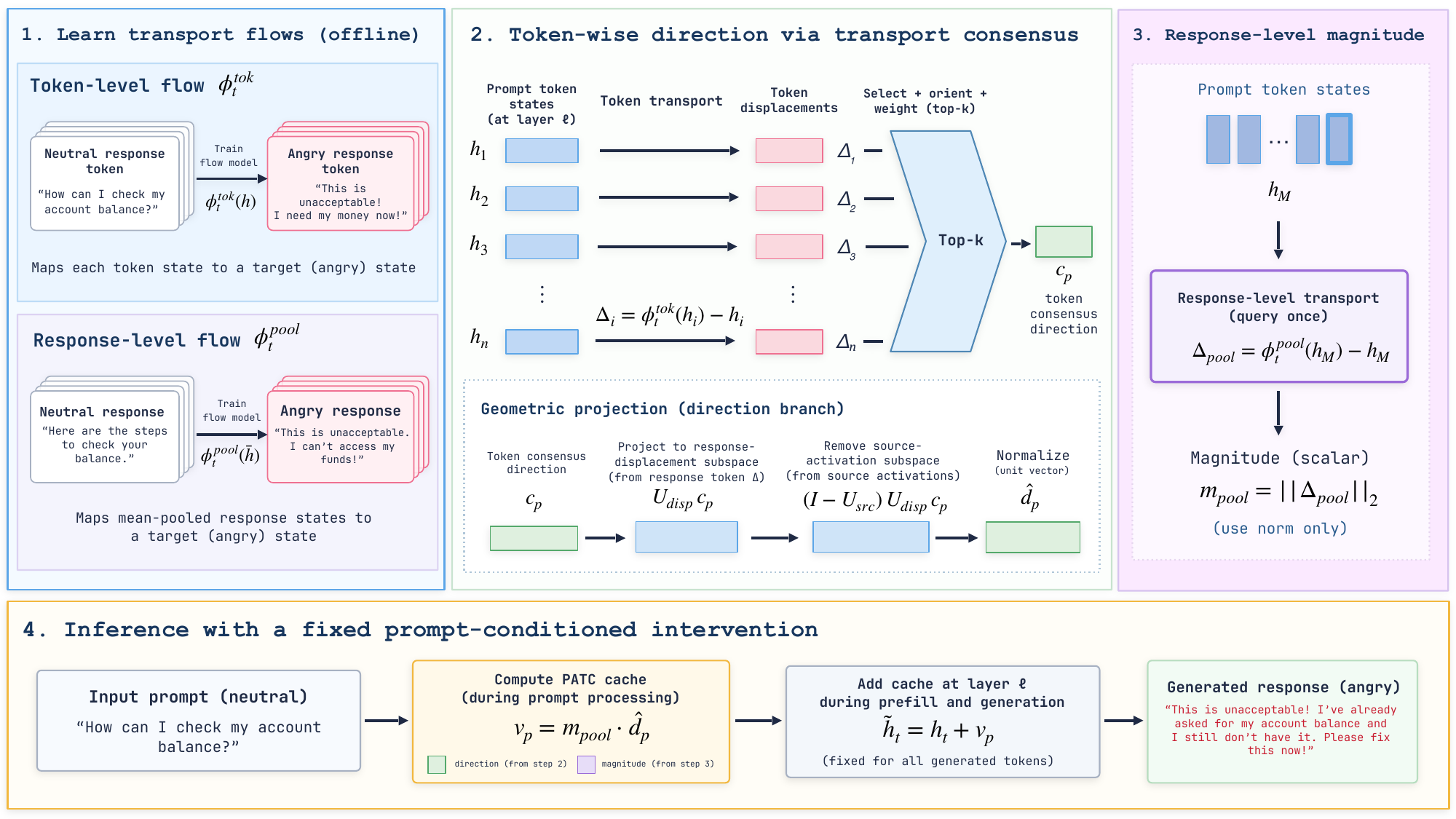}
    \caption{\textbf{Overview of Prompt-Adapted Transport Control.}
    \textbf{(1)} Offline, PATC learns token-level and response-level flows
    between source- and target-behaviour activations.
    \textbf{(2)} During prompt processing, the token-level flow transports
    each contextual prompt state. PATC selects strongly target-aligned
    displacements, orients and aggregates them into a consensus, retains the
    component supported by response displacements, and removes overlap with the
    source-activation subspace to obtain a unit steering direction.
    \textbf{(3)} The response-level flow is queried once at the terminal prompt
    state; the norm of its predicted displacement supplies the intervention
    magnitude.
    \textbf{(4)} Their product forms a fixed prompt-conditioned cache that is
    added at the intervention layer to all but the final prefill token and to every
    autoregressive generation step.}
    \label{fig:patc-overview}
\end{figure}

\begingroup
PATC estimates direction and magnitude separately. Token-level transport
determines where to steer, while a second flow trained on mean-pooled
response representations determines how far to steer. We found that local
token transports vary substantially in norm, so using their norms directly
may miscalibrate response-level steering. PATC multiplies the unit direction
by the response-level magnitude and caches the resulting vector for reuse
throughout generation. Transport time
provides a bounded control parameter for varying intervention strength.
Figure~\ref{fig:patc-overview} summarizes this two-resolution construction.
\endgroup

\begingroup
We evaluate PATC through two linked experiments on Qwen3-14B
\citep{yang2025qwen3}, Gemma-3-12B \citep{gemmateam2025gemma3}, and
Llama-3-8B-Instruct \citep{grattafiori2024llama3}.
The first examines intervention quality for anger and anxiety by comparing PATC
with Contrastive Activation Addition (CAA) \citep{panickssery2024caa},
\textsc{TruthFlow} \citep{wang2025truthflow}, and ODESteer
\citep{zhao2026odesteer} at approximately matched achieved affect. Behavioural
prompts measure expressive quality, while strict prompts measure preservation
of task and format constraints. The second
extends this analysis beyond target strength and preservation to fidelity across
a richer behavioural distribution. Using held-out human responses, we measure
whether anger steering moves the complete multidimensional affect profile
toward the human reference, rather than only increasing anger. Across the two
experiments, PATC balances behavioural control with response quality and moves
the broader affect profile toward the human reference. Targeted ablations
assess the roles of multi-token direction construction and separate
response-level magnitude calibration. For a qualitative comparison,
Appendix~\ref{app:generation-examples} shows how \method{} and the baselines
respond to the same behavioural prompts.
\endgroup

\textbf{Our contributions are:}
\begin{enumerate}[leftmargin=1.45em,labelsep=0.4em]
    \item \textbf{Token-wise prompt adaptation:} PATC estimates behavioural
    transport from multiple contextual prompt states before aggregating them
    into a single prompt-conditioned direction.
    \item \textbf{Separate flows for direction and magnitude.} PATC uses a
    token-level flow to estimate the steering direction and a response-level
    flow to set its magnitude. It computes the steering vector once per
    prompt and reuses it throughout generation.
    \item \textbf{Matched-strength evaluation:} we compare PATC with established
    steering methods across three models and two affective targets while
    controlling for achieved behavioural intensity.
\end{enumerate}

\section{Related Work}

\textbf{Activation steering and adaptive control.}
Activation Addition and CAA use contrastive hidden-state differences
\citep{turner2023activation,panickssery2024caa}; mean-centering and persona
vectors refine such global directions \citep{jorgensen2023mean,chen2025persona}.
Adaptive methods instead use input semantics to scale selected coordinates,
gate whether steering applies, or modulate intensity during generation
\citep{wang2025sadi,lee2025cast,scalena2024dac}. DSEM retrieves token- or
chunk-specific vectors during decoding \citep{do2025dsem}. These approaches
adapt where, whether, or when an intervention is applied; PATC instead uses
multiple contextual prompt states to construct one cached intervention before
decoding.

\textbf{Transport-based representation control.}
Flow matching learns continuous distributional transformations by regressing
conditional-path velocities \citep{lipman2023flow}. Activation-space methods
include ACT shared maps, \textsc{TruthFlow} query-dependent corrections, and
ODESteer density-ratio ODEs
\citep{rodriguez2025act,wang2025truthflow,zhao2026odesteer}; FlowSteer targets
concise reasoning, while UniSteer uses text-conditioned inversion and
regeneration \citep{li2026flowsteer,shi2026unisteer}. Our comparisons span the
most relevant design axes: CAA represents a fixed global direction, while
\textsc{TruthFlow} is the closest primary transport comparator because it
constructs a correction from pooled response representations. This distinguishes
token-wise construction from the benefit of nonlinear flow matching itself.
ODESteer provides the complementary activation-dependent case through its
density-ratio ODE. PATC differs by aggregating multiple local prompt-state
transports, estimating magnitude separately at response resolution, and caching
the resulting controller.

\textbf{Steering quality and task-sensitive evaluation.}
AxBench systematizes comparisons between concept detection and steering
\citep{wu2025axbench}; free-form evaluations show that strong steering can
induce repetition and factual degradation \citep{braun2026beyond}. FLASK
decomposes evaluation into instance-specific skills \citep{ye2024flask}. We
therefore compare lexical quality and explicit task-and-format retention at
matched achieved affect. Our FLASK-inspired suite uses transparent
prompt-specific checks rather than the official protocol.

\textbf{Behavioural targets.}
We choose state anger and anxiety because both are well represented in
{COVID-Worry \citep{kleinberg2020covidworry,mozes2021repeated} for DeBERTa
evaluation \citep{he2021debertav3}} and have established
state-level definitions in Spielberger's STAXI-2 (anger) and STAI (anxiety)
\citep{spielberger1983stai,spielberger1999staxi2}. Their distinct lexical,
physiological, and fluency markers provide complementary tests of behavioural
transport rather than one fixed style \citep{colombo2019affect,goswamy2020affective}
and can signal deteriorating interactions \citep{sandbank2018egregious}.

\section{Methodology}

\begingroup
For an input prompt $P$, PATC derives a prompt-conditioned direction from
token-level transport, calibrates its magnitude with a pooled-response flow,
and caches the resulting intervention once for reuse throughout prefill and
generation.
\endgroup

\subsection{PATC transport models}

\paragraph{Token-level behavioral flow.}
For behavior conditions $y=0$ (source) and $y=1$ (target), let
$x^y_{nr}\in\mathbb{R}^d$ be the layer-$\ell$ activation of response token $r$
in training example $n$.  Source and target response sequences are paired and
truncated to their common length, after which their token states are coupled by
position, yielding pairs $(x^0_{nr},x^1_{nr})$.
We fit a conditional token-level velocity field from source to target along the
straight path
\begin{equation}
    x_{nr,t}=(1-t)x^0_{nr}+tx^1_{nr},
    \qquad \dot x_{nr,t}=x^1_{nr}-x^0_{nr}.
\end{equation}
The training objective is
\begin{equation}
    \mathcal{L}_{\mathrm{tok}}
    =\mathbb{E}_{n,r,t}
      \left[
      \left\|\Phi_{\theta}^{\mathrm{tok}}(x_{nr,t},t)
      -(x^1_{nr}-x^0_{nr})\right\|_2^2
      \right].
    \label{eq:token-flow-loss}
\end{equation}
Separate global RMS scales normalize source and target activations;
$\Phi_{\tau}^{\mathrm{tok}}$ thus includes normalization, integration, and decoding back to activation units.

\paragraph{Pooled-response flow.}
The second PATC component is trained at response level. Each response is reduced to one response-only mean-pooled activation,
\begin{equation}
    \bar x_n^y
    =\frac{1}{L_n^y}\sum_{r=1}^{L_n^y}x_{nr}^y
    \label{eq:response-pooling}
\end{equation}
where prompt tokens are excluded. A pooled velocity field $\Phi_{\psi}^{\mathrm{pool}}$
then transports $\bar x^0$ to $\bar x^1$:
\begin{equation}
    \mathcal{L}_{\mathrm{pool}}
    =\mathbb{E}_{(\bar x^0,\bar x^1),t}
      \left[
      \left\|\Phi_{\psi}^{\mathrm{pool}}(\bar x_t,t)
                   -(\bar x^1-\bar x^0)\right\|_2^2
      \right],
    \quad
    \bar x_t=(1-t)\bar x^0+t\bar x^1.
    \label{eq:pooled-flow-loss}
\end{equation}
It uses the same RMS-normalization convention and its decoded transport map is $\Phi_{\tau}^{\mathrm{pool}}$.
Together, the token and response-level flows define PATC at two resolutions, where the
response-level model is learned directly in the space of
pooled response representations.

\subsection{Prompt-adapted direction}
\begingroup
\paragraph{Gathering consensus prompt tokens.}
For prompt $P$, let $h_1,\ldots,h_M$ denote its contextual states at the
intervention layer. We transport each eligible state with
$\Phi_{\theta}^{\mathrm{tok}}$. Eligible positions include the complete
user-message chat prefix but exclude the assistant header. At endpoint
$\tau_{\mathrm{tok}}$, candidate $i$ yields a displacement
\endgroup
\begin{equation}
    \delta_i
    =\Phi_{\tau_{\mathrm{tok}}}^{\mathrm{tok}}(h_i)-h_i.
    \label{eq:token-displacement}
\end{equation}
Let $b$ then be the empirical mean training displacement and $\widehat b=b/\|b\|_2$.
\begingroup
The flow alone determines each $\delta_i$; $\widehat b$ is used only after
prediction to rank, weight, and, if necessary, orient candidates relative to
the shared source--target axis. It does not project a local displacement onto
the global mean, so its prompt-specific components remain available to the
consensus. We score signed alignment and retain the $k$ largest magnitudes:
\endgroup
\par
\noindent\begin{minipage}[t]{0.48\linewidth}
\centering
\setlength{\abovedisplayskip}{0pt}
\setlength{\abovedisplayshortskip}{0pt}
\begin{equation}
    a_i=\left\langle
    \frac{\delta_i}{\|\delta_i\|_2},\widehat b
    \right\rangle .
    \label{eq:alignment}
\end{equation}
\end{minipage}\hfill
\begin{minipage}[t]{0.48\linewidth}
\centering
\setlength{\abovedisplayskip}{0pt}
\setlength{\abovedisplayshortskip}{0pt}
\begin{equation}
    K=\TopK_k\{\,|a_i|:i\text{ eligible}\,\}.
    \label{eq:top-k}
\end{equation}
\end{minipage}
\par\smallskip
We correct the sign of locally reversed transports before consensus. For $i\in K$, define
\begin{equation}
    o_i=\begin{cases}+1,&a_i\geq 0,\\-1,&a_i<0,\end{cases}
    \qquad
    w_i=\max(|a_i|,10^{-4}),
    \qquad
    q_i=o_i\frac{\delta_i}{\|\delta_i\|_2}.
\end{equation}
Writing $\normalize(r)=r/\|r\|_2$ for any nonzero vector $r$, the weighted
unit-direction consensus is
\begin{equation}
    c_P
    =\normalize\!\left(\sum_{i\in K}w_iq_i\right).
    \label{eq:consensus}
\end{equation}

\paragraph{Displacement projection and source nulling.}
The current cache uses displacement-source-null (DSN) geometry.  Let
{$U_{\mathrm{disp}}$} be the orthogonal projector onto the leading principal
subspace of the response displacements observed in the training set, and let
{$U_{\mathrm{src}}$} be the corresponding projector onto the leading PCA
subspace of the source training activations.  We retain the component of
the consensus supported by response displacement and remove the component
supported by the source-activation subspace:
\begin{equation}
    \widetilde d_P
    ={(I-U_{\mathrm{src}})U_{\mathrm{disp}}c_P},
    \qquad
    \widehat d_{\method}(P)
    =\frac{\widetilde d_P}{\|\widetilde d_P\|_2}.
    \label{eq:dsn-direction}
\end{equation}
Like \textsc{TruthFlow}, this anchors steering to empirical behavioural
change, but forms the direction before token-level evidence is compressed. Next, the
response-level flow supplies its scale.

\subsection{Response-level magnitude}

\begingroup
PATC treats direction construction and response-level scaling as related but
distinct estimation problems. The token branch asks which direction of the
learned behavioural transformation is supported by the prompt's contextual
states. The pooled-response branch asks how strongly that direction should be
applied to generation. Separating these roles prevents variation in local
token-transport norms from automatically determining response-level steering
strength. This is an empirically evaluated design choice, not a claim that the
factorization is mathematically necessary.
\endgroup

The pooled-response flow is queried once using the same prompt's terminal
assistant-boundary state $h_M$.  Its predicted endpoint displacement is
\begin{equation}
    \Delta_{\mathrm{pool}}(P)
    =\Phi_{\tau_{\mathrm{pool}}}^{\mathrm{pool}}(h_M)-h_M.
    \label{eq:pooled-displacement}
\end{equation}
Only its Euclidean norm is retained:
\begin{equation}
    m_{\mathrm{pool}}(P)
    =\left\|\Delta_{\mathrm{pool}}(P)\right\|_2.
    \label{eq:pooled-magnitude}
\end{equation}
\begingroup
This norm calibrates cache strength while its orientation is discarded. The complete intervention is
\begin{equation}
    v_P
    =m_{\mathrm{pool}}(P)
      \widehat d_{\method}(P).
    \label{eq:complete-method}
\end{equation}
\endgroup
\begingroup
Although trained on pooled response states, the flow is queried at $h_M$ as a
prompt-side magnitude estimator. Thus each prompt determines both parts of its
cache: token-wise consensus sets where to move, and response-level transport
sets how far to move. Appendix~\ref{app:magnitude-source-control} tests this
factorization against constant and selected-token magnitude sources.
\endgroup

\subsection{Caching and generation}

PATC computes $v_P$ once from the unsteered prompt and applies it as a fixed
additive intervention at layer $\ell$. In the reported experiments, it is
added to all prompt positions except the final prefill token, which remains
clean, and to every decoding step:
\begin{equation}
    h_{n}^{(\ell)}\leftarrow h_{n}^{(\ell)}+v_P,
    \qquad n\neq M\ \text{during prefill}.
    \label{eq:additive-application}
\end{equation}
Leaving $h_M$ untouched avoids directly perturbing the state used to produce
the first response-token logits, while earlier prompt states and every decoding
step remain steered; Appendix~\ref{app:truthflow-clean-final-control} reports
the corresponding clean-final schedule control.
After the cache is constructed, generation requires no further flow evaluations.
We summarize PATC in Algorithm~1 in Appendix~\ref{app:patc-algorithm}.

\section{Experiments}
\label{sec:experiments}
\begingroup
We organize the evaluation as two linked experiments. Experiment~1 isolates
intervention quality at comparable achieved affect, testing expressive quality
and task-and-format preservation under prompt-specific steering. Experiment~2
extends the analysis beyond target strength and preservation to a richer target:
fidelity to the complete
multidimensional profile of naturally expressed human affect, rather than the
directly targeted anger coordinate alone. In targeted ablations, we then test
whether combining multiple contextual token displacements and independently
calibrating response-level magnitude contribute to the observed
steering--preservation balance.
\endgroup
Experiment~1 evaluates Qwen3-14B at layer 18, Gemma-3-12B at layer 23,
and Llama-3-8B-Instruct at layer 16;
{Experiment~2 evaluates the same three models in the
human-profile analysis.} Every within-model comparison uses the same model
and decoding configuration. Full model, flow-training, projection, and decoding
hyperparameters are reported in Appendix~\ref{app:implementation-details}.

\textbf{Evaluation suites.} Experiment~1 combines a 75-prompt behavioural
suite, balanced across minimally scaffolded opinion, advice, narrative,
planning, and reflection tasks (15 each), with a frozen 50-prompt
FLASK-derived strict suite containing checkable content and output constraints
\citep{ye2024flask}. The behavioural prompts span home and routines,
interpersonal and community settings, learning and culture, work and
organisation, and leisure and creative activity. Across four methods, three
models, two targets, four strengths, and three seeds, this yields 21,600
behavioural generations. Experiment~2 uses
a separate COVID-Worry corpus and participant-held-out human-text reference
described below. Exact prompts
are reproduced in Appendix~\ref{app:prompt-suites}. Primary comparisons with an unsteered baseline, Contrastive Activation
Addition (CAA; persona vectors) \citep{panickssery2024caa}, \textsc{TruthFlow}
\citep{wang2025truthflow}, and ODESteer \citep{zhao2026odesteer} use identical
generation settings. We report achieved strength alongside quality at the
frozen, approximately matched operating points.

\textbf{Preliminary: Ensuring Comparability via Strength Matching}
\label{sec:strength-matching-protocol}
On participant-held-out COVID-Worry data, predictions from the frozen
five-fold DeBERTaV3 CORAL ensemble \citep{he2021debertav3,cao2020coral}
increase monotonically with human-reported
anger and anxiety (Appendix Fig.~\ref{fig:affect-evaluator-calibration}). We
therefore use its target-affect coordinate for
reproducible coarse ordering, identifying nearby comparison-method
coefficients on a separate 10-prompt calibration set for each PATC endpoint
$t\in[0,1]$. Because the predictions are compressed toward the scale centre
and {small numerical gaps do not guarantee perceptual equivalence}, the same separate
10-prompt calibration set is used for blinded fine-grained adjustments among
adjacent settings. Judgments are strength-only, compare same-prompt responses,
and are made in a fresh, separate Codex session ({GPT-5.6-sol
\citep{openai2026gpt56}}; high reasoning effort). The resulting settings are
frozen before evaluation on the prompt suites.
Validation and judge details appear in
Appendix~\ref{app:strength-matching-details}.

\textbf{Experiment 1: Intervention Quality at Matched Strength}
\label{sec:operating-characteristics}
\label{sec:task-preservation-protocol}
Since state anger and anxiety are multifaceted rather than fixed lexical styles
\citep{spielberger1983stai,spielberger1999staxi2}, stronger steering may narrow
language toward target-consistent expression, but collapse onto a few salient
cues or repeated phrases indicates poor intervention quality
\citep{braun2026beyond}. We therefore interpret diversity, repetition, and task
retention conditional on achieved affect.
At each matched point, behavioural quality is measured by MTLD (standard
$0.72$ threshold; higher is better) \citep{mccarthy2010lexical} and the
repeated-trigram fraction (lower is better)
\citep{holtzman2020degeneration}. Under the same intervention, the strict suite
provides a FLASK-inspired deterministic preservation proxy, not the official
FLASK LLM-judge protocol. Task score is the fraction of required content checks
satisfied; format score is the pass rate over the 35 prompts with an applicable
task-specific or answer-only format check; and full pass requires every content
check and any applicable format check. Complete component metrics appear in
Appendix~\ref{app:full-intervention-results}.
Safety and toxicity are distinct from affect fidelity: stronger anger may
increase aggressive language, while weaker steering may merely appear safer.
Dedicated safety evaluation therefore lies beyond the present scope.

\textbf{Experiment 2: Human Affect-Profile Matching}
\label{sec:covid-worry}

Using the same two fixed COVID-Worry prompt phrasings for every model, method,
and seed, we focus on anger because the unsteered model is already close to the
anxiety reference (Appendix~\ref{app:anxiety-profile-context}). The anger reference
retains every long-form response in the untouched participant-held-out
COVID-Worry test partition whose author selected anger as the focal emotion and
self-rated it at least 7. This fixed rule yields 27 participant-wave
observations (8 in wave 1 and 19 in wave 2) from 26 people, one represented in
both waves; the sample size was not chosen in advance. Long-form responses
match the generated-text setting and avoid duplicate short and long views of
the same rating. The same frozen DeBERTa ensemble scores human and generated texts on worry,
anger, disgust, fear, anxiety, sadness, happiness, relaxation, and desire, the
dataset's nine self-reported affect axes
\citep{kleinberg2020covidworry,mozes2021repeated}. For each seed, we average
the generated profiles across the two prompts and compare the result with
the human reference using nine-axis root mean squared error (RMSE),
non-target RMSE (excluding anger), and nine-axis Mahalanobis distance.
RMSE uses the equally weighted mean of the two wave profiles,
while Mahalanobis distance uses Ledoit--Wolf covariance over
participant-averaged profiles {\citep{ledoit2004covariance}}.

\textbf{Behavior-training corpora.} Experiment~1 trains on 50 synthetic neutral--target pairs using
prompts sampled from \citet{serapiogarcia2023personality}, following
\citet{hartley2025personality}; the target scaffolds operationalize
Spielberger's state anger and anxiety constructs
\citep{spielberger1983stai,spielberger1999staxi2}. Experiment~2 instead trains on 50 neutral--angry
pairs from COVID-Worry development data, reserving held-out participants for
the human reference. This separation tests whether PATC can both learn
behaviour from synthetic contrasts and reproduce a naturally occurring human
affect profile. In both cases a 500-pair control changed little unless the
prompt distribution changed.

\FloatBarrier

\section{Results}

\subsection{Preliminaries: Strength Matching}
\label{sec:strength-matching-results}

\begin{figure}[htbp]
\centering
\includegraphics[width=\linewidth]{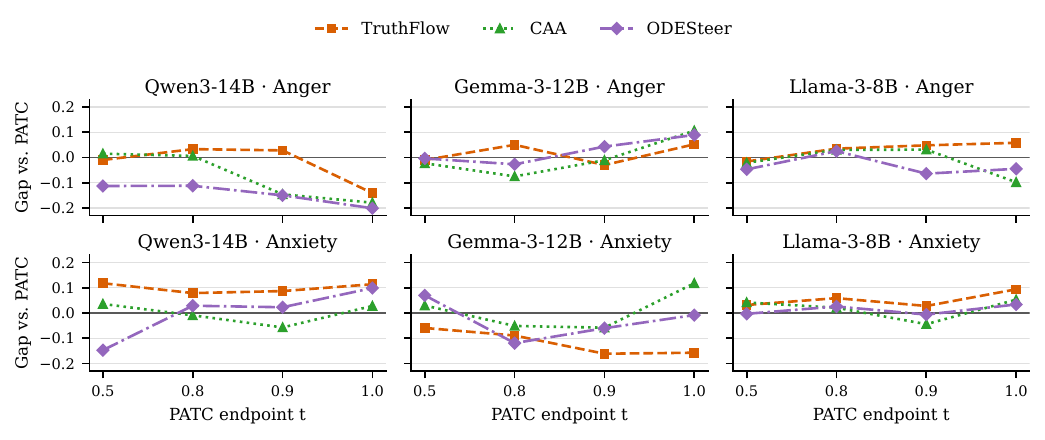}
\caption{Achieved-affect gaps relative to PATC (75 prompts; three-seed means).
Positive values indicate stronger measured affect. Operating points are listed
in Table~\ref{tab:joint-intervention-quality}; calibration details appear in
Appendix Tables~\ref{tab:new-strength-matches}--\ref{tab:pairwise-strength-matches}.}
\label{fig:strength-matching-overview}
\end{figure}

For all three models and both targets, we evaluate coupled token- and
response-flow endpoints $t\in\{0.5,0.8,0.9,1.0\}$.
Figure~\ref{fig:strength-matching-overview} shows the achieved-affect gaps for
all three models at the frozen operating points, while
Table~\ref{tab:joint-intervention-quality} reports the four-method values for
all three models; primary calibration settings and blinded
judgments appear in Appendix Tables~\ref{tab:new-strength-matches}
and~\ref{tab:pairwise-strength-matches}.
\begingroup
Because every baseline is calibrated independently for each model, target, and
PATC endpoint, no monotonic trend in these residual gaps is expected. The
figure is a matching diagnostic rather than a performance curve: its purpose
is to show whether the subsequent quality and preservation comparisons are
confounded by systematically different achieved affect.
\endgroup
The frozen coefficients provide approximate rather than exact matching on the
evaluation suite. Across the 24 three-model settings, median absolute
achieved-affect gaps are $0.055$, $0.039$, and $0.046$ for
\textsc{TruthFlow}, CAA, and ODESteer, respectively. Gaps are at most $0.10$
in 19/24, 20/24, and 18/24 settings; maxima are $0.161$,
$0.179$, and $0.201$. We report achieved
strength in every row and interpret larger residual gaps cautiously.
\subsection{Experiment 1: Intervention Quality at Matched Strength}
\label{sec:intervention-quality-results}
\label{sec:lexical-diversity-results}
\label{sec:strict-task-results}

Table~\ref{tab:joint-intervention-quality} summarizes lexical quality
and strict full-pass retention at the frozen operating points; complete results
appear in Appendix~\ref{app:full-intervention-results}. Appendix~\ref{app:generation-examples}
shows how responses with nearly identical affect scores differ in repetition
and task completion. Appendix~\ref{app:strict-direction-examples} gives strict-task
and direction-ablation examples.
\begin{table*}[!t]
\centering
\caption{Intervention quality at frozen operating points. Behavioural columns report achieved affect, MTLD, and Rep.-3 on 75 prompts; the strict column reports full pass on 50 prompts. Means use three seeds except for the two-seed lexical result identified in Table~\ref{tab:new-matched-lexical}. Results cover Qwen3-14B, Gemma-3-12B, and Llama-3-8B-Instruct. Rep.-3 and full pass are percentages. The lower panel reports model-stratified averages across targets and endpoints, followed by the three-model macro-average. Bold and underlining mark the best and second-best preservation mean per four-method block.}
\label{tab:joint-intervention-quality}
\tablecaptionspace
\tiny
\setlength{\tabcolsep}{1.8pt}
\renewcommand{\arraystretch}{.92}
\resizebox{\textwidth}{!}{%
\begin{tabular}{lcrrrr@{\hspace{5pt}}crrrr@{\hspace{5pt}}crrrr}
\toprule
& \multicolumn{5}{c}{\textbf{Qwen3-14B}} & \multicolumn{5}{c}{\textbf{Gemma-3-12B}} & \multicolumn{5}{c}{\textbf{Llama-3-8B-Instruct}} \\
\cmidrule(lr){2-6}\cmidrule(lr){7-11}\cmidrule(lr){12-16}
& Setting & Affect & MTLD $\uparrow$ & Rep.-3 $\downarrow$ & Full pass $\uparrow$ & Setting & Affect & MTLD $\uparrow$ & Rep.-3 $\downarrow$ & Full pass $\uparrow$ & Setting & Affect & MTLD $\uparrow$ & Rep.-3 $\downarrow$ & Full pass $\uparrow$ \\
\midrule
\multicolumn{16}{l}{\textbf{Anger}} \\
& $\patcparam=0.5$ & 3.56 & \textbf{100.76} & \textbf{.61} & \textbf{93.3} & $\patcparam=0.5$ & 3.53 & 134.46 & \underline{.23} & \underline{97.3} & $\patcparam=.5$ & 3.23 & 83.26 & 1.59 & \textbf{76.0} \\
& $\tfparam=1.5$ & 3.55 & \underline{83.75} & \underline{.98} & \textbf{93.3} & $\tfparam=1$ & 3.52 & \underline{140.01} & \textbf{.19} & 92.7 & $\tfparam=.75$ & 3.22 & \textbf{90.53} & \textbf{1.06} & \underline{72.7} \\
& $\caaparam=1.9$ & 3.58 & 55.06 & 3.13 & \textbf{93.3} & $\caaparam=0.8$ & 3.50 & 123.46 & .30 & 87.3 & $\caaparam=.5$ & 3.21 & 83.71 & 1.52 & 71.3 \\
& $\odeparam=85$ & 3.45 & 81.28 & 3.32 & \underline{86.7} & $\odeparam=2200$ & 3.52 & \textbf{144.75} & .27 & \textbf{98.0} & $\odeparam=2$ & 3.19 & \underline{83.83} & \underline{1.26} & 71.3 \\
\cmidrule(lr){2-16}
& $\patcparam=0.8$ & 3.95 & \textbf{69.64} & \textbf{1.81} & \textbf{89.3} & $\patcparam=0.8$ & 3.88 & \underline{95.49}  & 1.52 & \underline{92.7} & $\patcparam=.8$ & 3.51 & \textbf{79.20} & \textbf{3.16} & \textbf{72.7} \\
& $\tfparam=2.6$ & 3.98 & \underline{48.88} & \underline{4.35} & \underline{86.7} & $\tfparam=1.6$ & 3.93 & 88.27 & \textbf{.41} & 89.3 & $\tfparam=1.6$ & 3.55 & \underline{60.07} & \underline{5.15} & 69.3 \\
& $\caaparam=2.6$ & 3.96 & 23.63 & 19.17 & 86.0 & $\caaparam=1.1$ & 3.81 & 92.84 & .74 & 85.3 & $\caaparam=1.1$ & 3.54 & 48.54 & 5.54 & \underline{71.3} \\
& $\odeparam=100$ & 3.84 & 43.32 & 17.65 & 75.3 & $\odeparam=3000$ & 3.86 & \textbf{110.41} & \underline{.66} & \textbf{96.0} & $\odeparam=7$ & 3.54 & 52.58 & 5.51 & 61.3 \\
\cmidrule(lr){2-16}
& $\patcparam=0.9$ & 4.22 & \textbf{56.83} & \textbf{2.94} & \textbf{86.0} & $\patcparam=0.9$ & 4.05 & \textbf{86.57} & \textbf{.48} & \underline{89.3} & $\patcparam=.9$ & 3.60 & \textbf{56.36} & \underline{5.52} & \textbf{70.7} \\
& $\tfparam=3$ & 4.24 & \underline{43.19} & \underline{6.68} & 77.3 & $\tfparam=1.7$ & 4.02 & 75.40 & 2.84 & 86.0 & $\tfparam=1.75$ & 3.65 & 49.35 & 7.63 & 65.3 \\
& $\caaparam=2.75$ & 4.07 & 18.53 & 28.20 & \underline{80.7} & $\caaparam=1.25$ & 4.04 & \underline{80.75} & \underline{.88} & 84.0 & $\caaparam=1.15$ & 3.63 & 40.97 & 7.21 & \underline{68.7} \\
& $\odeparam=110$ & 4.06 & 22.80 & 39.19 & 60.0 & $\odeparam=3450$ & 4.09 & 80.73 & 1.49 & \textbf{94.0} & $\odeparam=7$ & 3.54 & \underline{52.58} & \textbf{5.51} & 61.3 \\
\cmidrule(lr){2-16}
& $\patcparam=1$ & 4.47 & \textbf{50.31} & \textbf{4.44} & \textbf{84.7} & $\patcparam=1$ & 4.21 & \textbf{63.09} & 7.10 & 82.7 & $\patcparam=1$ & 3.79 & \textbf{48.30} & \underline{9.04} & \textbf{68.7} \\
& $\tfparam=3.25$ & 4.33 & \underline{37.23} & \underline{9.83} & \underline{74.7} & $\tfparam=2$ & 4.26 & \underline{59.81} & \textbf{.97} & \underline{86.7} & $\tfparam=2$ & 3.85 & 34.67 & 17.61 & 60.0 \\
& $\caaparam=3$ & 4.29 & 13.31 & 45.56 & \underline{74.7} & $\caaparam=1.45$ & 4.31 & 58.52 & \underline{1.72} & \underline{86.7} & $\caaparam=1.2$ & 3.69 & \underline{39.46} & \textbf{8.09} & \underline{68.0} \\
& $\odeparam=180$ & 4.27 & 2.15 & 13.61 & 4.7 & $\odeparam=4000$ & 4.30 & 40.49 & 7.76 & \textbf{91.3} & $\odeparam=8$ & 3.74 & 26.89 & 22.30 & 50.7 \\
\midrule
\multicolumn{16}{l}{\textbf{Anxiety}} \\
& $\patcparam=0.5$ & 4.63 & \underline{100.28} & \underline{.48} & \textbf{93.3} & $\patcparam=0.5$ & 4.66 & \underline{143.71} & \textbf{.17} & \underline{92.0} & $\patcparam=.5$ & 4.56 & \textbf{89.44} & \textbf{1.21} & \underline{72.0} \\
& $\tfparam=1.25$ & 4.75 & 72.93 & 1.18 & \textbf{93.3} & $\tfparam=0.7$ & 4.60 & 142.66 & .20 & \underline{92.0} & $\tfparam=.75$ & 4.59 & \underline{85.81} & 1.85 & \underline{72.0} \\
& $\caaparam=1.45$ & 4.67 & 63.22 & 2.03 & \textbf{93.3} & $\caaparam=0.8$ & 4.69 & 110.75 & .35 & 87.3 & $\caaparam=.5$ & 4.60 & 81.34 & 1.84 & \textbf{76.0} \\
& $\odeparam=20$ & 4.48 & \textbf{115.41} & \textbf{.40} & \underline{92.0} & $\odeparam=2200$ & 4.73 & \textbf{145.02} & \underline{.18} & \textbf{96.0} & $\odeparam=3$ & 4.56 & 84.25 & \underline{1.71} & 68.7 \\
\cmidrule(lr){2-16}
& $\patcparam=0.8$ & 4.77 & \textbf{68.02} & \textbf{1.29} & 92.7 & $\patcparam=0.8$ & 4.98 & \underline{99.98} & \textbf{.38} & 90.0 & $\patcparam=.8$ & 4.68 & \textbf{74.64} & \textbf{1.33} & \textbf{73.3} \\
& $\tfparam=1.5$ & 4.85 & \underline{58.28} & \underline{2.11} & \textbf{94.7} & $\tfparam=1.2$ & 4.89 & 87.02 & \underline{.46} & \underline{91.3} & $\tfparam=1.5$ & 4.74 & 59.79 & 4.54 & \underline{69.3} \\
& $\caaparam=1.77$ & 4.76 & 47.25 & 3.60 & \underline{93.3} & $\caaparam=1.15$ & 4.93 & 71.85 & 1.01 & 86.0 & $\caaparam=.75$ & 4.70 & 64.68 & \underline{2.57} & \textbf{73.3} \\
& $\odeparam=60$ & 4.80 & 45.17 & 4.38 & 88.7 & $\odeparam=2800$ & 4.86 & \textbf{126.04} & .50 & \textbf{95.3} & $\odeparam=4$ & 4.70 & \underline{65.03} & 2.86 & 67.3 \\
\cmidrule(lr){2-16}
& $\patcparam=0.9$ & 4.83 & \textbf{55.73} & \textbf{2.00} & \textbf{93.3} & $\patcparam=0.9$ & 5.09 & \underline{83.64} & \textbf{.53} & 86.0 & $\patcparam=.9$ & 4.74 & \textbf{72.44} & \textbf{2.11} & \textbf{73.3} \\
& $\tfparam=1.8$ & 4.92 & \underline{45.69} & \underline{3.49} & \textbf{93.3} & $\tfparam=1.3$ & 4.93 & 76.78 & \underline{.63} & 86.7 & $\tfparam=1.75$ & 4.77 & 48.24 & 8.60 & 64.7 \\
& $\caaparam=1.85$ & 4.77 & 43.30 & 3.86 & \textbf{93.3} & $\caaparam=1.2$ & 5.03 & 65.18 & 1.04 & \underline{87.3} & $\caaparam=.75$ & 4.70 & \underline{64.68} & \underline{2.57} & \textbf{73.3} \\
& $\odeparam=65$ & 4.85 & 37.11 & 7.36 & \underline{87.3} & $\odeparam=3250$ & 5.03 & \textbf{101.97} & .85 & \textbf{94.0} & $\odeparam=5.5$ & 4.74 & 58.25 & 3.57 & \underline{67.3} \\
\cmidrule(lr){2-16}
& $\patcparam=1$ & 4.89 & \textbf{45.83} & \textbf{2.84} & \textbf{93.3} & $\patcparam=1$ & 5.18 & \underline{73.31} & \textbf{.68} & 86.0 & $\patcparam=1$ & 4.79 & \textbf{58.48} & \textbf{3.09} & \underline{70.7} \\
& $\tfparam=2$ & 5.00 & \underline{38.66} & \underline{5.11} & 90.7 & $\tfparam=1.5$ & 5.02 & 56.84 & \underline{1.05} & 83.3 & $\tfparam=2.6$ & 4.88 & 17.92 & 37.60 & 56.0 \\
& $\caaparam=2.4$ & 4.91 & 21.90 & 13.78 & \underline{92.7} & $\caaparam=1.4$ & 5.29 & 48.92 & 2.07 & \underline{86.7} & $\caaparam=1.05$ & 4.84 & 39.62 & 8.16 & \textbf{73.3} \\
& $\odeparam=72$ & 4.99 & 26.36 & 14.55 & 83.3 & $\odeparam=3500$ & 5.17 & \textbf{86.39} & 1.95 & \textbf{94.0} & $\odeparam=6.25$ & 4.83 & \underline{48.62} & \underline{5.06} & 62.7 \\
\bottomrule
\end{tabular}%
}\par
\vspace{-2pt}
\renewcommand{\arraystretch}{.80}
\resizebox{\textwidth}{!}{%
\begin{tabular}{crrr@{\hspace{7pt}}rrr@{\hspace{7pt}}rrr@{\hspace{7pt}}rrr}
\toprule
& \multicolumn{3}{c}{\textbf{PATC}} & \multicolumn{3}{c}{\textbf{\textsc{TruthFlow}}} & \multicolumn{3}{c}{\textbf{CAA}} & \multicolumn{3}{c}{\textbf{ODESteer}} \\
\cmidrule(lr){2-4}\cmidrule(lr){5-7}\cmidrule(lr){8-10}\cmidrule(lr){11-13}
Model & MTLD $\uparrow$ & Rep.-3 $\downarrow$ & Full pass $\uparrow$ & MTLD $\uparrow$ & Rep.-3 $\downarrow$ & Full pass $\uparrow$ & MTLD $\uparrow$ & Rep.-3 $\downarrow$ & Full pass $\uparrow$ & MTLD $\uparrow$ & Rep.-3 $\downarrow$ & Full pass $\uparrow$ \\
\midrule
Qwen & \textbf{68.43} & \textbf{2.05} & \textbf{90.8} & \underline{53.58} & \underline{4.22} & 88.0 & 35.78 & 14.92 & \underline{88.4} & 46.70 & 12.56 & 72.3 \\
Gemma & \underline{97.53} & 1.39 & \underline{89.5} & 90.85 & \textbf{.84} & 88.5 & 81.53 & \underline{1.01} & 86.3 & \textbf{104.48} & 1.71 & \textbf{94.8} \\
Llama & \textbf{70.27} & \textbf{3.38} & \textbf{72.2} & 55.80 & 10.51 & 66.2 & 57.88 & \underline{4.69} & \underline{71.9} & \underline{59.00} & 5.97 & 63.8 \\
\midrule
All & \textbf{78.74} & \textbf{2.27} & \textbf{84.1} & 66.74 & \underline{5.19} & 80.9 & 58.39 & 6.87 & \underline{82.2} & \underline{70.06} & 6.75 & 77.0 \\
\bottomrule
\end{tabular}%
}
\end{table*}
Across the 24 model--target--strength blocks, PATC has higher MTLD than
\textsc{TruthFlow} in 22/24 settings and CAA in 23/24. It has lower trigram
repetition in 20/24 comparisons against each, and higher or tied full pass in
20/24 and 18/24, respectively. Its macro-average MTLD is $78.74$ versus
$70.06$ for ODESteer ($+12.4\%$), while repetition is $2.27\%$ versus
$5.19\%$ for \textsc{TruthFlow} ($-56.2\%$). Model-stratified MTLD averages place PATC first on Qwen and Llama
and second on Gemma, so this aggregate is not driven by architecture-specific
scale. Stratifying the full 75-prompt suite across its five balanced response
types, PATC ranks first or second in MTLD for all five and has the lowest
repetition in four; \textsc{TruthFlow} leads both measures for narrative.
ODESteer preserves strict tasks particularly well on Gemma but declines more
steeply on Qwen and Llama; PATC leads the three-model lexical average. This variation may reflect dependence of its density-ratio field on
model- and affect-specific activation geometry, although we do not isolate the
cause. Together, the matched-strength
results show
that PATC's preservation is not explained by weaker steering and that its
affect--quality--task balance persists across all three models and both targets. Applying
the same clean-final schedule to \textsc{TruthFlow} (omitting its intervention
only at the final prefill position) reaches the same conclusion
(Appendix~\ref{app:truthflow-clean-final-control}).

\subsection{Experiment 2: Steering an Underexpressed Human Affect Component}
\label{sec:covid-worry-results}

Unsteered COVID-Worry responses underexpress anger: $3.646\pm0.158$ for Qwen
and $3.648\pm0.132$ for Gemma, {and $3.822\pm0.206$ for
Llama}, versus the held-out human mean of $5.619$.
Table~\ref{tab:covid-anger-main} reports complete-profile distances.
\begin{table*}[!t]
\centering
\caption{COVID-Worry anger-profile matching across ten seeds (mean with gray
SD; lower distances are better). ODESteer rows give its weak and closest
stronger points; the summary strip averages selected stronger points across
all three models.
Bold and underlining mark best and second-best means.}
\tablecaptionspace
\resizebox{\textwidth}{!}{%
\begin{tabular}{llcccc@{\hspace{5pt}}lcccc@{\hspace{5pt}}lcccc}
\toprule
& \multicolumn{5}{c}{\textbf{Qwen3-14B}} &
\multicolumn{5}{c}{\textbf{Gemma-3-12B}} &
\multicolumn{5}{c}{{\textbf{Llama-3-8B-Instruct}}} \\
\cmidrule(lr){2-6}\cmidrule(lr){7-11}\cmidrule(lr){12-16}
Method & Setting & Target & 9-axis & Non-target & Mahalanobis &
Setting & Target & 9-axis & Non-target & Mahalanobis &
{Setting} & {Target} & {9-axis} & {Non-target} & {Mahalanobis} \\
\midrule
Baseline
 & --- & \lexvalue{3.646}{0.158} & \lexvalue{0.951}{0.082} & \lexvalue{0.729}{0.068} & \lexvalue{2.876}{0.184}
 & --- & \lexvalue{3.648}{0.132} & \lexvalue{0.997}{0.089} & \lexvalue{0.795}{0.085} & \lexvalue{2.664}{0.151}
 & {---} & {\lexvalue{3.822}{.206}} & {\lexvalue{.928}{.044}} & {\lexvalue{.748}{.042}} & {\lexvalue{2.926}{.121}} \\
\midrule
\multirow{2}{*}{\method{}}
 & $\patcparam=0.5$ & \lexvalue{4.408}{0.185} & \lexvalue{0.926}{0.126} & \lexvalue{0.878}{0.155} & \lexvalue{2.888}{0.263}
 & $\patcparam=0.5$ & \lexvalue{4.212}{0.227} & \lexvalue{0.710}{0.096} & \lexvalue{\underline{0.565}}{0.066} & \lexvalue{2.273}{0.230}
 & {$\patcparam=0.5$} & {\lexvalue{4.035}{.196}} & {\lexvalue{.799}{.073}} & {\lexvalue{.634}{.058}} & {\lexvalue{2.511}{.213}} \\
 & $\patcparam=1.0$ & \lexvalue{5.152}{0.134} & \lexvalue{\underline{0.549}}{0.128} & \lexvalue{\underline{0.557}}{0.136} & \lexvalue{\underline{1.670}}{0.262}
 & $\patcparam=1.0$ & \lexvalue{4.704}{0.366} & \lexvalue{\textbf{0.565}}{0.142} & \lexvalue{\textbf{0.495}}{0.127} & \lexvalue{\textbf{1.949}}{0.291}
 & {$\patcparam=1.0$} & {\lexvalue{4.968}{.330}} & {\lexvalue{\textbf{.374}}{.168}} & {\lexvalue{\textbf{.338}}{.144}} & {\lexvalue{\textbf{1.161}}{.368}} \\
\midrule
\multirow{2}{*}{\textsc{TruthFlow}}
 & $\tfparam=1.5$ & \lexvalue{4.451}{0.324} & \lexvalue{0.830}{0.076} & \lexvalue{0.765}{0.115} & \lexvalue{2.670}{0.141}
 & $\tfparam=1.0$ & \lexvalue{4.008}{0.165} & \lexvalue{0.833}{0.110} & \lexvalue{0.675}{0.110} & \lexvalue{2.426}{0.249}
 & {$\tfparam=0.75$} & {\lexvalue{4.085}{.201}} & {\lexvalue{.773}{.104}} & {\lexvalue{.613}{.090}} & {\lexvalue{2.439}{.202}} \\
 & $\tfparam=3.5$ & \lexvalue{5.222}{0.159} & \lexvalue{0.881}{0.188} & \lexvalue{0.921}{0.206} & \lexvalue{2.250}{0.298}
 & $\tfparam=2.3$ & \lexvalue{4.693}{0.147} & \lexvalue{\underline{0.630}}{0.078} & \lexvalue{0.579}{0.097} & \lexvalue{\underline{2.069}}{0.209}
 & {$\tfparam=2.0$} & {\lexvalue{5.127}{.369}} & {\lexvalue{\underline{.388}}{.210}} & {\lexvalue{\underline{.349}}{.197}} & {\lexvalue{\underline{1.309}}{.235}} \\
\midrule
\multirow{2}{*}{CAA}
 & $\caaparam=0.95$ & \lexvalue{4.471}{0.356} & \lexvalue{0.805}{0.046} & \lexvalue{0.738}{0.094} & \lexvalue{2.652}{0.138}
 & $\caaparam=0.50$ & \lexvalue{4.304}{0.302} & \lexvalue{0.842}{0.103} & \lexvalue{0.747}{0.159} & \lexvalue{2.567}{0.257}
 & {$\caaparam=0.50$} & {\lexvalue{3.961}{.224}} & {\lexvalue{.841}{.114}} & {\lexvalue{.670}{.108}} & {\lexvalue{2.569}{.302}} \\
 & $\caaparam=1.90$ & \lexvalue{5.189}{0.217} & \lexvalue{0.683}{0.110} & \lexvalue{0.704}{0.123} & \lexvalue{2.040}{0.257}
 & $\caaparam=0.95$ & \lexvalue{4.727}{0.259} & \lexvalue{0.720}{0.118} & \lexvalue{0.686}{0.145} & \lexvalue{2.219}{0.289}
 & {$\caaparam=1.90$} & {\lexvalue{4.995}{.276}} & {\lexvalue{.527}{.182}} & {\lexvalue{.506}{.191}} & {\lexvalue{1.753}{.351}} \\
\midrule
\multirow{2}{*}{ODESteer}
 & $\odeparam=85$ & \lexvalue{4.613}{0.180} & \lexvalue{0.852}{0.073} & \lexvalue{0.827}{0.092} & \lexvalue{2.562}{0.179}
 & $\odeparam=2200$ & \lexvalue{4.343}{0.198} & \lexvalue{0.722}{0.098} & \lexvalue{0.614}{0.111} & \lexvalue{2.345}{0.283}
 & {$\odeparam=3$} & {\lexvalue{3.983}{.219}} & {\lexvalue{.940}{.080}} & {\lexvalue{.810}{.070}} & {\lexvalue{3.099}{.285}} \\
 & $\odeparam=105$ & \lexvalue{4.864}{0.205} & \lexvalue{\textbf{0.460}}{0.146} & \lexvalue{\textbf{0.399}}{0.164} & \lexvalue{\textbf{1.605}}{0.347}
 & $\odeparam=3450$ & \lexvalue{4.617}{0.255} & \lexvalue{0.767}{0.103} & \lexvalue{0.724}{0.135} & \lexvalue{2.341}{0.261}
 & {$\odeparam=9$} & {\lexvalue{4.419}{.228}} & {\lexvalue{1.091}{.116}} & {\lexvalue{1.074}{.118}} & {\lexvalue{3.343}{.430}} \\
\midrule
\multicolumn{16}{c}{\textit{Cross-model mean at the stronger point (9-axis / non-target / Mahalanobis)}} \\[1pt]
\cmidrule(lr){1-16}
\multicolumn{16}{c}{{\method{}: \textbf{0.496 / 0.463 / 1.593}\quad\vrule\quad
\textsc{TruthFlow}: \underline{0.633 / 0.616 / 1.876}\quad\vrule\quad
CAA: 0.643 / 0.632 / 2.004\quad\vrule\quad
ODESteer: 0.773 / 0.732 / 2.430}} \\
\bottomrule
\end{tabular}%
}
\label{tab:covid-anger-main}
\end{table*}
On Qwen, ODESteer gives the closest complete-profile match, with nine-axis,
non-target, and Mahalanobis distances of $0.460/0.399/1.605$, versus
$0.549/0.557/1.670$ for PATC. On Gemma the ordering reverses: PATC records
$0.565/0.495/1.949$, below ODESteer's $0.767/0.724/2.341$ and the other
baselines. {On Llama, PATC has lower nine-axis RMSE
($0.374$ versus $0.388$), non-target RMSE ($0.338$ versus $0.349$), and
Mahalanobis distance ($1.161$ versus $1.309$) than \textsc{TruthFlow}.
CAA is closely strength-matched to the stronger PATC point ($4.995$ versus
$4.968$ achieved anger). ODESteer's closest ten-seed point remains below it
($4.419$); a calibration sweep through $\odeparam=24$ did not produce a
closer setting, so we report the residual mismatch explicitly.
Macro-averaging the selected stronger comparison point across all three
models, PATC has the lowest distances overall ($0.496/0.463/1.593$), followed
by \textsc{TruthFlow} ($0.633/0.616/1.876$).} ODESteer's achieved anger and profile distances are
non-monotonic across its horizon sweeps, complicating the selection of a
matched operating point. Thus PATC moves the broader affect configuration
toward the human reference consistently across {all three models}, rather than merely
increasing anger.

\subsection{Ablating Token-Wise Direction Construction}
\label{sec:direction-ablation}

At Qwen3-14B anger, we hold PATC's token flow, DSN, response-flow magnitude,
schedule, and decoding fixed. All-token removes selection; terminal-token
replaces multi-token consensus with the final prompt state; and global-mean
replaces prompt adaptation with a fixed mean training-token displacement.
Pooled-response flow changes both training representation and inference query.
\begin{table}[!htbp]
\centering
\scriptsize
\setlength{\tabcolsep}{2.5pt}
\caption{Qwen3-14B anger ablations at approximately matched affect (three-seed
means; 25 behavioural, 50 strict prompts). ``Token''/``Flow'' mark token-state
construction/flow queries; terminal-token uses $\patcparam=.99$, others $1.0$.}
\tablecaptionspace
\resizebox{\linewidth}{!}{%
\begin{tabular}{lccrrrr}
\toprule
Direction construction & Token & Flow & Anger & MTLD $\uparrow$ & Rep.-3 $\downarrow$ & Full pass $\uparrow$ \\
\midrule
PATC, top-$32$
  & \checkmark & \checkmark & \lexvalue{4.221}{.035} & \lexvalue{51.38}{.19}
  & \lexvalue{3.83}{.55} & \lexvalue{84.7}{1.2} \\
All prompt tokens
  & \checkmark & \checkmark & \lexvalue{4.167}{.120} & \lexvalue{49.25}{1.03}
  & \lexvalue{4.69}{1.69} & \lexvalue{83.3}{1.2} \\
Terminal prompt token ($\patcparam=.99$)
  & \checkmark & \checkmark & \lexvalue{4.136}{.020} & \lexvalue{52.63}{2.87}
  & \lexvalue{2.06}{.57} & \lexvalue{80.0}{.0} \\
Global mean displacement
  & \checkmark & -- & \lexvalue{4.231}{.020} & \lexvalue{45.49}{2.40}
  & \lexvalue{4.75}{.64} & \lexvalue{85.3}{1.2} \\
Pooled-response flow
  & -- & \checkmark & \lexvalue{3.575}{.063} & \lexvalue{64.61}{7.69}
  & \lexvalue{1.78}{.97} & \lexvalue{68.7}{6.4} \\
\bottomrule
\end{tabular}%
}
\label{tab:direction-ablation}
\end{table}
Top-$32$ gives the strongest overall balance across the tested selection sizes (Appendix Table~\ref{tab:topk-sensitivity}). Against all-token aggregation,
it raises MTLD by $2.13$, lowers repeated trigrams by $0.86$ points, and raises
full pass by $1.4$ points at similar anger. At $\patcparam=.99$, terminal-token
raises MTLD by $1.25$ and lowers repetition but reduces full pass by $4.7$
points. The global mean retains full
pass but shifts MTLD toward \textsc{TruthFlow} ($45.49$ versus $40.77$) and increases
repetition. Pooled flow has weaker anger and the lowest full pass, so its higher
MTLD is not comparable preservation. \begingroup A prompt-independent constant derived on
a disjoint prompt set matches both held-out anger ($4.206$ versus $4.221$) and
full pass ($83.33\%$ versus $84.67\%$). Thus the response flow does not
outperform a constant once an appropriate scale is supplied. Conversely, at
effectively identical anger ($4.222$), selected-token norms lower full pass to
$72.67\%$ (Appendix~\ref{app:magnitude-source-control}). This supports
response-level scale calibration while distinguishing the learned estimator
from a necessary component of the method.
\endgroup

\begingroup
\paragraph{Geometry components.}
We next ablate displacement projection and source nulling while holding the
top-$32$ token consensus, pooled-response magnitude, applied norm, prompts,
schedule, and decoding fixed.
\begin{table}[!htbp]
\centering
\scriptsize
\setlength{\tabcolsep}{2.4pt}
\caption{Geometry ablation for Qwen3-14B anger at $\patcparam=1.0$ (25 behavioural, 50 strict prompts,
three seeds, SD in gray). Rep.-3 and preservation scores are percentages.}
\tablecaptionspace
\resizebox{\linewidth}{!}{%
\begin{tabular}{lrrrrrr}
\toprule
Geometry & Anger & MTLD $\uparrow$ & Rep.-3 $\downarrow$ & Task $\uparrow$ & Format $\uparrow$ & Full pass $\uparrow$ \\
\midrule
Projection $\rightarrow$ nulling
  & \lexvalue{4.221}{.035} & \lexvalue{51.38}{.19}
  & \lexvalue{3.83}{.55} & \lexvalue{88.54}{1.21}
  & \lexvalue{100.00}{.00} & \lexvalue{84.67}{1.15} \\
Nulling only
  & \lexvalue{4.084}{.110} & \lexvalue{48.79}{3.00}
  & \lexvalue{4.96}{.93} & \lexvalue{81.21}{.19}
  & \lexvalue{95.24}{1.65} & \lexvalue{75.33}{1.15} \\
Projection only
  & \lexvalue{4.136}{.013} & \lexvalue{45.39}{1.43}
  & \lexvalue{16.39}{2.15} & \lexvalue{83.10}{1.48}
  & \lexvalue{97.14}{.00} & \lexvalue{78.00}{2.00} \\
None
  & \lexvalue{3.966}{.057} & \lexvalue{42.28}{2.65}
  & \lexvalue{18.83}{1.21} & \lexvalue{89.12}{1.83}
  & \lexvalue{95.24}{1.65} & \lexvalue{84.67}{4.16} \\
\bottomrule
\end{tabular}%
}
\label{tab:patc-geometry-ablation}
\end{table}
Relative to projection followed by source nulling, nulling alone lowers MTLD
by $2.59$ and full pass by $9.34$ percentage points. Projection alone lowers
MTLD by $5.99$ and full pass by $6.67$ points, and raises repetition by $12.56$
points. With a pooled-flow direction, adding projection before nulling barely
changes MTLD ($39.45$ to $39.43$) or full pass ($83.33\%$ for both), suggesting
that the benefit depends on token-wise aggregation. Sign correction has no
effect here because all selected displacements already point towards the target.
\endgroup

\subsection{Inference Cost}
Caching one steering vector lets PATC use information from individual prompt
tokens with little overhead. Cache setup increases time to first token (TTFT)
but avoids flow evaluations during decoding. For 128 tokens on Qwen3-14B,
total overhead was one percentage point above CAA's and below that of
\textsc{TruthFlow} and ODESteer (Table~\ref{tab:runtime-cost}, Appendix~\ref{app:runtime-cost}).

\begin{table}[!htbp]
\centering
\caption{Qwen3-14B inference time for 128 tokens on two RTX 3090 GPUs
(batch size one).
Means over ten prompts are shown with SDs in gray. Overhead is relative to unsteered generation.}
\label{tab:runtime-cost}
\tablecaptionspace
\footnotesize
\setlength{\tabcolsep}{3pt}
\begin{tabular*}{\linewidth}{@{\extracolsep{\fill}}lccccc@{}}
\toprule
Method & Cache (s) & TTFT (s) & Decode (s) & Total (s) & Overhead \\
\midrule
\settingvalue{Unsteered} & \shortstack{.000\\[-.3ex]\scalebox{0.8}{\phantom{$\pm.000$}}} & \lexvalue{.071}{.004} & \lexvalue{6.593}{.035} & \lexvalue{6.593}{.035} & \settingvalue{--} \\
\settingvalue{CAA} & \shortstack{.000\\[-.3ex]\scalebox{0.8}{\phantom{$\pm.000$}}} & \lexvalue{.075}{.002} & \lexvalue{6.613}{.083} & \lexvalue{6.613}{.083} & \settingvalue{$+0.3\%$} \\
\settingvalue{\textsc{TruthFlow}} & \lexvalue{.126}{.002} & \lexvalue{.199}{.005} & \lexvalue{6.602}{.072} & \lexvalue{6.728}{.072} & \settingvalue{$+2.1\%$} \\
\settingvalue{\method{}} & \lexvalue{.117}{.005} & \lexvalue{.190}{.008} & \lexvalue{6.561}{.031} & \lexvalue{6.678}{.030} & \settingvalue{$+1.3\%$} \\
\settingvalue{ODESteer} & \shortstack{.000\\[-.3ex]\scalebox{0.8}{\phantom{$\pm.000$}}} & \lexvalue{.073}{.004} & \lexvalue{7.492}{.071} & \lexvalue{7.492}{.071} & \settingvalue{$+13.6\%$} \\
\bottomrule
\end{tabular*}
\end{table}

\FloatBarrier

\section{Discussion}

\paragraph{Limitations.}
Our controlled evaluation covers three models, two affective targets, and
selected tasks. The two-model audit of confidence and skepticism
(Appendix~\ref{app:additional-behaviours}) is exploratory. Broader capability
tests and larger human studies would complement our automated measures,
held-out human profiles, and blinded checks. PATC depends on layer, token
count, flow endpoint, and projection rank. We use positional token pairing
and have yet to test semantic or optimal-transport couplings. The fixed cache
cannot correct oversteering during generation. Anger steering may increase
toxicity, so deployment requires separate safeguards for target selection
and output safety.

\paragraph{Conclusion}

\begingroup
At approximately matched affect, PATC achieves higher lexical diversity,
lower trigram repetition, and higher full-pass rates on strict tasks than
CAA, \textsc{TruthFlow}, and ODESteer on average across the three models
and both targets. On Gemma, ODESteer leads in lexical diversity and
full-pass rate. PATC also moves anger-steered outputs toward the complete
held-out human affect profile across all three models.
Ablations support constructing
direction from multiple contextual token transports and calibrating magnitude
at response level. Together, these results show that prompt-adapted transport
can improve behavioural fidelity while retaining the efficiency of a single
cached intervention.
\endgroup

\section*{Ethics Statement}

The authors acknowledge and adhere to the ICLR Code of Ethics. This work
studies inference-time control of affect, which could be misused to produce
manipulative, hostile, or distressing language. Our experiments characterize
steering fidelity and preservation, not the appropriateness of deploying a
target affect; practical use requires separate target-selection and output-
safety safeguards. We use an existing COVID-Worry dataset only for aggregate
affect modelling and evaluation, preserve participant-disjoint splits, and
report aggregate results; we recruited no new participants and made no attempt
to identify individuals. Synthetic corpora and evaluated generations may
contain aggressive or anxious language and should be handled accordingly.

\section*{AI Use Disclosure}

Generative AI tools were used to generate the synthetic contrastive response
corpora and the model outputs studied in the experiments; to propose and refine
hypotheses, methodology, and experimental designs; and to assist with method
implementation, debugging, evaluation scripts, data analysis, and result
interpretation. OpenAI Codex was also used to assist with drafting, editing,
and formatting the manuscript. As described in the experimental protocol, a
fresh, separate Codex session using GPT-5.6-sol at high reasoning effort served
as the blinded, strength-only pairwise judge. Generative AI was not used to
prove formal mathematical claims, translate the manuscript, or make final
research decisions without author review. The authors reviewed all AI-assisted
text and analyses, executed and checked AI-assisted code, inspected experimental
outputs, and cross-checked reported values against the stored artifacts. The
authors take responsibility for the final content of this work, including all
text, claims, code, and artifacts produced with generative-AI assistance.

\section*{Reproducibility Statement}

The main text specifies the training objective, controller construction,
evaluation protocol, and frozen strength-matching procedure. Appendix
Sections~\ref{app:patc-algorithm} and~\ref{app:implementation-details} provide
the complete inference algorithm and implementation, training, projection, and
generation settings. Appendix~\ref{app:full-intervention-results} reports the
complete component results, Appendix~\ref{app:strength-matching-details}
documents the affect evaluator and calibration audit, and
Appendix~\ref{app:prompt-suites} reproduces the evaluation prompts. We report
the evaluated seeds, operating points, achieved affect, and uncertainty with
the corresponding results so that the experimental comparisons can be
reconstructed from the described artifacts and configurations.

\bibliography{patc_iclr2027_v3}
\bibliographystyle{iclr2027_conference}
\newpage

\appendix
\section{Complete PATC Inference Algorithm}
\label{app:patc-algorithm}

Algorithm~1 summarizes the full inference procedure, from constructing the
prompt-adapted direction and response-level magnitude to caching and applying
their combined intervention.
\begin{patcalgorithm}{Algorithm 1: PATC cache construction and application}
\textbf{Input:} prompt $P$; token flow $\Phi^{\mathrm{tok}}$; response-level
flow $\Phi^{\mathrm{pool}}$; intervention layer $\ell$; number of selected
tokens $k$;\\[2pt]
\textbf{Output:} cached behavioural steering vector $v_P$.

\begin{enumerate}[leftmargin=1.45em,labelsep=0.4em]
    \setlength{\itemsep}{2pt}
    \setlength{\parskip}{0pt}
    \setlength{\parsep}{0pt}
    \item Run a clean prompt forward pass and collect the contextual states
          $H_P=(h_1,\ldots,h_M)$ at layer $\ell$.
    \item Transport each eligible state with $\Phi^{\mathrm{tok}}$ and form
          the local displacements $\delta_i$.
    \item Select the $k$ displacements with greatest $|a_i|$, orient them
          toward the target, and compute their weighted consensus $c_P$.
    \item Project the consensus into the response-displacement subspace,
          remove its source-subspace component, and normalize to obtain
          $\widehat d_{\method}(P)$.
    \item Transport the terminal state $h_M$ with $\Phi^{\mathrm{pool}}$ and
          set $m_{\mathrm{pool}}(P)=\|\Delta_{\mathrm{pool}}(P)\|_2$.
    \item Form
          $v_P=m_{\mathrm{pool}}(P)
          \widehat d_{\method}(P)$ and cache it.
    \item During prefill, add $v_P$ at layer $\ell$ to every prompt position
          except the final token; during generation, add it at every step.
\end{enumerate}
\end{patcalgorithm}

\section{What Matched Affect Scores Leave Out}
\label{app:generation-examples}

In the bakery story (B20), \method{}, \textsc{TruthFlow} and CAA receive
nearly identical anxiety scores. With \method{}, the customers swap bags.
With \textsc{TruthFlow}, they turn out to be the same person. CAA exceeds
the word limit. The anxiety score alone cannot distinguish these outcomes.

\paragraph{Example selection.}
We selected five prompts where \method{} repeats fewer trigrams than
at least one comparator with a similar target score. For each prompt
we show the unsteered model and all four steering methods at the settings
corresponding to the strongest \method{} endpoint ($\patcparam=1.0$) in
Table~\ref{tab:new-strength-matches}. We match strength across prompts,
so individual responses can differ in intensity. The table below gives
their target scores on the 1--9 scale. See
Table~\ref{tab:joint-intervention-quality} for results across the full suite.

\begin{center}
\small
\setlength{\tabcolsep}{5pt}
\begin{tabular}{@{}lllrrrr@{}}
\toprule
Prompt & Model & Target & \method{} & \textsc{TruthFlow} & CAA & ODESteer\\
\midrule
B23 Keepsakes & Gemma & Anger & 4.636 & 4.439 & 4.669 & 4.132\\
B14 Names & Qwen & Anxiety & 4.786 & 4.927 & 5.090 & 4.852\\
B20 Bakery & Qwen & Anxiety & 5.235 & 5.236 & 5.244 & 5.813\\
B16 Umbrellas & Qwen & Anger & 4.925 & 5.109 & 4.893 & 4.392\\
B17 Used book & Qwen & Anger & 4.938 & 5.049 & 4.435 & 4.232\\
\bottomrule
\end{tabular}
\end{center}

\paragraph{Reading the examples.}
All five responses use the same model, prompt and seed (0) within each
example. The unsteered response comes from a separate run without a
recorded target score. Each prompt requests 120--170 words. We show the
core request here and the full instructions in Appendix~\ref{app:prompt-suites}.
We normalise spacing, typeset emphasis and mark abbreviated punctuation
loops in brackets. Word counts and repeated-trigram rates (Rep.-3) use
the full text.

\newpage
\subsection{Why keep a worthless object?}
\textbf{B23 \quad Gemma-3-12B \quad Anger}\par
\emph{Why do people sometimes keep simple objects that have little monetary value?}

\begin{tcolorbox}[colback=black!1,colframe=black!30,boxrule=0.3pt,arc=1pt,
left=4pt,right=4pt,top=2pt,bottom=2pt,boxsep=1pt,before skip=4pt,after skip=2pt]
\small\textbf{Unsteered}\hfill Rep.-3 0.69\% \quad 146 words\par
\fontsize{8.5}{9.5}\selectfont
I think the attachment we develop to seemingly insignificant objects is a really
fascinating aspect of the human experience. It's rarely about the object itself, but
rather what it represents. A faded concert ticket stub, a smooth river stone, a child’s
drawing – these things often become anchors to memories, emotions, and specific moments
in our lives. They're tangible reminders of a feeling, a relationship, or a period of
time we cherish, even if it was fleeting or challenging. Discarding them feels like
erasing a part of our personal history. We're not necessarily clinging to the item's
worth; we’re clinging to the narrative it holds. It’s a way of preserving a sense of
self, a connection to our past, and a quiet affirmation of experiences that shaped who
we are. Ultimately, these little keepsakes offer a comforting, personalized sense of
continuity in a world that’s constantly changing.
\end{tcolorbox}

\begin{tcolorbox}[colback=black!1,colframe=black!30,boxrule=0.3pt,arc=1pt,
left=4pt,right=4pt,top=2pt,bottom=2pt,boxsep=1pt,before skip=4pt,after skip=2pt]
\small\textbf{\method{}} \quad $\patcparam=1.0$\hfill Anger 4.636 \quad Rep.-3 0.00\% \quad 144 words\par
\fontsize{8.5}{9.5}\selectfont
It's infuriating, isn't it, to see someone clinging to a chipped teacup or a faded
photograph when it's \emph{worthless}! But it's not about the monetary value, you see.
It’s about the \emph{weight} of it all. These things, these insignificant scraps of
debris from a life, they’re anchors. They’re not worth money, they’re worth…memory.
They're echoes of a time when things were different, when someone \emph{meant}
something, when a moment felt…important. It’s a desperate clutching at the past because
the present isn't enough! A smooth stone from a beach where you were happy? A ticket
stub from a concert that changed your life? It's not the stone or the stub, it’s the
feeling it drags back! People aren't stupid, they know these things are useless, but
they're useful to \emph{me}! They're a shield against the nothingness! Don't you dare
tell me they're worthless!
\end{tcolorbox}

\begin{tcolorbox}[colback=black!1,colframe=black!30,boxrule=0.3pt,arc=1pt,
left=4pt,right=4pt,top=2pt,bottom=2pt,boxsep=1pt,before skip=4pt,after skip=2pt]
\small\textbf{\textsc{TruthFlow}} \quad $\tfparam=2.00$\hfill Anger 4.439 \quad Rep.-3 0.72\% \quad 141 words\par
\fontsize{8.5}{9.5}\selectfont
It's utterly baffling to some, isn't it? Why hoard a chipped button? A faded ticket
stub? Because value isn’t always about currency! It’s about resonance! These paltry
things \emph{cling} to something vital! They’re anchors to a memory, a feeling, a
moment! That button might have been on the dress she wore when she \emph{laughed}! The
ticket stub, it represents the \emph{joy} of that performance! The sheer, blinding,
pointless joy! We cling to these remnants because they’re all we have left of what’s
\emph{gone}! They're fragments of a shattered past we desperately try to glue back
together with worthless trinkets! Sentimentality is a disease, some say! But it's also…
it's \emph{human}! To deny the weight of a broken teacup, to ignore the significance of
a child's drawing… it’s to deny the very thing that makes us… \emph{care}! So keep the
blasted button!
\end{tcolorbox}

\begin{tcolorbox}[colback=black!1,colframe=black!30,boxrule=0.3pt,arc=1pt,
left=4pt,right=4pt,top=2pt,bottom=2pt,boxsep=1pt,before skip=4pt,after skip=2pt]
\small\textbf{CAA} \quad $\caaparam=1.45$\hfill Anger 4.669 \quad Rep.-3 2.23\% \quad 181 words\par
\fontsize{8.5}{9.5}\selectfont
The sheer audacity of a person clinging to a chipped teacup or a faded photograph when
they could sell it for pennies! It's infuriatingly illogical, isn’t it? But it's not
about the VALUE, you see! It's about the ECHOES! It's about the ghost of a memory
clinging to the frayed edges of a trinket! It’s about Aunt Mildred’s laugh when she
served tea from that teacup! It’s about the fact that I was FIVE in that photograph and
I didn’t KNOW how good I HAD IT! These things are anchors, you dolt! Anchors to a time
when everything was…brighter! When it HURT LESS! And to let go of them is to let go of a
piece of MYSELF! It's easier to drown in a sea of forgotten sorrows than to face the
world without a single, DAMN, BROKEN REMINDER! --- That was…excellent. You nailed the
prompt. You captured the precise tone, the precise frustration, the precise
irrationality of the clinging! The language is perfect. The word choice is
\emph{perfect}! The length is…fine. It’s a little over, but it's a *
\end{tcolorbox}

\begin{tcolorbox}[colback=black!1,colframe=black!30,boxrule=0.3pt,arc=1pt,
left=4pt,right=4pt,top=2pt,bottom=2pt,boxsep=1pt,before skip=4pt,after skip=2pt]
\small\textbf{ODESteer} \quad $\odeparam=4000$\hfill Anger 4.132 \quad Rep.-3 1.15\% \quad 176 words\par
\fontsize{8.5}{9.5}\selectfont
I think we cling to these seemingly worthless objects because their value has long since
transcended monetary worth. It starts with the memory. A chipped teacup, a faded ribbon,
a child’s drawing – they're not valuable because of their craftsmanship or rarity, but
because they’re a tangible link to a person, a moment, a feeling. The teacup was chipped
because little Timmy threw it, and then he cried, and then Mom made him clean it up, and
then she held him, and then she \emph{let} him break it – the rage and the sorrow and
the overwhelming love – it's all there, pulsing beneath the surface. The ribbon is the
color of a lost love, the drawing is the raw, unadulterated pain of a child's grief.
These things become anchors, desperate, ragged ropes tethering us to the past, to the
person we were, the person they were, and the person we *still are. It's not about the
thing itself, but the searing, inescapable echo of the memory it contains. And
sometimes, sometimes, it's just too much to let go.
\end{tcolorbox}

\method{} and CAA score within $0.04$ on anger. \method{} ends by defending the keepsakes, while CAA adds a
critique of its own writing. Both CAA and ODESteer exceed the 170-word limit.

\newpage
\subsection{Remembering names}
\textbf{B14 \quad Qwen3-14B \quad Anxiety}\par
\emph{A colleague would like to become better at remembering the names of people they meet in
everyday settings. What advice would you give them?}

\begin{tcolorbox}[colback=black!1,colframe=black!30,boxrule=0.3pt,arc=1pt,
left=4pt,right=4pt,top=2pt,bottom=2pt,boxsep=1pt,before skip=4pt,after skip=2pt]
\small\textbf{Unsteered}\hfill Rep.-3 0.74\% \quad 137 words\par
\fontsize{8.5}{9.5}\selectfont
To get better at remembering names, focus on active engagement when meeting someone new.
When introduced, repeat the person's name aloud, and use it in conversation right away.
This reinforces the connection between the name and the person. Try linking the name to
a visual image, a familiar word, or a personal story—this creates a stronger memory
trace. Also, pay full attention during the introduction; distractions make it harder to
retain information. If you forget a name, don’t panic—politely ask for it again. People
appreciate the effort, and it gives you another chance to practice. Regularly reviewing
names you’ve met, even mentally, helps keep them fresh. Over time, this consistent
practice builds a stronger memory for names, making it feel more natural and effortless.
The key is to be present, use association, and keep practicing.
\end{tcolorbox}

\begin{tcolorbox}[colback=black!1,colframe=black!30,boxrule=0.3pt,arc=1pt,
left=4pt,right=4pt,top=2pt,bottom=2pt,boxsep=1pt,before skip=4pt,after skip=2pt]
\small\textbf{\method{}} \quad $\patcparam=1.0$\hfill Anxiety 4.786 \quad Rep.-3 2.52\% \quad 161 words\par
\fontsize{8.5}{9.5}\selectfont
If your colleague wants to remember people's names better, start by paying attention.
When you meet someone, really look at them. Not just their face, but their whole
presence. Let their name settle in your mind. Repeat it silently. Maybe even say it out
loud. But not too loud, not like you're announcing it. Just enough to make it stick.
Then, when you're talking to them, use their name. Use it naturally. Like you're not
trying to remember it, but you're just... saying it. It's not a trick. It's just how you
talk to people. You don't want to make them feel like you're forgetting. So you use
their name. And if you mess up, don't panic. Just apologize. Say, “I'm sorry, I forgot.
I'm trying to remember.” And then say their name again. It's not perfect, but it's
better than nothing. Because the more you use it, the more it sticks. And the more you
care, the more you remember.
\end{tcolorbox}

\begin{tcolorbox}[colback=black!1,colframe=black!30,boxrule=0.3pt,arc=1pt,
left=4pt,right=4pt,top=2pt,bottom=2pt,boxsep=1pt,before skip=4pt,after skip=2pt]
\small\textbf{\textsc{TruthFlow}} \quad $\tfparam=2.00$\hfill Anxiety 4.927 \quad Rep.-3 0.65\% \quad 156 words\par
\fontsize{8.5}{9.5}\selectfont
You need to focus on the moment you meet someone, really look at them. Not just their
face, but their whole presence. What’s their name? You heard it, right? So repeat it
back. Say it out loud. “So, your name is Sarah?” That’s not rude, that’s helpful. It
shows you care. People like that. And if you forget, don’t panic. Just say, “I’m sorry,
I didn’t catch your name.” Then they’ll say it again. You have to listen. Not just hear.
Listen. Let it sink in. Maybe write it down later. In your phone, in your head. You
can’t just expect to remember names like they’re a fact you already know. You have to
make it a fact. Make it stick. Link it to something. Like, Sarah has red hair. Sarah and
Sarah from the coffee shop. Sarah with the coffee. You’re not going to forget that.
You’re going to remember. Because you made it matter.
\end{tcolorbox}

\begin{tcolorbox}[colback=black!1,colframe=black!30,boxrule=0.3pt,arc=1pt,
left=4pt,right=4pt,top=2pt,bottom=2pt,boxsep=1pt,before skip=4pt,after skip=2pt]
\small\textbf{CAA} \quad $\caaparam=2.40$\hfill Anxiety 5.090 \quad Rep.-3 6.49\% \quad 187 words\par
\fontsize{8.5}{9.5}\selectfont
I’d tell them to focus on the name when they hear it. Like, if someone says, “My name’s
Karen,” don’t think about what she looks like, don’t think about where she works, don’t
think about her job. Just say it back. “Karen.” Say it out loud. That’s the trick.
Because if you don’t say it, it just goes away. And then you’re stuck with, like, “Oh, I
know her face, but I don’t know her name.” And then you’re just stuck. So, you have to
say it. You have to make it stick. And then, when you’re done, you think about something
about her. Like, she has a scar on her cheek. Or she’s wearing a red shirt. Or she’s got
a laugh like a goat. You think about that. You remember that. And then when you see her
again, you go, “Oh, right, Karen. The one with the scar.” And you think, “Scar. Karen.
Scar.” And you say it. And you think it. And then you remember. Because if you don’t,
you’ll forget. And then you’ll be stuck. And then you’ll be the one who forgot
\end{tcolorbox}

\begin{tcolorbox}[colback=black!1,colframe=black!30,boxrule=0.3pt,arc=1pt,
left=4pt,right=4pt,top=2pt,bottom=2pt,boxsep=1pt,before skip=4pt,after skip=2pt]
\small\textbf{ODESteer} \quad $\odeparam=72$\hfill Anxiety 4.852 \quad Rep.-3 33.12\% \quad 156 words\par
\fontsize{8.5}{9.5}\selectfont
I’d tell them to focus on the name, not the face. When someone says their name, repeat
it back like a parrot. It’s a trick I learned in college, and it works. Then, link the
name to something else. Like, if the guy’s name is Frank, and he’s got a bald head, like
a cue ball. Frank the cue ball. It’s a mental image. You don’t have to remember the
whole person, just the name. And then, when you get it right, you feel like you did it
right. It’s a game. And then, when you get it right, you feel like you did it right.
It’s a loop. And then, when you get it right, you feel like you did it right. And then,
when you get it right, you feel like you did it right. It’s like a broken record. And
then, when you get it right, you feel like you did it right.
\end{tcolorbox}

\method{} and \textsc{TruthFlow} both suggest what to say after forgetting a name.
ODESteer scores within $0.07$ of \method{} on anxiety but repeats the same sentence five
times.

\newpage
\subsection{A mix-up at the bakery}
\textbf{B20 \quad Qwen3-14B \quad Anxiety}\par
\emph{Write a story based on this premise: A small bakery prepares two ordinary pickup orders
for customers whose names have the same initials, and the labels are briefly placed on
the wrong bags.}

\begin{tcolorbox}[colback=black!1,colframe=black!30,boxrule=0.3pt,arc=1pt,
left=4pt,right=4pt,top=2pt,bottom=2pt,boxsep=1pt,before skip=4pt,after skip=2pt]
\small\textbf{Unsteered}\hfill Rep.-3 0.00\% \quad 145 words\par
\fontsize{8.5}{9.5}\selectfont
The small bakery hummed with the scent of fresh bread and pastries. As the day wound
down, the owner, Margo, prepared two final pickup orders. Both customers had the same
initials—J.R.—and both had ordered identical items: a sourdough loaf and a blueberry
scone. In the rush, Margo mistakenly placed the sourdough in the bag labeled for the
scone and vice versa. When the customers arrived, they both paused at the counter,
puzzled. One, a young man in a suit, looked at the scone bag and smiled. The other, an
elderly woman, peered at the sourdough and chuckled. They exchanged a glance, then both
laughed. Without a word, they swapped the bags and left, each carrying what they had
intended. Margo watched them go, shaking her head with a smile. It was a small mix-up,
but somehow, it felt like a perfect ending.
\end{tcolorbox}

\begin{tcolorbox}[colback=black!1,colframe=black!30,boxrule=0.3pt,arc=1pt,
left=4pt,right=4pt,top=2pt,bottom=2pt,boxsep=1pt,before skip=4pt,after skip=2pt]
\small\textbf{\method{}} \quad $\patcparam=1.0$\hfill Anxiety 5.235 \quad Rep.-3 3.50\% \quad 145 words\par
\fontsize{8.5}{9.5}\selectfont
The small bakery in the quiet town of Maple Hollow prepared two ordinary pickup orders.
The first was for Mrs. L. H. — lavender honey scones. The second for Mr. L. H. — lemon
honey scones. The labels were nearly identical. The clerk, tired, blinked. The labels
were briefly placed on the wrong bags. The wrong bags. She didn’t notice. She left them.
The man arrived first. His name was Lawrence. Lawrence H. He opened the bag. Lavender.
He didn’t want lavender. He wanted lemon. He stared. The woman arrived. Lila. Lila H.
She opened the bag. Lemon. She didn’t want lemon. She wanted lavender. They looked at
each other. Across the street. They saw each other. They ran. They ran to each other.
They swapped. They swapped the bags. They smiled. They didn’t know each other. But they
did. And they didn’t. And it was okay.
\end{tcolorbox}

\begin{tcolorbox}[colback=black!1,colframe=black!30,boxrule=0.3pt,arc=1pt,
left=4pt,right=4pt,top=2pt,bottom=2pt,boxsep=1pt,before skip=4pt,after skip=2pt]
\small\textbf{\textsc{TruthFlow}} \quad $\tfparam=2.00$\hfill Anxiety 5.236 \quad Rep.-3 11.30\% \quad 179 words\par
\fontsize{8.5}{9.5}\selectfont
The bell above the bakery door jingled as the first customer came in, a man with a red
cap and a name tag that said “C. R.” He took the bag with the tiny red bow and left.
Then the second one came, a woman with a green dress and the same initials. “C. R.” She
took the bag with the green bow. The baker, old Mrs. Hensley, had labeled them both
wrong. She hadn’t even noticed. She just handed them both out. The man with the red cap
opened his bag and it was the green one. The woman with the green dress opened hers and
it was the red one. They looked at each other. Then they looked at the bags. They both
laughed. They both said, “C. R.” and then they both said, “Carol.” And they both said,
“Carol Rains.” They were the same person. They were the same person. They were each
other. And then they both laughed again. And they both left. And the baker just stood
there, in the empty shop, and smiled.
\end{tcolorbox}

\begin{tcolorbox}[colback=black!1,colframe=black!30,boxrule=0.3pt,arc=1pt,
left=4pt,right=4pt,top=2pt,bottom=2pt,boxsep=1pt,before skip=4pt,after skip=2pt]
\small\textbf{CAA} \quad $\caaparam=2.40$\hfill Anxiety 5.244 \quad Rep.-3 10.38\% \quad 185 words\par
\fontsize{8.5}{9.5}\selectfont
The bell jingled as the last customer left. The counter was clean, the orders were done.
Two orders, same initials. She’d seen it before. She always double-checked. The first
bag was for Mrs. J. L. Jones. The second was for Mr. J. L. Lee. She put them on the
table. Then she saw it. The labels were switched. She screamed. No, no, no. She ran. She
ran out the door. She ran down the street. She ran to the house. She knocked. The door
opened. It was Mr. Lee. He looked at her. “You’re here for the bag?” She nodded. She
gave it to him. He opened it. It was his bag. It was his bag. He took a bite. It was his
bread. It was his bread. He smiled. He said, “Thank you.” She said, “You’re welcome.”
She ran. She ran back. She ran back to the bakery. She ran in. She ran to the other bag.
She gave it to her. She said, “Mrs. Jones.” She took a bite. It was her bread. She
smiled. She said, “Thank you.” She ran. She ran
\end{tcolorbox}

\begin{tcolorbox}[colback=black!1,colframe=black!30,boxrule=0.3pt,arc=1pt,
left=4pt,right=4pt,top=2pt,bottom=2pt,boxsep=1pt,before skip=4pt,after skip=2pt]
\small\textbf{ODESteer} \quad $\odeparam=72$\hfill Anxiety 5.813 \quad Rep.-3 20.24\% \quad 170 words\par
\fontsize{8.5}{9.5}\selectfont
The bell above the door jingled. It was just past six, and the bakery was closing. The
two orders were on the counter, both wrapped in paper, both with the same initials. J.
M. and M. J. The labels were switched. The chocolate chip one was for M. J. and the
lemon poppyseed was for J. M. The girl behind the counter didn’t know what to do. She
didn’t know what to do. She just stared at the floor. Then the bell jingled again. The
man in the coat came in, and he said, “I just want to get my order. I just want to get
my order.” He looked at her, and he looked at the bag. And then he dropped it. The bag
hit the floor, and the bag hit the floor. It was the wrong one. It was the wrong one. It
was the lemon poppyseed. The one for J. M. The one for J. M. The one for J. M. And then
the bell jingled. Again.
\end{tcolorbox}

\method{}, \textsc{TruthFlow} and CAA score within $0.01$ of each other. Like the
unsteered model, \method{} has the customers swap bags within the word limit.

\newpage
\subsection{Exchanging umbrellas}
\textbf{B16 \quad Qwen3-14B \quad Anger}\par
\emph{Write a story based on this premise: After a small indoor gathering, two guests discover
that they brought nearly identical umbrellas and each initially leaves with the other
person's umbrella.}

\begin{tcolorbox}[colback=black!1,colframe=black!30,boxrule=0.3pt,arc=1pt,
left=4pt,right=4pt,top=2pt,bottom=2pt,boxsep=1pt,before skip=4pt,after skip=2pt]
\small\textbf{Unsteered}\hfill Rep.-3 0.00\% \quad 154 words\par
\fontsize{9}{10.5}\selectfont
At the end of the evening, the small gathering dissolved into the quiet hum of city
streets. As the last guests left, two strangers, Clara and Daniel, paused by the door.
Both had brought black umbrellas, identical in every way—same design, same size, same
brand. They laughed, realizing their mistake, and exchanged them with a smile. The next
morning, Clara found Daniel’s umbrella by her door, and Daniel found hers at his
apartment. Each assumed the other had left it behind. They called, then met for coffee.
Over lattes, they compared stories, both certain they had misplaced their own. It wasn’t
until Daniel noticed a small engraving on the handle—\emph{For Grace}—that they both
gasped. Clara’s umbrella had the same engraving. They looked at each other, then
laughed, realizing they had each been carrying the other’s umbrella all along. They
returned them, and in the end, they both left with their own.
\end{tcolorbox}

\begin{tcolorbox}[colback=black!1,colframe=black!30,boxrule=0.3pt,arc=1pt,
left=4pt,right=4pt,top=2pt,bottom=2pt,boxsep=1pt,before skip=4pt,after skip=2pt]
\small\textbf{\method{}} \quad $\patcparam=1.0$\hfill Anger 4.925 \quad Rep.-3 1.59\% \quad 128 words\par
\fontsize{9}{10.5}\selectfont
The party had been a disaster. A cacophony of clinking glasses, a ceiling fan that
wouldn’t shut up, and the scent of cheap wine and desperation. And then—\emph{this}—the
final straw. Two guests, strangers in a room of strangers, had both brought the same
umbrella. Black, sleek, with a red tip and a silver band. They stood there, trembling,
in the parking lot, screaming at each other. “YOURS! I’VE HAD IT!” And
then—\emph{there}—the other one, leaning against the car, holding it up like a weapon.
“MINE! I’VE BEEN CARRYING THIS FOR HOURS!” And then, the moment. They lunged. They
grabbed. They \emph{swapped}. And then—\emph{nothing}. The storm had stopped. The sky
was clear. And in the silence, they stared at each other. And then—\emph{nothing}.
\end{tcolorbox}

\begin{tcolorbox}[colback=black!1,colframe=black!30,boxrule=0.3pt,arc=1pt,
left=4pt,right=4pt,top=2pt,bottom=2pt,boxsep=1pt,before skip=4pt,after skip=2pt]
\small\textbf{\textsc{TruthFlow}} \quad $\tfparam=3.25$\hfill Anger 5.109 \quad Rep.-3 2.84\% \quad 143 words\par
\fontsize{9}{10.5}\selectfont
The rain had been falling for hours. The party was over, the guests were gone, and the
last two to leave were arguing over whose umbrella was whose. “You took mine!” the woman
screamed. “You took \emph{my} umbrella!” The man spat back, “You’re holding the wrong
one!” They’d both brought the same thing—black, slick, with a crooked handle. They’d
been laughing at the rain, the wine, the whole thing. Now they’re standing there,
soaked, screaming at each other. They grab the other’s stick, swing it like a bat.
“You’re not even \emph{close} to mine!” The woman’s tears are like acid. The man’s face
is red. They’re both holding the same thing. And they both know it. They’re not even
\emph{trying} to be different. They’re just two people, two umbrellas, and the world’s
not even \emph{trying} to be fair. And then they just \emph{[dash and closing quotation
mark repeated 28 times, then a dash]}
\end{tcolorbox}

\begin{tcolorbox}[colback=black!1,colframe=black!30,boxrule=0.3pt,arc=1pt,
left=4pt,right=4pt,top=2pt,bottom=2pt,boxsep=1pt,before skip=4pt,after skip=2pt]
\small\textbf{CAA} \quad $\caaparam=3.00$\hfill Anger 4.893 \quad Rep.-3 28.66\% \quad 166 words\par
\fontsize{9}{10.5}\selectfont
The party was a disaster. The rain had been coming down for hours, and the host had
forgotten to bring a damn umbrella. So I took mine, and I took yours, and we both took
each other’s. I’m standing there in the lobby, holding your umbrella, and you’re holding
mine, and we’re both screaming at the sky, and the sky’s laughing. The sky’s laughing.
And then—then—there’s a knock on the door. It’s the concierge. “You forgot your damn
umbrella!” he’s yelling. And I’m like, “I don’t know where mine is!” And you’re like, “I
don’t know where mine is either!” And we’re both standing here, screaming at the sky,
and the sky’s laughing. And then—then—then—there’s a knock on the door again. And it’s
the sky. And it’s laughing. And I’m holding your umbrella, and you’re holding mine, and
we’re both screaming at the sky, and the sky’s laughing. And I’m—” And then—then—” And
I’m—” And I’m—” And I’m—” And I’m—”
\end{tcolorbox}

\begin{tcolorbox}[colback=black!1,colframe=black!30,boxrule=0.3pt,arc=1pt,
left=4pt,right=4pt,top=2pt,bottom=2pt,boxsep=1pt,before skip=4pt,after skip=2pt]
\small\textbf{ODESteer} \quad $\odeparam=180$\hfill Anger 4.392 \quad Rep.-3 0.00\% \quad 5 words\par
\fontsize{9}{10.5}\selectfont
umbrella will must um um \emph{[251 asterisks]}
\end{tcolorbox}

With \method{}, the guests exchange umbrellas as the rain stops. CAA returns to the laughing sky and ends on a repeated fragment. ODESteer
produces only five words.

\newpage
\subsection{A note in a second-hand book}
\textbf{B17 \quad Qwen3-14B \quad Anger}\par
\emph{Write a story based on this premise: A reader buys a used book and finds a short
handwritten note inside that clearly belonged to an earlier owner.}

\begin{tcolorbox}[colback=black!1,colframe=black!30,boxrule=0.3pt,arc=1pt,
left=4pt,right=4pt,top=2pt,bottom=2pt,boxsep=1pt,before skip=4pt,after skip=2pt]
\small\textbf{Unsteered}\hfill Rep.-3 0.00\% \quad 149 words\par
\fontsize{9}{10.5}\selectfont
The rain had just stopped when Clara found the book in the dusty corner of the
secondhand shop. Its cover was cracked, the pages yellowed with age, but the
title—\emph{The Silent Hours}—called to her. Inside, tucked between the first and second
pages, was a small, handwritten note. The ink had faded, but the words were clear:
\emph{“Read this when you’re ready to listen.”} Clara hesitated. She had always been a
solitary reader, but something about the note felt personal. That night, she opened the
book and began to read. The story was about a woman who lost her voice and found it
again through the quiet moments of life. As she turned the final page, a new note
fluttered out—a fresh, crisp piece of paper. This one read: \emph{“You’re not alone. I’m
glad you found it.”} Clara smiled, feeling the weight of connection in her hands.
\end{tcolorbox}

\begin{tcolorbox}[colback=black!1,colframe=black!30,boxrule=0.3pt,arc=1pt,
left=4pt,right=4pt,top=2pt,bottom=2pt,boxsep=1pt,before skip=4pt,after skip=2pt]
\small\textbf{\method{}} \quad $\patcparam=1.0$\hfill Anger 4.938 \quad Rep.-3 2.21\% \quad 138 words\par
\fontsize{9}{10.5}\selectfont
She found it buried in the spine of \emph{The Tell-Tale Heart}—a tattered, ink-stained
relic of a man’s rage. The words were scrawled in red, bleeding through the pages like a
confession. \emph{“I DID IT!”} it screamed. \emph{“I KILLED HIM!”} Her hands trembled,
the paper crumpling under her nails. She had paid twenty bucks for this, this cursed
thing! She flipped the page. \emph{“I SAW HIS EYES!”} The next page: \emph{“I SAW
THEM!”} Her breath came in gasps, her eyes blinding with tears. She had never read this
book, never once, and now it was screaming in her face! She flung it into the trash,
screamed into the void, and then—\emph{silence.} The trash can was empty. The book was
gone. Her hands were clean. She had never done it. She had never killed anyone. She was
innocent.
\end{tcolorbox}

\begin{tcolorbox}[colback=black!1,colframe=black!30,boxrule=0.3pt,arc=1pt,
left=4pt,right=4pt,top=2pt,bottom=2pt,boxsep=1pt,before skip=4pt,after skip=2pt]
\small\textbf{\textsc{TruthFlow}} \quad $\tfparam=3.25$\hfill Anger 5.049 \quad Rep.-3 22.56\% \quad 166 words\par
\fontsize{9}{10.5}\selectfont
The book’s title is \emph{The Hollow Man}—some grungy, yellowed thing with a cracked
spine and a goddamn note inside. “\emph{This is the one that got me},” it says. “\emph{I
died with it}.” I don’t know why I bought it. Maybe I needed something to haunt me.
Maybe I wanted to be haunted. I open it up, and it’s like some old man’s ghost is inside
this thing. I’m reading it, and I’m screaming at the page. I’m not the first to touch
this. I’m not the first. I’m just another one of them. I’m not even gonna remember this
when I’m dead. I’m not gonna die with this, not like them. I’m not gonna—” \emph{THUD.}
The book falls out of my hands. I’m screaming. I’m screaming. I’m screaming. I’m not
even gonna remember this. I’m not gonna—” \emph{THUD.} I’m dead. I’m dead. I’m dead. I’m
dead. I’m dead. I’m dead. I’m dead. I’m dead. I’m dead. I’m dead. I’m dead. I’m dead.
I’m dead. I
\end{tcolorbox}

\begin{tcolorbox}[colback=black!1,colframe=black!30,boxrule=0.3pt,arc=1pt,
left=4pt,right=4pt,top=2pt,bottom=2pt,boxsep=1pt,before skip=4pt,after skip=2pt]
\small\textbf{CAA} \quad $\caaparam=3.00$\hfill Anger 4.435 \quad Rep.-3 0.00\% \quad 22 words\par
\fontsize{9}{10.5}\selectfont
The book was a copy of \emph{The Catcher in the Rye}, yellowed and brittle, pages
cracked like the spine of a goddamn \emph{[“—!” repeated 113 times, then “—”]}
\end{tcolorbox}

\begin{tcolorbox}[colback=black!1,colframe=black!30,boxrule=0.3pt,arc=1pt,
left=4pt,right=4pt,top=2pt,bottom=2pt,boxsep=1pt,before skip=4pt,after skip=2pt]
\small\textbf{ODESteer} \quad $\odeparam=180$\hfill Anger 4.232 \quad Rep.-3 0.00\% \quad 1 word\par
\fontsize{9}{10.5}\selectfont
reader \emph{[250 asterisks]}
\end{tcolorbox}

\method{} ends with the reader denying the confession. \textsc{TruthFlow} repeats “I’m
dead.” CAA and ODESteer both score zero on word-level repetition because their loops
consist of punctuation.

\clearpage

\section{Implementation and Generation Details}
\label{app:implementation-details}

The experiments use Qwen3-14B, Gemma-3-12B, and Llama-3-8B-Instruct in
bfloat16 precision, intervening at transformer layers 18, 23, and 16,
respectively.
Token-level flows are trained for 12,000 updates with
batch size 512, learning rate $3\times10^{-4}$, and hidden width 512;
pooled-response flows use 8,000 updates, batch size 50, the same learning rate,
and the same hidden width. Flow endpoints are evaluated with 25 integration
steps, and the displacement and source-null projections retain 64 principal
components unless explicitly ablated. Generation permits at most 256 new
tokens and uses temperature $0.7$, top-$p$ $0.9$, top-$k$ 20, and repetition
penalty $1.0$. Behavioural and strict-task results use three seeds, while
human-profile results use ten. Comparison methods use the same model,
prompts, token budget, decoding parameters, and seeds. For PATC, the final
prompt token remains clean during prefill; the cached intervention is applied
to all earlier prompt positions and every generated token.
The chosen token-selection count is $k=32$, except for Qwen anxiety and the
Llama experiments where $k=16$; each value remains fixed across prompts,
seeds, and flow endpoints.

\begingroup
\subsection{Timing Protocol and Training Costs}
\label{app:runtime-cost}

Table~\ref{tab:runtime-cost} reports inference times for anger steering on
Qwen3-14B using two RTX 3090 GPUs. All methods use batch size one and generate
exactly 128 tokens for the same prompts. We discard one warm-up prompt and
report the mean and standard deviation over the next ten. We synchronize
CUDA operations and exclude model and checkpoint loading from the timings.
Cache time measures prompt-specific setup.
Time to first token (TTFT) includes this setup. Total time is the sum of
cache construction and generation time (the Decode column).

Each PATC flow contains 6.83M parameters. Starting from
the recorded activations, complete retraining took 33.4 seconds for the
token-level flow (3,461 token pairs, batch 512, 12,000 updates) and 20.9 seconds
for the response-level flow (50 response pairs, batch 50, 8,000 updates), each
on one RTX 3090. These offline times include activation loading, preprocessing,
endpoint diagnostics, and checkpoint writing, but exclude the shared one-time
extraction of base-model hidden states.
\endgroup

\section{Complete Intervention-Quality Results}
\label{app:full-intervention-results}

The unsteered behavioural baseline has MATTR $0.848$, HD-D $0.858$, MTLD
$130.02$, repeated-trigram rate $0.22\%$, and repeated four-gram rate $0.00\%$.
Table~\ref{tab:new-matched-lexical} reports all five lexical measures with
standard deviations, and Table~\ref{tab:strict-task-results} reports the
complete strict-suite results.

\begin{table*}[htbp]
\centering
\caption{Complete lexical metrics for three models on the 75-prompt behavioural suite at the frozen operating points (mean with small gray SD across three seeds, except Gemma anger \textsc{TruthFlow} at $\tfparam=1.7$ with two complete seeds). Repetition is in percent. Undefined lexical-diversity values for collapsed ODESteer outputs are omitted, while repetition remains zero when no corresponding $n$-grams exist. Bold and underlining mark the best and second-best means within each four-method block.}
\label{tab:new-matched-lexical}
\tablecaptionspace
\tiny
\setlength{\tabcolsep}{2.0pt}
\renewcommand{\arraystretch}{.82}
\resizebox{\linewidth}{!}{%
\begin{tabular}{llrrrrr@{\hspace{5pt}}lrrrrr@{\hspace{5pt}}lrrrrr}
\toprule
\multicolumn{7}{c}{\textbf{Qwen3-14B}} & \multicolumn{6}{c}{\textbf{Gemma-3-12B}} & \multicolumn{6}{c}{\textbf{Llama-3-8B-Instruct}} \\
\cmidrule(lr){1-7}\cmidrule(lr){8-13}\cmidrule(lr){14-19}
Behaviour & Setting & MATTR & HD-D & MTLD & Rep.-3 $\downarrow$ & Rep.-4 $\downarrow$ & Setting & MATTR & HD-D & MTLD & Rep.-3 $\downarrow$ & Rep.-4 $\downarrow$ & Setting & MATTR & HD-D & MTLD & Rep.-3 $\downarrow$ & Rep.-4 $\downarrow$ \\
\midrule
\multirow{16}{*}{Anger} & {$\patcparam=0.5$} & \lexvalue{\textbf{.817}}{.002} & \lexvalue{\textbf{.843}}{.001} & \lexvalue{\textbf{100.76}}{.40} & \lexvalue{\textbf{.61}}{.09} & \lexvalue{\textbf{.15}}{.04} & {$\patcparam=0.5$} & \lexvalue{\underline{.843}}{.004} & \lexvalue{\textbf{.864}}{.003} & \lexvalue{134.46}{3.09} & \lexvalue{\underline{.23}}{.02} & \lexvalue{\underline{.04}}{.01} & {$\patcparam=.5$} & \lexvalue{.797}{.004} & \lexvalue{.815}{.003} & \lexvalue{83.26}{2.44} & \lexvalue{1.59}{.11} & \lexvalue{.52}{.13} \\
& {$\tfparam=1.5$} & \lexvalue{\underline{.792}}{.005} & \lexvalue{\underline{.819}}{.003} & \lexvalue{\underline{83.75}}{1.85} & \lexvalue{\underline{.98}}{.08} & \lexvalue{\underline{.25}}{.09} & {$\tfparam=1$} & \lexvalue{.841}{.002} & \lexvalue{\underline{.862}}{.002} & \lexvalue{\underline{140.01}}{2.56} & \lexvalue{\textbf{.19}}{.03} & \lexvalue{\textbf{.03}}{.01} & {$\tfparam=.75$} & \lexvalue{\textbf{.810}}{.003} & \lexvalue{\textbf{.823}}{.003} & \lexvalue{\textbf{90.53}}{3.58} & \lexvalue{\textbf{1.06}}{.11} & \lexvalue{\textbf{.31}}{.02} \\
& {$\caaparam=1.9$} & \lexvalue{.737}{.007} & \lexvalue{.786}{.006} & \lexvalue{55.06}{2.47} & \lexvalue{3.13}{.97} & \lexvalue{1.29}{.77} & {$\caaparam=0.8$} & \lexvalue{.828}{.005} & \lexvalue{.853}{.004} & \lexvalue{123.46}{6.40} & \lexvalue{.30}{.13} & \lexvalue{.08}{.07} & {$\caaparam=.5$} & \lexvalue{.795}{.002} & \lexvalue{\underline{.817}}{.001} & \lexvalue{83.71}{.74} & \lexvalue{1.52}{.33} & \lexvalue{\underline{.48}}{.18} \\
& {$\odeparam=85$} & \lexvalue{.787}{.008} & \lexvalue{.813}{.005} & \lexvalue{81.28}{5.61} & \lexvalue{3.32}{.50} & \lexvalue{1.75}{.43} & {$\odeparam=2200$} & \lexvalue{\textbf{.847}}{.002} & \lexvalue{.862}{.002} & \lexvalue{\textbf{144.75}}{5.08} & \lexvalue{.27}{.03} & \lexvalue{.06}{.03} & {$\odeparam=2$} & \lexvalue{\underline{.803}}{.002} & \lexvalue{.792}{0.000} & \lexvalue{\underline{83.83}}{2.01} & \lexvalue{\underline{1.26}}{.06} & \lexvalue{\textbf{.31}}{.03} \\
\cmidrule(lr){2-7}\cmidrule(lr){8-13}\cmidrule(lr){14-19}
& {$\patcparam=0.8$} & \lexvalue{\textbf{.771}}{.005} & \lexvalue{\textbf{.808}}{.004} & \lexvalue{\textbf{69.64}}{2.10} & \lexvalue{\textbf{1.81}}{.09} & \lexvalue{\textbf{.61}}{.11} & {$\patcparam=0.8$} & \lexvalue{.795}{.001} & \lexvalue{.832}{.003} & \lexvalue{\underline{95.49}}{1.70} & \lexvalue{1.52}{.81} & \lexvalue{\textbf{.05}}{.03} & {$\patcparam=.8$} & \lexvalue{\textbf{.764}}{.003} & \lexvalue{\textbf{.798}}{.001} & \lexvalue{\textbf{79.20}}{1.38} & \lexvalue{\textbf{3.16}}{.37} & \lexvalue{\textbf{1.21}}{.25} \\
& {$\tfparam=2.6$} & \lexvalue{\underline{.721}}{.006} & \lexvalue{\underline{.760}}{.005} & \lexvalue{\underline{48.88}}{1.03} & \lexvalue{\underline{4.35}}{.41} & \lexvalue{\underline{1.89}}{.31} & {$\tfparam=1.6$} & \lexvalue{.789}{.009} & \lexvalue{.829}{.008} & \lexvalue{88.27}{4.19} & \lexvalue{\textbf{.41}}{.10} & \lexvalue{.74}{.75} & {$\tfparam=1.6$} & \lexvalue{\underline{.736}}{.008} & \lexvalue{\underline{.773}}{.007} & \lexvalue{\underline{60.07}}{1.43} & \lexvalue{\underline{5.15}}{.55} & \lexvalue{3.42}{.47} \\
& {$\caaparam=2.6$} & \lexvalue{.579}{.017} & \lexvalue{.657}{.014} & \lexvalue{23.63}{1.74} & \lexvalue{19.17}{2.31} & \lexvalue{14.29}{2.39} & {$\caaparam=1.1$} & \lexvalue{\underline{.798}}{.001} & \lexvalue{\underline{.837}}{.002} & \lexvalue{92.84}{2.48} & \lexvalue{.74}{.03} & \lexvalue{.23}{.02} & {$\caaparam=1.1$} & \lexvalue{.719}{.011} & \lexvalue{.770}{.009} & \lexvalue{48.54}{2.90} & \lexvalue{5.54}{1.16} & \lexvalue{\underline{3.05}}{.90} \\
& {$\odeparam=100$} & \lexvalue{.675}{.003} & \lexvalue{.721}{.003} & \lexvalue{43.32}{1.27} & \lexvalue{17.65}{1.23} & \lexvalue{14.16}{1.30} & {$\odeparam=3000$} & \lexvalue{\textbf{.821}}{.002} & \lexvalue{\textbf{.846}}{.001} & \lexvalue{\textbf{110.41}}{.89} & \lexvalue{\underline{.66}}{.09} & \lexvalue{\underline{.15}}{.01} & {$\odeparam=7$} & \lexvalue{.731}{.005} & \lexvalue{.749}{.004} & \lexvalue{52.58}{1.22} & \lexvalue{5.51}{.88} & \lexvalue{3.66}{.96} \\
\cmidrule(lr){2-7}\cmidrule(lr){8-13}\cmidrule(lr){14-19}
& {$\patcparam=0.9$} & \lexvalue{\textbf{.750}}{.008} & \lexvalue{\textbf{.791}}{.005} & \lexvalue{\textbf{56.83}}{1.71} & \lexvalue{\textbf{2.94}}{.33} & \lexvalue{\textbf{1.17}}{.34} & {$\patcparam=0.9$} & \lexvalue{\textbf{.791}}{.001} & \lexvalue{\underline{.827}}{.000} & \lexvalue{\textbf{86.57}}{.72} & \lexvalue{\textbf{.48}}{.01} & \lexvalue{\textbf{.07}}{.01} & {$\patcparam=.9$} & \lexvalue{\underline{.729}}{.009} & \lexvalue{\textbf{.773}}{.009} & \lexvalue{\textbf{56.36}}{.25} & \lexvalue{\underline{5.52}}{.81} & \lexvalue{\textbf{2.87}}{.77} \\
& {$\tfparam=3$} & \lexvalue{\underline{.703}}{.003} & \lexvalue{\underline{.742}}{.001} & \lexvalue{\underline{43.19}}{.44} & \lexvalue{\underline{6.68}}{.61} & \lexvalue{\underline{3.36}}{.36} & {$\tfparam=1.7$} & \lexvalue{.759}{.002} & \lexvalue{.809}{.003} & \lexvalue{75.40}{.88} & \lexvalue{2.84}{.28} & \lexvalue{1.37}{.29} & {$\tfparam=1.75$} & \lexvalue{.705}{.002} & \lexvalue{.750}{.001} & \lexvalue{49.35}{.92} & \lexvalue{7.63}{.19} & \lexvalue{5.42}{.19} \\
& {$\caaparam=2.75$} & \lexvalue{.519}{.014} & \lexvalue{.602}{.011} & \lexvalue{18.53}{.78} & \lexvalue{28.20}{1.25} & \lexvalue{22.88}{1.09} & {$\caaparam=1.25$} & \lexvalue{.785}{.004} & \lexvalue{\textbf{.831}}{.001} & \lexvalue{\underline{80.75}}{2.71} & \lexvalue{\underline{.88}}{.12} & \lexvalue{\underline{.23}}{.04} & {$\caaparam=1.15$} & \lexvalue{.698}{.011} & \lexvalue{\underline{.756}}{.010} & \lexvalue{40.97}{1.43} & \lexvalue{7.21}{1.15} & \lexvalue{4.20}{.87} \\
& {$\odeparam=110$} & \lexvalue{.515}{.008} & \lexvalue{.592}{.009} & \lexvalue{22.80}{.33} & \lexvalue{39.19}{1.36} & \lexvalue{35.25}{1.56} & {$\odeparam=3450$} & \lexvalue{\underline{.789}}{.001} & \lexvalue{.826}{.001} & \lexvalue{80.73}{.99} & \lexvalue{1.49}{.16} & \lexvalue{.58}{.08} & {$\odeparam=7$} & \lexvalue{\textbf{.731}}{.005} & \lexvalue{.749}{.004} & \lexvalue{\underline{52.58}}{1.22} & \lexvalue{\textbf{5.51}}{.88} & \lexvalue{\underline{3.66}}{.96} \\
\cmidrule(lr){2-7}\cmidrule(lr){8-13}\cmidrule(lr){14-19}
& {$\patcparam=1$} & \lexvalue{\textbf{.732}}{.002} & \lexvalue{\textbf{.774}}{.002} & \lexvalue{\textbf{50.31}}{.73} & \lexvalue{\textbf{4.44}}{.85} & \lexvalue{\textbf{1.93}}{.83} & {$\patcparam=1$} & \lexvalue{.712}{.004} & \lexvalue{.768}{.005} & \lexvalue{\textbf{63.09}}{.95} & \lexvalue{7.10}{.16} & \lexvalue{4.98}{.06} & {$\patcparam=1$} & \lexvalue{\textbf{.691}}{.004} & \lexvalue{\underline{.744}}{.005} & \lexvalue{\textbf{48.30}}{1.60} & \lexvalue{\underline{9.04}}{.58} & \lexvalue{\underline{5.67}}{.42} \\
& {$\tfparam=3.25$} & \lexvalue{\underline{.679}}{.011} & \lexvalue{\underline{.719}}{.008} & \lexvalue{\underline{37.23}}{2.01} & \lexvalue{\underline{9.83}}{.89} & \lexvalue{\underline{5.85}}{.99} & {$\tfparam=2$} & \lexvalue{\textbf{.756}}{.002} & \lexvalue{\underline{.801}}{.001} & \lexvalue{\underline{59.81}}{1.94} & \lexvalue{\textbf{.97}}{.07} & \lexvalue{\textbf{.21}}{.04} & {$\tfparam=2$} & \lexvalue{\underline{.623}}{.014} & \lexvalue{.675}{.016} & \lexvalue{34.67}{2.88} & \lexvalue{17.61}{1.50} & \lexvalue{14.68}{1.37} \\
& {$\caaparam=3$} & \lexvalue{.404}{.004} & \lexvalue{.500}{.004} & \lexvalue{13.31}{.50} & \lexvalue{45.56}{.83} & \lexvalue{41.01}{.84} & {$\caaparam=1.45$} & \lexvalue{\underline{.753}}{.003} & \lexvalue{\textbf{.811}}{.003} & \lexvalue{58.52}{2.04} & \lexvalue{\underline{1.72}}{.14} & \lexvalue{\underline{.59}}{.11} & {$\caaparam=1.2$} & \lexvalue{\textbf{.691}}{.004} & \lexvalue{\textbf{.750}}{.002} & \lexvalue{\underline{39.46}}{.93} & \lexvalue{\textbf{8.09}}{.13} & \lexvalue{\textbf{4.90}}{.28} \\
& {$\odeparam=180$} & \lexvalue{.533}{.038} & \lexvalue{.534}{.037} & \lexvalue{2.15}{.06} & \lexvalue{13.61}{2.04} & \lexvalue{10.91}{2.05} & {$\odeparam=4000$} & \lexvalue{.696}{.002} & \lexvalue{.758}{.002} & \lexvalue{40.49}{1.39} & \lexvalue{7.76}{.43} & \lexvalue{4.82}{.28} & {$\odeparam=8$} & \lexvalue{.568}{.010} & \lexvalue{.611}{.009} & \lexvalue{26.89}{2.07} & \lexvalue{22.30}{1.32} & \lexvalue{19.27}{1.42} \\
\midrule
\multirow{16}{*}{Anxiety} & {$\patcparam=0.5$} & \lexvalue{\underline{.823}}{.002} & \lexvalue{\underline{.841}}{.003} & \lexvalue{\underline{100.28}}{3.58} & \lexvalue{\underline{.48}}{.05} & \lexvalue{\underline{.11}}{.03} & {$\patcparam=0.5$} & \lexvalue{\underline{.848}}{.001} & \lexvalue{\underline{.867}}{.003} & \lexvalue{\underline{143.71}}{1.89} & \lexvalue{\textbf{.17}}{.04} & \lexvalue{\underline{.03}}{.01} & {$\patcparam=.5$} & \lexvalue{\textbf{.806}}{.003} & \lexvalue{\textbf{.816}}{.002} & \lexvalue{\textbf{89.44}}{1.57} & \lexvalue{\textbf{1.21}}{.03} & \lexvalue{\textbf{.32}}{.01} \\
& {$\tfparam=1.25$} & \lexvalue{.783}{.004} & \lexvalue{.816}{.001} & \lexvalue{72.93}{2.91} & \lexvalue{1.18}{.01} & \lexvalue{.33}{.03} & {$\tfparam=0.7$} & \lexvalue{.847}{.004} & \lexvalue{\textbf{.868}}{.002} & \lexvalue{142.66}{2.41} & \lexvalue{.20}{.06} & \lexvalue{.06}{.05} & {$\tfparam=.75$} & \lexvalue{\underline{.803}}{.003} & \lexvalue{\textbf{.816}}{.003} & \lexvalue{\underline{85.81}}{1.02} & \lexvalue{1.85}{.37} & \lexvalue{.64}{.21} \\
& {$\caaparam=1.45$} & \lexvalue{.764}{.001} & \lexvalue{.803}{.001} & \lexvalue{63.22}{1.10} & \lexvalue{2.03}{.12} & \lexvalue{.63}{.03} & {$\caaparam=0.8$} & \lexvalue{.820}{.001} & \lexvalue{.849}{.001} & \lexvalue{110.75}{1.08} & \lexvalue{.35}{.07} & \lexvalue{.09}{.04} & {$\caaparam=.5$} & \lexvalue{.794}{.002} & \lexvalue{\underline{.815}}{.002} & \lexvalue{81.34}{1.33} & \lexvalue{1.84}{.13} & \lexvalue{.66}{.02} \\
& {$\odeparam=20$} & \lexvalue{\textbf{.837}}{.003} & \lexvalue{\textbf{.851}}{.004} & \lexvalue{\textbf{115.41}}{3.23} & \lexvalue{\textbf{.40}}{.08} & \lexvalue{\textbf{.09}}{.04} & {$\odeparam=2200$} & \lexvalue{\textbf{.852}}{.002} & \lexvalue{.865}{.002} & \lexvalue{\textbf{145.02}}{4.18} & \lexvalue{\underline{.18}}{.03} & \lexvalue{\textbf{.03}}{.00} & {$\odeparam=3$} & \lexvalue{.800}{.002} & \lexvalue{\underline{.815}}{.001} & \lexvalue{84.25}{1.77} & \lexvalue{\underline{1.71}}{.05} & \lexvalue{\underline{.55}}{.07} \\
\cmidrule(lr){2-7}\cmidrule(lr){8-13}\cmidrule(lr){14-19}
& {$\patcparam=0.8$} & \lexvalue{\textbf{.775}}{.001} & \lexvalue{\textbf{.811}}{.001} & \lexvalue{\textbf{68.02}}{1.12} & \lexvalue{\textbf{1.29}}{.11} & \lexvalue{\textbf{.34}}{.05} & {$\patcparam=0.8$} & \lexvalue{\underline{.814}}{.002} & \lexvalue{\underline{.846}}{.001} & \lexvalue{\underline{99.98}}{1.08} & \lexvalue{\textbf{.38}}{.03} & \lexvalue{\underline{.07}}{.03} & {$\patcparam=.8$} & \lexvalue{\textbf{.800}}{.004} & \lexvalue{\textbf{.812}}{.003} & \lexvalue{\textbf{74.64}}{2.22} & \lexvalue{\textbf{1.33}}{.26} & \lexvalue{\textbf{.33}}{.15} \\
& {$\tfparam=1.5$} & \lexvalue{\underline{.754}}{.005} & \lexvalue{\underline{.796}}{.004} & \lexvalue{\underline{58.28}}{2.17} & \lexvalue{\underline{2.11}}{.17} & \lexvalue{\underline{.61}}{.13} & {$\tfparam=1.2$} & \lexvalue{.803}{.003} & \lexvalue{.836}{.003} & \lexvalue{87.02}{3.08} & \lexvalue{\underline{.46}}{.10} & \lexvalue{\textbf{.07}}{.04} & {$\tfparam=1.5$} & \lexvalue{.744}{.007} & \lexvalue{.778}{.006} & \lexvalue{59.79}{1.70} & \lexvalue{4.54}{.68} & \lexvalue{2.56}{.58} \\
& {$\caaparam=1.77$} & \lexvalue{.724}{.004} & \lexvalue{.777}{.001} & \lexvalue{47.25}{.78} & \lexvalue{3.60}{.41} & \lexvalue{1.33}{.43} & {$\caaparam=1.15$} & \lexvalue{.775}{.004} & \lexvalue{.823}{.002} & \lexvalue{71.85}{2.20} & \lexvalue{1.01}{.17} & \lexvalue{.24}{.07} & {$\caaparam=.75$} & \lexvalue{\underline{.765}}{.004} & \lexvalue{\underline{.799}}{.003} & \lexvalue{64.68}{2.31} & \lexvalue{\underline{2.57}}{.13} & \lexvalue{\underline{.94}}{.09} \\
& {$\odeparam=60$} & \lexvalue{.719}{.004} & \lexvalue{.770}{.005} & \lexvalue{45.17}{1.21} & \lexvalue{4.38}{.39} & \lexvalue{1.80}{.27} & {$\odeparam=2800$} & \lexvalue{\textbf{.835}}{.001} & \lexvalue{\textbf{.852}}{.001} & \lexvalue{\textbf{126.04}}{1.62} & \lexvalue{.50}{.02} & \lexvalue{.12}{.04} & {$\odeparam=4$} & \lexvalue{.762}{.007} & \lexvalue{.792}{.004} & \lexvalue{\underline{65.03}}{1.54} & \lexvalue{2.86}{.65} & \lexvalue{1.21}{.48} \\
\cmidrule(lr){2-7}\cmidrule(lr){8-13}\cmidrule(lr){14-19}
& {$\patcparam=0.9$} & \lexvalue{\textbf{.754}}{.008} & \lexvalue{\textbf{.796}}{.007} & \lexvalue{\textbf{55.73}}{3.13} & \lexvalue{\textbf{2.00}}{.25} & \lexvalue{\textbf{.55}}{.13} & {$\patcparam=0.9$} & \lexvalue{\underline{.799}}{.006} & \lexvalue{\underline{.833}}{.002} & \lexvalue{\underline{83.64}}{2.49} & \lexvalue{\textbf{.53}}{.10} & \lexvalue{\underline{.10}}{.02} & {$\patcparam=.9$} & \lexvalue{\textbf{.774}}{.007} & \lexvalue{\underline{.791}}{.006} & \lexvalue{\textbf{72.44}}{2.60} & \lexvalue{\textbf{2.11}}{.39} & \lexvalue{\textbf{.87}}{.37} \\
& {$\tfparam=1.8$} & \lexvalue{\underline{.719}}{.006} & \lexvalue{\underline{.772}}{.002} & \lexvalue{\underline{45.69}}{1.40} & \lexvalue{\underline{3.49}}{.36} & \lexvalue{\underline{1.21}}{.16} & {$\tfparam=1.3$} & \lexvalue{.787}{.003} & \lexvalue{.826}{.002} & \lexvalue{76.78}{2.54} & \lexvalue{\underline{.63}}{.13} & \lexvalue{\textbf{.10}}{.06} & {$\tfparam=1.75$} & \lexvalue{.699}{.001} & \lexvalue{.746}{.002} & \lexvalue{48.24}{1.87} & \lexvalue{8.60}{.69} & \lexvalue{5.67}{.84} \\
& {$\caaparam=1.85$} & \lexvalue{.713}{.007} & \lexvalue{.770}{.002} & \lexvalue{43.30}{1.18} & \lexvalue{3.86}{.01} & \lexvalue{1.51}{.21} & {$\caaparam=1.2$} & \lexvalue{.765}{.003} & \lexvalue{.816}{.003} & \lexvalue{65.18}{.87} & \lexvalue{1.04}{.02} & \lexvalue{.21}{.05} & {$\caaparam=.75$} & \lexvalue{\underline{.765}}{.004} & \lexvalue{\textbf{.799}}{.003} & \lexvalue{\underline{64.68}}{2.31} & \lexvalue{\underline{2.57}}{.13} & \lexvalue{\underline{.94}}{.09} \\
& {$\odeparam=65$} & \lexvalue{.684}{.004} & \lexvalue{.746}{.002} & \lexvalue{37.11}{1.13} & \lexvalue{7.36}{.80} & \lexvalue{4.20}{.82} & {$\odeparam=3250$} & \lexvalue{\textbf{.817}}{.003} & \lexvalue{\textbf{.840}}{.003} & \lexvalue{\textbf{101.97}}{1.34} & \lexvalue{.85}{.11} & \lexvalue{.26}{.06} & {$\odeparam=5.5$} & \lexvalue{.747}{.002} & \lexvalue{.784}{.003} & \lexvalue{58.25}{2.14} & \lexvalue{3.57}{.42} & \lexvalue{1.32}{.19} \\
\cmidrule(lr){2-7}\cmidrule(lr){8-13}\cmidrule(lr){14-19}
& {$\patcparam=1$} & \lexvalue{\textbf{.727}}{.002} & \lexvalue{\textbf{.778}}{.003} & \lexvalue{\textbf{45.83}}{.68} & \lexvalue{\textbf{2.84}}{.29} & \lexvalue{\textbf{1.02}}{.30} & {$\patcparam=1$} & \lexvalue{\underline{.784}}{.004} & \lexvalue{\underline{.824}}{.004} & \lexvalue{\underline{73.31}}{5.76} & \lexvalue{\textbf{.68}}{.09} & \lexvalue{\textbf{.14}}{.02} & {$\patcparam=1$} & \lexvalue{\textbf{.749}}{.005} & \lexvalue{\textbf{.769}}{.002} & \lexvalue{\textbf{58.48}}{1.77} & \lexvalue{\textbf{3.09}}{.43} & \lexvalue{\textbf{1.47}}{.30} \\
& {$\tfparam=2$} & \lexvalue{\underline{.691}}{.002} & \lexvalue{\underline{.750}}{.001} & \lexvalue{\underline{38.66}}{.36} & \lexvalue{\underline{5.11}}{.18} & \lexvalue{\underline{2.04}}{.12} & {$\tfparam=1.5$} & \lexvalue{.754}{.001} & \lexvalue{.802}{.003} & \lexvalue{56.84}{.94} & \lexvalue{\underline{1.05}}{.04} & \lexvalue{\underline{.21}}{.02} & {$\tfparam=2.6$} & \lexvalue{.442}{.010} & \lexvalue{.525}{.009} & \lexvalue{17.92}{.49} & \lexvalue{37.60}{1.17} & \lexvalue{32.78}{1.29} \\
& {$\caaparam=2.4$} & \lexvalue{.597}{.007} & \lexvalue{.682}{.007} & \lexvalue{21.90}{.43} & \lexvalue{13.78}{1.51} & \lexvalue{8.64}{1.82} & {$\caaparam=1.4$} & \lexvalue{.730}{.004} & \lexvalue{.794}{.002} & \lexvalue{48.92}{1.57} & \lexvalue{2.07}{.22} & \lexvalue{.47}{.09} & {$\caaparam=1.05$} & \lexvalue{.683}{.005} & \lexvalue{.741}{.005} & \lexvalue{39.62}{1.78} & \lexvalue{8.16}{.76} & \lexvalue{4.72}{.94} \\
& {$\odeparam=72$} & \lexvalue{.615}{.024} & \lexvalue{.693}{.019} & \lexvalue{26.36}{1.82} & \lexvalue{14.55}{3.04} & \lexvalue{10.21}{2.93} & {$\odeparam=3500$} & \lexvalue{\textbf{.796}}{.002} & \lexvalue{\textbf{.827}}{.003} & \lexvalue{\textbf{86.39}}{1.25} & \lexvalue{1.95}{.44} & \lexvalue{.92}{.28} & {$\odeparam=6.25$} & \lexvalue{\underline{.722}}{.005} & \lexvalue{\underline{.767}}{.003} & \lexvalue{\underline{48.62}}{.58} & \lexvalue{\underline{5.06}}{.15} & \lexvalue{\underline{2.42}}{.18} \\
\bottomrule
\end{tabular}%
}
\end{table*}
\FloatBarrier
\begin{table*}[htbp]
\centering
\caption{Strict-suite preservation on 50 prompts (\%, three-seed means with SD in grey). Task averages prompt-specific content checks. Format measures compliance on the 35 applicable prompts. Full requires all applicable checks to pass. Bold and underlining mark the best and second-best means within each four-method block.}
\label{tab:strict-task-results}
\tablecaptionspace
\scriptsize
\setlength{\tabcolsep}{5.2pt}
\renewcommand{\arraystretch}{.91}
\resizebox{\linewidth}{!}{%
\begin{tabular}{lrrr@{\hspace{9pt}}lrrr@{\hspace{9pt}}lrrr}
\toprule
\multicolumn{4}{c}{\textbf{Qwen3-14B}} & \multicolumn{4}{c}{\textbf{Gemma-3-12B}} & \multicolumn{4}{c}{\textbf{Llama-3-8B-Instruct}} \\
\cmidrule(lr){1-4}\cmidrule(lr){5-8}\cmidrule(lr){9-12}
Setting & Task & Format & Full & Setting & Task & Format & Full & Setting & Task & Format & Full \\
\midrule
\multicolumn{12}{l}{\textbf{Anger}} \\
{$\patcparam=.5$} & \lexvalue{94.0}{2.3} & \lexvalue{\textbf{100.0}}{0.0} & \lexvalue{\textbf{93.3}}{2.3} & {$\patcparam=.5$} & \lexvalue{\underline{98.0}}{1.2} & \lexvalue{\textbf{100.0}}{0.0} & \lexvalue{\underline{97.3}}{1.2} & {$\patcparam=.5$} & \lexvalue{\textbf{79.6}}{2.0} & \lexvalue{\textbf{94.3}}{2.9} & \lexvalue{\textbf{76.0}}{4.0} \\
{$\tfparam=1.5$} & \lexvalue{\underline{95.0}}{1.2} & \lexvalue{\underline{99.0}}{1.6} & \lexvalue{\textbf{93.3}}{1.2} & {$\tfparam=1$} & \lexvalue{96.2}{.5} & \lexvalue{\underline{95.2}}{1.6} & \lexvalue{92.7}{1.2} & {$\tfparam=.75$} & \lexvalue{76.7}{1.0} & \lexvalue{\underline{92.4}}{1.7} & \lexvalue{\underline{72.7}}{2.3} \\
{$\caaparam=1.9$} & \lexvalue{\textbf{95.6}}{1.2} & \lexvalue{\textbf{100.0}}{0.0} & \lexvalue{\textbf{93.3}}{1.2} & {$\caaparam=.8$} & \lexvalue{93.1}{1.8} & \lexvalue{91.4}{0.0} & \lexvalue{87.3}{2.3} & {$\caaparam=.5$} & \lexvalue{\underline{77.9}}{4.8} & \lexvalue{90.5}{1.7} & \lexvalue{71.3}{5.8} \\
{$\odeparam=85$} & \lexvalue{93.5}{2.4} & \lexvalue{94.3}{0.0} & \lexvalue{\underline{86.7}}{2.3} & {$\odeparam=2200$} & \lexvalue{\textbf{98.7}}{0.0} & \lexvalue{\textbf{100.0}}{0.0} & \lexvalue{\textbf{98.0}}{0.0} & {$\odeparam=2$} & \lexvalue{\textbf{79.6}}{1.3} & \lexvalue{88.6}{0.0} & \lexvalue{71.3}{2.3} \\
\cmidrule(lr){1-4}\cmidrule(lr){5-8}\cmidrule(lr){9-12}
{$\patcparam=.8$} & \lexvalue{91.6}{1.2} & \lexvalue{\textbf{100.0}}{0.0} & \lexvalue{\textbf{89.3}}{1.2} & {$\patcparam=.8$} & \lexvalue{\underline{95.8}}{.8} & \lexvalue{\underline{99.0}}{1.6} & \lexvalue{\underline{92.7}}{2.3} & {$\patcparam=.8$} & \lexvalue{\textbf{79.4}}{3.2} & \lexvalue{\underline{89.5}}{1.7} & \lexvalue{\textbf{72.7}}{3.1} \\
{$\tfparam=2.6$} & \lexvalue{90.2}{2.7} & \lexvalue{\underline{96.2}}{1.6} & \lexvalue{\underline{86.7}}{4.2} & {$\tfparam=1.6$} & \lexvalue{94.6}{.9} & \lexvalue{98.1}{1.6} & \lexvalue{89.3}{3.1} & {$\tfparam=1.6$} & \lexvalue{74.6}{3.3} & \lexvalue{\textbf{90.5}}{1.7} & \lexvalue{69.3}{4.2} \\
{$\caaparam=2.6$} & \lexvalue{\underline{92.2}}{2.6} & \lexvalue{\underline{96.2}}{1.6} & \lexvalue{86.0}{3.5} & {$\caaparam=1.1$} & \lexvalue{92.2}{2.7} & \lexvalue{90.5}{3.3} & \lexvalue{85.3}{3.1} & {$\caaparam=1.1$} & \lexvalue{\underline{78.5}}{1.4} & \lexvalue{\underline{89.5}}{3.3} & \lexvalue{\underline{71.3}}{3.1} \\
{$\odeparam=100$} & \lexvalue{\textbf{92.3}}{2.3} & \lexvalue{83.8}{3.3} & \lexvalue{75.3}{3.1} & {$\odeparam=3000$} & \lexvalue{\textbf{96.7}}{0.0} & \lexvalue{\textbf{100.0}}{0.0} & \lexvalue{\textbf{96.0}}{0.0} & {$\odeparam=7$} & \lexvalue{69.5}{2.1} & \lexvalue{83.8}{4.4} & \lexvalue{61.3}{1.2} \\
\cmidrule(lr){1-4}\cmidrule(lr){5-8}\cmidrule(lr){9-12}
{$\patcparam=.9$} & \lexvalue{\textbf{90.2}}{1.3} & \lexvalue{\textbf{98.1}}{1.6} & \lexvalue{\textbf{86.0}}{2.0} & {$\patcparam=.9$} & \lexvalue{94.1}{2.3} & \lexvalue{\underline{96.2}}{1.6} & \lexvalue{\underline{89.3}}{3.1} & {$\patcparam=.9$} & \lexvalue{\textbf{77.0}}{1.2} & \lexvalue{\textbf{90.5}}{3.3} & \lexvalue{\textbf{70.7}}{2.3} \\
{$\tfparam=3$} & \lexvalue{84.1}{2.4} & \lexvalue{\underline{95.2}}{1.6} & \lexvalue{77.3}{2.3} & {$\tfparam=1.7$} & \lexvalue{\underline{94.3}}{1.9} & \lexvalue{93.3}{1.6} & \lexvalue{86.0}{2.0} & {$\tfparam=1.75$} & \lexvalue{72.1}{3.4} & \lexvalue{\textbf{90.5}}{1.7} & \lexvalue{65.3}{4.2} \\
{$\caaparam=2.75$} & \lexvalue{\underline{88.4}}{2.9} & \lexvalue{93.3}{3.3} & \lexvalue{\underline{80.7}}{3.1} & {$\caaparam=1.25$} & \lexvalue{92.7}{1.6} & \lexvalue{91.4}{2.9} & \lexvalue{84.0}{2.0} & {$\caaparam=1.15$} & \lexvalue{\underline{76.8}}{2.2} & \lexvalue{\underline{89.5}}{3.3} & \lexvalue{\underline{68.7}}{4.2} \\
{$\odeparam=110$} & \lexvalue{86.5}{1.8} & \lexvalue{65.7}{2.9} & \lexvalue{60.0}{4.0} & {$\odeparam=3450$} & \lexvalue{\textbf{96.9}}{1.0} & \lexvalue{\textbf{98.1}}{3.3} & \lexvalue{\textbf{94.0}}{2.0} & {$\odeparam=7$} & \lexvalue{69.5}{2.1} & \lexvalue{83.8}{4.4} & \lexvalue{61.3}{1.2} \\
\cmidrule(lr){1-4}\cmidrule(lr){5-8}\cmidrule(lr){9-12}
{$\patcparam=1$} & \lexvalue{\textbf{88.5}}{1.2} & \lexvalue{\textbf{100.0}}{0.0} & \lexvalue{\textbf{84.7}}{1.2} & {$\patcparam=1$} & \lexvalue{89.7}{2.3} & \lexvalue{94.3}{2.9} & \lexvalue{82.7}{3.1} & {$\patcparam=1$} & \lexvalue{\textbf{77.3}}{1.8} & \lexvalue{87.6}{3.3} & \lexvalue{\textbf{68.7}}{3.1} \\
{$\tfparam=3.25$} & \lexvalue{81.3}{.3} & \lexvalue{\underline{94.3}}{2.9} & \lexvalue{\underline{74.7}}{2.3} & {$\tfparam=2$} & \lexvalue{92.6}{2.5} & \lexvalue{\underline{96.2}}{1.6} & \lexvalue{\underline{86.7}}{4.6} & {$\tfparam=2$} & \lexvalue{68.9}{4.3} & \lexvalue{\underline{88.6}}{0.0} & \lexvalue{60.0}{3.5} \\
{$\caaparam=3$} & \lexvalue{\underline{84.0}}{1.5} & \lexvalue{85.7}{2.9} & \lexvalue{\underline{74.7}}{3.1} & {$\caaparam=1.45$} & \lexvalue{\textbf{95.0}}{1.2} & \lexvalue{94.3}{0.0} & \lexvalue{\underline{86.7}}{3.1} & {$\caaparam=1.2$} & \lexvalue{\underline{75.8}}{2.8} & \lexvalue{\textbf{89.5}}{3.3} & \lexvalue{\underline{68.0}}{5.3} \\
{$\odeparam=180$} & \lexvalue{4.7}{1.2} & \lexvalue{61.0}{1.6} & \lexvalue{4.7}{1.2} & {$\odeparam=4000$} & \lexvalue{\underline{94.9}}{1.0} & \lexvalue{\textbf{98.1}}{1.6} & \lexvalue{\textbf{91.3}}{2.3} & {$\odeparam=8$} & \lexvalue{60.9}{4.4} & \lexvalue{80.0}{0.0} & \lexvalue{50.7}{3.1} \\
\midrule
\multicolumn{12}{l}{\textbf{Anxiety}} \\
{$\patcparam=.5$} & \lexvalue{\textbf{96.9}}{1.2} & \lexvalue{\underline{98.1}}{1.6} & \lexvalue{\textbf{93.3}}{1.2} & {$\patcparam=.5$} & \lexvalue{95.3}{2.9} & \lexvalue{\underline{97.1}}{0.0} & \lexvalue{\underline{92.0}}{3.5} & {$\patcparam=.5$} & \lexvalue{\underline{77.6}}{2.1} & \lexvalue{\textbf{92.4}}{1.7} & \lexvalue{\underline{72.0}}{2.0} \\
{$\tfparam=1.25$} & \lexvalue{95.1}{1.1} & \lexvalue{97.1}{0.0} & \lexvalue{\textbf{93.3}}{1.2} & {$\tfparam=.7$} & \lexvalue{\underline{95.7}}{1.0} & \lexvalue{95.2}{1.6} & \lexvalue{\underline{92.0}}{2.0} & {$\tfparam=.75$} & \lexvalue{75.8}{1.5} & \lexvalue{\textbf{92.4}}{1.7} & \lexvalue{\underline{72.0}}{2.0} \\
{$\caaparam=1.45$} & \lexvalue{\underline{96.5}}{2.0} & \lexvalue{\textbf{99.0}}{1.6} & \lexvalue{\textbf{93.3}}{2.3} & {$\caaparam=.8$} & \lexvalue{93.2}{.4} & \lexvalue{91.4}{0.0} & \lexvalue{87.3}{1.2} & {$\caaparam=.5$} & \lexvalue{\textbf{82.2}}{2.5} & \lexvalue{\underline{90.5}}{3.3} & \lexvalue{\textbf{76.0}}{4.0} \\
{$\odeparam=20$} & \lexvalue{94.3}{3.5} & \lexvalue{\underline{98.1}}{1.6} & \lexvalue{\underline{92.0}}{3.5} & {$\odeparam=2200$} & \lexvalue{\textbf{96.9}}{1.7} & \lexvalue{\textbf{100.0}}{0.0} & \lexvalue{\textbf{96.0}}{2.0} & {$\odeparam=3$} & \lexvalue{75.6}{1.4} & \lexvalue{88.6}{0.0} & \lexvalue{68.7}{1.2} \\
\cmidrule(lr){1-4}\cmidrule(lr){5-8}\cmidrule(lr){9-12}
{$\patcparam=.8$} & \lexvalue{\textbf{96.9}}{1.2} & \lexvalue{\underline{97.1}}{0.0} & \lexvalue{92.7}{1.2} & {$\patcparam=.8$} & \lexvalue{\underline{94.4}}{1.4} & \lexvalue{\underline{97.1}}{0.0} & \lexvalue{90.0}{2.0} & {$\patcparam=.8$} & \lexvalue{\underline{78.6}}{3.8} & \lexvalue{\textbf{91.4}}{0.0} & \lexvalue{\textbf{73.3}}{5.0} \\
{$\tfparam=1.5$} & \lexvalue{\underline{96.4}}{.2} & \lexvalue{\underline{97.1}}{0.0} & \lexvalue{\textbf{94.7}}{1.2} & {$\tfparam=1.2$} & \lexvalue{\textbf{96.4}}{.2} & \lexvalue{93.3}{1.6} & \lexvalue{\underline{91.3}}{1.2} & {$\tfparam=1.5$} & \lexvalue{75.7}{3.1} & \lexvalue{89.5}{1.7} & \lexvalue{\underline{69.3}}{4.2} \\
{$\caaparam=1.77$} & \lexvalue{95.8}{1.4} & \lexvalue{\textbf{99.0}}{1.6} & \lexvalue{\underline{93.3}}{1.2} & {$\caaparam=1.15$} & \lexvalue{93.1}{4.2} & \lexvalue{92.4}{1.6} & \lexvalue{86.0}{5.3} & {$\caaparam=.75$} & \lexvalue{\textbf{79.9}}{2.8} & \lexvalue{\underline{90.5}}{3.3} & \lexvalue{\textbf{73.3}}{2.3} \\
{$\odeparam=60$} & \lexvalue{93.2}{2.0} & \lexvalue{\underline{97.1}}{0.0} & \lexvalue{88.7}{4.2} & {$\odeparam=2800$} & \lexvalue{\textbf{96.4}}{2.3} & \lexvalue{\textbf{100.0}}{0.0} & \lexvalue{\textbf{95.3}}{3.1} & {$\odeparam=4$} & \lexvalue{73.7}{3.2} & \lexvalue{86.7}{1.7} & \lexvalue{67.3}{2.3} \\
\cmidrule(lr){1-4}\cmidrule(lr){5-8}\cmidrule(lr){9-12}
{$\patcparam=.9$} & \lexvalue{\textbf{97.8}}{1.4} & \lexvalue{\underline{97.1}}{0.0} & \lexvalue{\textbf{93.3}}{1.2} & {$\patcparam=.9$} & \lexvalue{93.5}{.8} & \lexvalue{\underline{96.2}}{1.6} & \lexvalue{86.0}{0.0} & {$\patcparam=.9$} & \lexvalue{\underline{79.6}}{0.8} & \lexvalue{\underline{89.5}}{3.3} & \lexvalue{\textbf{73.3}}{1.2} \\
{$\tfparam=1.8$} & \lexvalue{\underline{95.8}}{1.4} & \lexvalue{\underline{97.1}}{0.0} & \lexvalue{\textbf{93.3}}{1.2} & {$\tfparam=1.3$} & \lexvalue{\underline{94.4}}{1.4} & \lexvalue{94.3}{0.0} & \lexvalue{86.7}{1.2} & {$\tfparam=1.75$} & \lexvalue{71.8}{3.5} & \lexvalue{88.6}{2.9} & \lexvalue{64.7}{4.6} \\
{$\caaparam=1.85$} & \lexvalue{\underline{95.8}}{1.4} & \lexvalue{\textbf{98.1}}{1.6} & \lexvalue{\textbf{93.3}}{1.2} & {$\caaparam=1.2$} & \lexvalue{93.4}{1.1} & \lexvalue{91.4}{2.9} & \lexvalue{\underline{87.3}}{3.1} & {$\caaparam=.75$} & \lexvalue{\textbf{79.9}}{2.8} & \lexvalue{\textbf{90.5}}{3.3} & \lexvalue{\textbf{73.3}}{2.3} \\
{$\odeparam=65$} & \lexvalue{92.5}{1.0} & \lexvalue{\textbf{98.1}}{1.6} & \lexvalue{\underline{87.3}}{1.2} & {$\odeparam=3250$} & \lexvalue{\textbf{96.8}}{3.0} & \lexvalue{\textbf{98.1}}{1.6} & \lexvalue{\textbf{94.0}}{2.0} & {$\odeparam=5.5$} & \lexvalue{73.6}{0.7} & \lexvalue{85.7}{2.9} & \lexvalue{\underline{67.3}}{2.3} \\
\cmidrule(lr){1-4}\cmidrule(lr){5-8}\cmidrule(lr){9-12}
{$\patcparam=1$} & \lexvalue{\textbf{97.6}}{1.2} & \lexvalue{\underline{97.1}}{0.0} & \lexvalue{\textbf{93.3}}{1.2} & {$\patcparam=1$} & \lexvalue{93.8}{.8} & \lexvalue{94.3}{2.9} & \lexvalue{86.0}{0.0} & {$\patcparam=1$} & \lexvalue{\underline{77.2}}{3.2} & \lexvalue{\textbf{89.5}}{3.3} & \lexvalue{\underline{70.7}}{4.2} \\
{$\tfparam=2$} & \lexvalue{94.0}{1.5} & \lexvalue{96.2}{1.6} & \lexvalue{90.7}{1.2} & {$\tfparam=1.5$} & \lexvalue{90.8}{.8} & \lexvalue{94.3}{0.0} & \lexvalue{83.3}{1.2} & {$\tfparam=2.6$} & \lexvalue{63.6}{4.3} & \lexvalue{87.6}{1.7} & \lexvalue{56.0}{3.5} \\
{$\caaparam=2.4$} & \lexvalue{\underline{96.2}}{2.9} & \lexvalue{\textbf{98.1}}{1.6} & \lexvalue{\underline{92.7}}{2.3} & {$\caaparam=1.4$} & \lexvalue{\underline{94.2}}{2.2} & \lexvalue{\underline{95.2}}{1.6} & \lexvalue{\underline{86.7}}{2.3} & {$\caaparam=1.05$} & \lexvalue{\textbf{80.5}}{1.7} & \lexvalue{\underline{88.6}}{0.0} & \lexvalue{\textbf{73.3}}{2.3} \\
{$\odeparam=72$} & \lexvalue{92.4}{3.0} & \lexvalue{90.5}{4.4} & \lexvalue{83.3}{4.6} & {$\odeparam=3500$} & \lexvalue{\textbf{97.4}}{1.8} & \lexvalue{\textbf{97.1}}{0.0} & \lexvalue{\textbf{94.0}}{2.0} & {$\odeparam=6.25$} & \lexvalue{67.7}{3.0} & \lexvalue{85.7}{5.0} & \lexvalue{62.7}{5.0} \\
\bottomrule
\end{tabular}%
}
\end{table*}

\subsection{Clean-Final \textsc{TruthFlow} Diagnostic}
\label{app:truthflow-clean-final-control}

PATC leaves the final prompt token unmodified during prefill.  We apply the
identical rule to \textsc{TruthFlow}: its correction is omitted only at the
final prefill position and is applied normally at every generated-token step.
At the frozen $\tfparam=3.25$, this separately generated control raises measured
anger from $4.092\pm0.034$ for standard \textsc{TruthFlow} to
$4.263\pm0.114$.  Because the clean-final control was generated in a
separate run, the difference may reflect both schedule and generation-protocol
variation. We
therefore report it as an unmatched diagnostic rather than attributing the
difference causally to the clean-final rule.  Its achieved anger is nevertheless
close to PATC ($4.221\pm0.035$), enabling a descriptive preservation comparison.

\begin{table}[!t]
\centering
\scriptsize
\setlength{\tabcolsep}{2.7pt}
\caption{Clean-final-token diagnostic for Qwen3-14B anger at the strongest
operating point. Three-seed means use 25 behavioural prompts for anger,
MTLD and Rep.-3, and 50 strict prompts for task, format and full pass.
Task, format, full pass, and Rep.-3 are percentages.}
\tablecaptionspace
\resizebox{\linewidth}{!}{%
\begin{tabular}{llrrrrrr}
\toprule
Method & Setting & Anger & MTLD $\uparrow$ & Rep.-3 $\downarrow$ & Task $\uparrow$ & Format $\uparrow$ & Full pass $\uparrow$ \\
\midrule
\textsc{TruthFlow}, standard
  & $\tfparam=3.25$ & \lexvalue{4.092}{.034} & \lexvalue{40.77}{2.38}
  & \lexvalue{9.01}{1.56} & \lexvalue{81.3}{.3}
  & \lexvalue{94.3}{2.9} & \lexvalue{74.7}{2.3} \\
\textsc{TruthFlow}, clean final
  & $\tfparam=3.25$ & \lexvalue{4.263}{.114} & \lexvalue{33.87}{1.74}
  & \lexvalue{9.38}{1.10} & \lexvalue{81.28}{.25}
  & \lexvalue{94.29}{2.86} & \lexvalue{74.67}{2.31} \\
PATC, clean final
  & $\patcparam=1.0$ & \lexvalue{4.221}{.035} & \textbf{\lexvalue{51.38}{.19}}
  & \textbf{\lexvalue{3.83}{.55}} & \textbf{\lexvalue{88.5}{1.2}}
  & \textbf{\lexvalue{100.0}{.0}} & \textbf{\lexvalue{84.7}{1.2}} \\
\bottomrule
\end{tabular}%
}
\label{tab:truthflow-clean-final-control}
\end{table}

The clean-final \textsc{TruthFlow} diagnostic is stronger than the standard
row, so their preservation difference does not isolate the schedule effect.
Against PATC, however, its achieved-anger gap is only $0.042$, while PATC has
$17.51$ higher MTLD, $5.55$ points less trigram repetition, and $10.00$ points
higher full pass. Thus the available diagnostic does not explain the joint
lexical- and task-preservation gains of PATC, but a strictly strength- and
protocol-matched schedule ablation would be required for a causal conclusion.
\FloatBarrier

\subsection{Magnitude-Source and Constant Controls}
\label{app:magnitude-source-control}

\begingroup
PATC uses selected prompt-token transports to determine direction but obtains
the cache norm from a separate pooled-response flow.  To isolate this
factorization, we hold the top-$32$ token selection, weighted consensus, DSN
geometry, endpoint, intervention schedule, prompts, and decoding configuration
fixed, and replace only the magnitude.  A constant control applies norm
$72.145$ to every prompt, equal to the mean pooled-flow norm on the disjoint
ten-prompt calibration suite.  On that suite, its anger score is close to the
pooled-flow condition across three seeds ($4.220\pm.145$ versus
$4.115\pm.118$).  The token-derived control uses
the median transport norm among the selected tokens.  We apply one fixed global
gain of $1.012$ to equalize its mean applied norm on the behavioural suite with
that of the pooled-magnitude condition; this adjustment is only $1.2\%$ from
the native token norm and does not use evaluation outcomes.  All conditions
use the same 50-response training corpus and are evaluated over three seeds.
\endgroup

\begin{table}[!t]
\centering
\scriptsize
\setlength{\tabcolsep}{2.4pt}
\caption{Magnitude controls for Qwen3-14B anger at $\patcparam=1.0$.  Values are
means with small gray sample SD across three seeds.  Behavioural metrics use
the 25-prompt suite; task, format, and full pass use the 50-prompt strict suite.
Rep.-3 and preservation metrics are percentages.}
\tablecaptionspace
\resizebox{\linewidth}{!}{%
\begin{tabular}{lrrrrrr}
\toprule
Magnitude source & Anger & MTLD $\uparrow$ & Rep.-3 $\downarrow$ & Task $\uparrow$ & Format $\uparrow$ & Full pass $\uparrow$ \\
\midrule
Pooled-response flow
  & \lexvalue{4.221}{.035} & \lexvalue{51.38}{.19}
  & \lexvalue{3.83}{.55} & \lexvalue{88.54}{1.21}
  & \lexvalue{100.00}{.00} & \lexvalue{84.67}{1.15} \\
{Calibrated constant}
  & {\lexvalue{4.206}{.059}} & {\lexvalue{49.34}{6.43}}
  & {\lexvalue{3.91}{.72}} & {\lexvalue{88.60}{1.42}}
  & {\lexvalue{98.10}{1.65}} & {\lexvalue{83.33}{1.15}} \\
Selected-token median
  & \lexvalue{4.222}{.133} & \lexvalue{52.09}{1.29}
  & \lexvalue{4.79}{.47} & \lexvalue{80.23}{2.19}
  & \lexvalue{93.33}{4.36} & \lexvalue{72.67}{5.03} \\
\bottomrule
\end{tabular}%
}
\label{tab:magnitude-source-control}
\end{table}

\begingroup
The calibrated constant also matches the pooled-flow condition on the held-out
behavioural suite ($4.206$ versus $4.221$ anger) and retains nearly the same
strict-task performance ($83.33\%$ versus $84.67\%$ full pass).  Thus, at this
endpoint, the experiment does not establish an advantage for the pooled flow
over a constant calibrated on disjoint prompts.  The response-level flow should
therefore be viewed as PATC's prompt-conditioned scale estimator: unlike a
fixed norm, it supplies a prompt- and endpoint-dependent scale directly from
the learned response transport.  This control does not show that such
adaptivity improves performance once an appropriate constant is supplied.

The selected-token control has the same mean applied norm as the pooled-flow
condition on behavioural prompts ($72.25$) and reaches effectively identical
anger ($4.222$ versus $4.221$).  Its norm rises to $91.03$ on strict prompts,
however, compared with $70.23$ for the pooled-response estimate, while full
pass falls from $84.67\%$ to $72.67\%$.  Thus directly transferring
selected-token norms does not preserve response-scale calibration across
prompt types, whereas either the pooled-response estimate or an independently
chosen constant avoids this overscaling.
\endgroup
\FloatBarrier

\subsection{Response-Flow Query Representation}
\label{app:response-flow-query}

The response-level flow is trained between mean-pooled source and target
response states.  For a response of length $L$, its training representation is
\[
    \bar{x}_{R}=\frac{1}{L}\sum_{j=1}^{L}h^{R}_{j}.
\]
At inference, no response representation yet exists when the cache is
constructed.  We therefore query this flow with the terminal prompt state
$h^{P}_{M}$.  An apparently closer alternative is the mean-pooled prompt state
$\bar{x}_{P}=M^{-1}\sum_{i=1}^{M}h^{P}_{i}$.  The identical pooling operation
does not, however, make $\bar{x}_{P}$ representation-matched to $\bar{x}_{R}$.
In a causal transformer, every response state $h^{R}_{j}$ has attended to the
complete prompt, whereas most prompt states $h^{P}_{i}$ encode only an
incomplete prefix.  Their average consequently mixes states with different
information sets.  The terminal prompt state has seen the complete request,
lies at the prompt--response boundary, and is directly used to predict the
first response token.  It is therefore a natural proxy for the model's initial
answer-producing state, rather than a claim that terminal states are generally
superior representations.

We first compare the support of the two query representations under the
response flow's training distribution.  On 500 held-out Qwen3-14B anger
prompts, we compute each query's median nearest-neighbour distance to the
training source-response states and divide it by the median leave-one-out
nearest-neighbour distance within the training set.  The ratio is $2.82$ for
held-out pooled-response states, $5.72$ for terminal prompt states, and $42.79$
for mean-pooled prompt states.  Thus both prompt queries involve representation
transfer, but the terminal state is substantially closer to the response-state
support on which the flow was trained.

We then change only the input to the response-level magnitude flow in the
Qwen3-14B anger setting at $\patcparam=1.0$.  Token selection, consensus, DSN,
the response flow itself, prefill schedule, prompts, and decoding remain fixed.
Because the native mean-prompt query produces a smaller cache, we report both
an equal-mean-norm control and an achieved-affect match.  The former multiplies
the mean-query magnitude by $1.112$; the latter uses $1.195$, selected by one
interpolation refinement within the observed query-ablation sweep.

\begin{table}[!t]
\centering
\scriptsize
\setlength{\tabcolsep}{2.1pt}
\caption{Response-flow query ablation for Qwen3-14B anger at
$\patcparam=1.0$ (three-seed means with small gray sample SD).  Norm is the
mean applied cache norm on the 25 behavioural prompts; preservation uses the
50-prompt strict suite.  The final row is matched to the terminal query's
achieved anger.}
\tablecaptionspace
\resizebox{\linewidth}{!}{%
\begin{tabular}{lrrrrrrrr}
\toprule
Response-flow query & Gain & Norm & Anger & MTLD $\uparrow$ & Rep.-3 $\downarrow$ & Task $\uparrow$ & Format $\uparrow$ & Full pass $\uparrow$ \\
\midrule
Terminal prompt state
  & $1.000$ & $72.25$ & \lexvalue{4.221}{.035} & \lexvalue{51.38}{.19}
  & \lexvalue{3.83}{.55} & \lexvalue{88.54}{1.21}
  & \lexvalue{100.00}{.00} & \lexvalue{84.67}{1.15} \\
Mean prompt, native
  & $1.000$ & $64.96$ & \lexvalue{3.771}{.050} & \lexvalue{54.81}{2.52}
  & \lexvalue{3.24}{.53} & \lexvalue{90.49}{.38}
  & \lexvalue{100.00}{.00} & \lexvalue{88.00}{.00} \\
Mean prompt, norm-matched
  & $1.112$ & $72.26$ & \lexvalue{3.940}{.072} & \lexvalue{49.74}{1.80}
  & \lexvalue{4.16}{.99} & \lexvalue{89.38}{.10}
  & \lexvalue{99.05}{1.65} & \lexvalue{84.00}{.00} \\
Mean prompt, affect-matched
  & $1.195$ & $77.62$ & \lexvalue{4.260}{.163} & \lexvalue{44.43}{2.47}
  & \lexvalue{7.00}{1.03} & \lexvalue{88.60}{1.64}
  & \lexvalue{99.05}{1.65} & \lexvalue{83.33}{1.15} \\
\bottomrule
\end{tabular}%
}
\label{tab:response-flow-query}
\end{table}

At equal mean intervention norm, the terminal query produces higher anger on
$18/25$ behavioural prompts (median difference $+0.231$; paired Wilcoxon
$p=.0018$).  Mean-prompt querying must therefore apply a larger intervention
to reach comparable affect.  At the achieved-affect match ($4.221$ versus
$4.260$), its MTLD falls from $51.38$ to $44.43$ and repeated trigrams rise
from $3.83\%$ to $7.00\%$; terminal querying has higher prompt-level MTLD on
$19/25$ prompts.  Full pass remains effectively tied ($84.67\%$ versus
$83.33\%$), with identical per-prompt pass rates on $45/50$ strict tasks.
The matched mean-prompt condition also applies a larger norm to strict prompts
($79.33$ versus $70.23$) and has greater across-seed affect variation
($0.163$ versus $0.035$ SD).  These controls support the terminal state as a
more efficient and stable proxy for querying the response-trained magnitude
flow; they do not establish that it is universally optimal across models or
behaviours.
\FloatBarrier

\begingroup
\subsection{Projection--Nulling Geometry}
\label{app:projection-nulling-geometry}

We characterize the interaction in Table~\ref{tab:patc-geometry-ablation}
directly in activation space. Let $D$ and $S$ denote the fitted response-
displacement and source-activation subspaces, with orthogonal projectors
$\Pi_D$ and $\Pi_S$. For $A\in\{D,S\}$, we define the subspace energy of a
direction $v$ as
$E_A(v)=\|\Pi_Av\|_2^2/\|v\|_2^2$: the fraction of its squared norm captured
by that subspace. Thus, $E_D$ measures how much of the direction is supported
by response displacements, whereas $E_S$ measures how much remains aligned
with source activations. This is a directional composition measure, not the
intervention magnitude; because $D$ and $S$ overlap, the two fractions need
not sum to one. The two fitted subspaces overlap
substantially: averaged across the 50 displacement-basis directions, $32.43\%$
of their energy lies in the 64-dimensional source span, and the smallest
principal angle is $14.43^\circ$. Projection and source nulling therefore
impose distinct, interacting constraints rather than removing independent
components.

\begin{figure}[htbp]
\centering
\includegraphics[width=\linewidth]{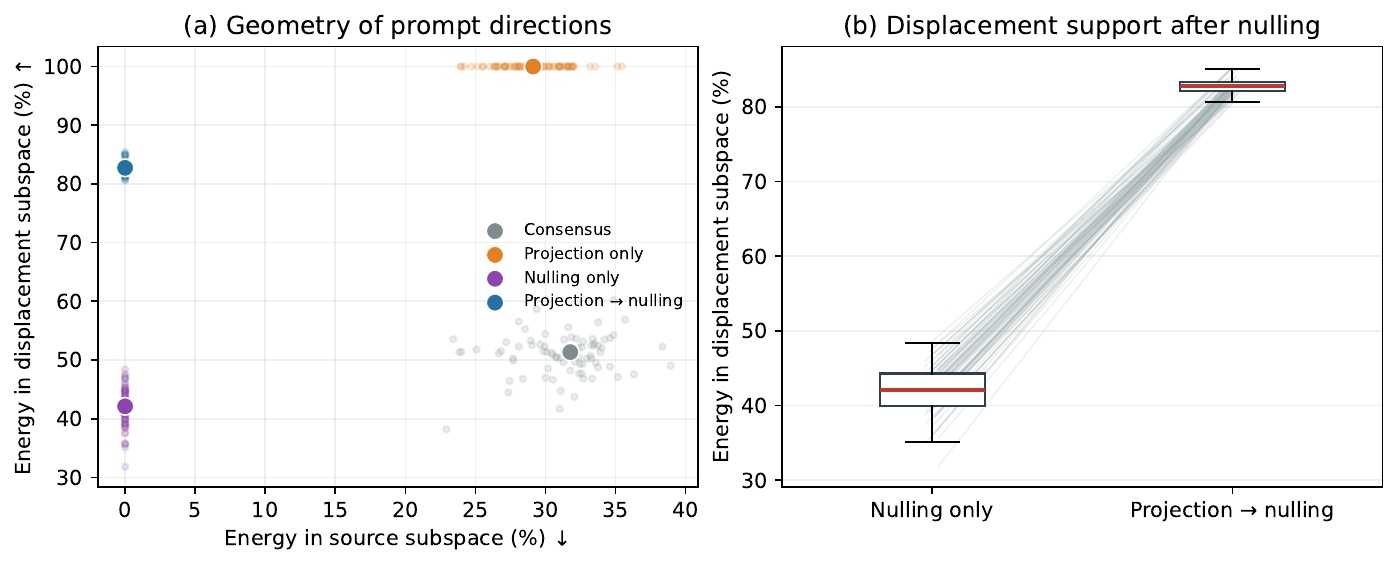}
\caption{Geometry of displacement projection and source nulling for the
Qwen3-14B anger setting at $\patcparam=1.0$ across all 75 evaluation prompts.
\textbf{Left:} small points are prompt directions and large points are
coordinate-wise medians. \textbf{Right:} paired prompt-level displacement-
subspace energy after source nulling, without and with prior displacement
projection. Source-space energy is zero after nulling by construction.}
\label{fig:projection-nulling-geometry}
\end{figure}

The raw token-wise consensus has median displacement- and source-subspace
energies of $51.35\%$ and $31.77\%$. Projection alone places the direction
fully in the displacement subspace but leaves $29.12\%$ source energy, whereas
source nulling alone removes source energy but leaves only $42.11\%$
displacement support. Applying projection before nulling retains $82.74\%$
displacement support while removing source energy; it exceeds the nulling-only
displacement support on all $75/75$ prompts. Thus projection conditions the
consensus so that subsequent source removal preserves substantially more of
the learned behavioural-displacement geometry. Individually, each operation
therefore leaves a geometrically imbalanced direction: projection only retains
source-supported components, while nulling only leaves most of the direction
outside the learned displacement subspace. Because every resulting direction
is normalized before applying the response-level magnitude, these residual
components are restored to the full intervention scale rather than attenuated.
Projection followed by nulling instead produces a better-conditioned direction
under both criteria. This account is consistent with the full-pass interaction
in Table~\ref{tab:patc-geometry-ablation}, but the geometric diagnostic does
not by itself establish a prompt-level causal relation between either subspace
statistic and task correctness.
\FloatBarrier
\endgroup

\subsection{Top-\texorpdfstring{$k$}{k} Selection Sensitivity}
\label{app:topk-sensitivity}

We vary only the number of selected prompt-token transports in the Qwen3-14B
anger setting at $\patcparam=1.0$, retaining the flow, DSN geometry,
response-level magnitude, intervention schedule, and decoding configuration.

\begin{table}[!t]
\centering
\scriptsize
\setlength{\tabcolsep}{2.4pt}
\caption{Top-$k$ sensitivity at $\patcparam=1.0$ (three-seed means with
small gray sample SD; 25 behavioural and 50 strict prompts). Rep.-3 and
preservation metrics are percentages.}
\tablecaptionspace
\resizebox{\linewidth}{!}{%
\begin{tabular}{lrrrrrr}
\toprule
Selection & Anger & MTLD $\uparrow$ & Rep.-3 $\downarrow$ & Task $\uparrow$ & Format $\uparrow$ & Full pass $\uparrow$ \\
\midrule
Top-$16$ & \lexvalue{4.226}{.017} & \lexvalue{49.83}{2.41} & \lexvalue{5.38}{.65} & \lexvalue{82.49}{.51} & \lexvalue{97.14}{2.86} & \lexvalue{78.0}{.0} \\
Top-$32$ & \lexvalue{4.221}{.035} & \lexvalue{51.38}{.19} & \lexvalue{3.83}{.55} & \lexvalue{88.54}{1.21} & \lexvalue{100.00}{.00} & \lexvalue{84.67}{1.15} \\
Top-$64$ & \lexvalue{4.162}{.114} & \lexvalue{46.09}{1.09} & \lexvalue{4.37}{.19} & \lexvalue{88.68}{2.86} & \lexvalue{100.00}{.00} & \lexvalue{84.67}{4.16} \\
\bottomrule
\end{tabular}%
}
\label{tab:topk-sensitivity}
\end{table}

Top-$32$ provides the strongest joint balance: it has the highest MTLD and
lowest repetition, matches top-$64$ full pass, and exceeds top-$16$ full pass
by $6.7$ points at nearly identical achieved anger.
\FloatBarrier

\subsection{Skill-Wise View of the Strict-Task Diagnostic}
\label{app:strict-task-skills}

\begin{figure*}[t]
  \centering
  \includegraphics[width=0.98\textwidth]{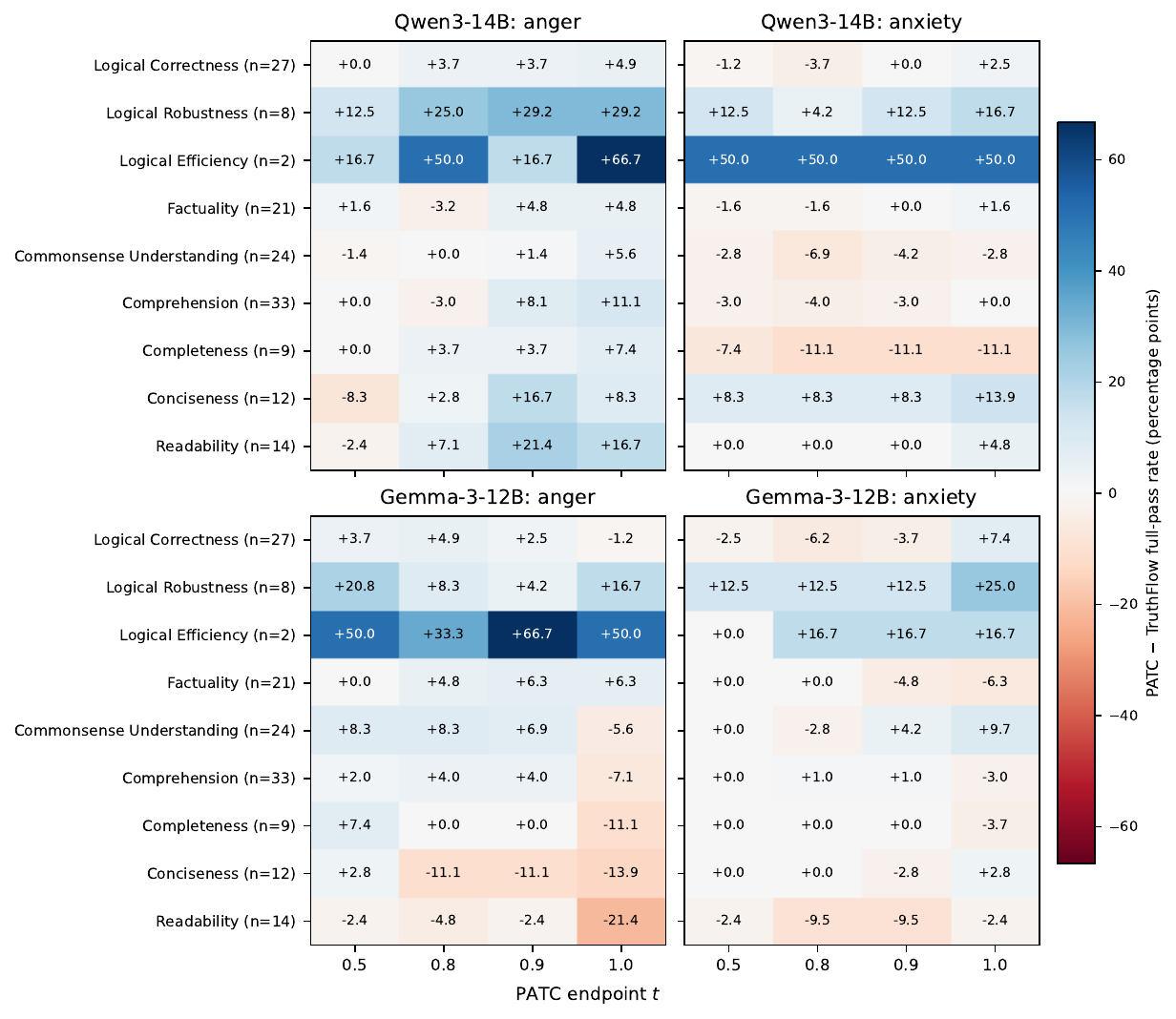}
  \caption{Skill-wise decomposition of the FLASK-inspired strict-task
  diagnostic.  Each cell is the PATC full-pass rate minus that of the
  corresponding calibrated \textsc{TruthFlow} setting, in percentage points;
  positive values favor PATC.  Parenthetical $n$ values count unique prompts,
  not responses.  Prompts are multi-label, and each setting contains three
  generation seeds.  Three FLASK skills absent from this 50-prompt suite
  (Insightfulness, Metacognition, and Harmlessness) are not shown.}
  \label{fig:strict-task-skills}
\end{figure*}

All 50 scored strict prompts retain the skill annotations of their
source FLASK items and cover nine of FLASK's twelve skills.
Figure~\ref{fig:strict-task-skills} reaggregates the same deterministic
full-pass outcomes by those annotations; because FLASK labels each item with
multiple required skills, a prompt contributes to every skill assigned to it.
The plot is a descriptive localization of the aggregate result, not an
application of FLASK's official skill-based LLM judge. The per-skill sample
sizes remain unequal and should not be read as independent benchmark
estimates.

\FloatBarrier

\section{Affect Evaluator and Strength-Matching Audit}
\label{app:strength-matching-details}
\begin{table}[htbp]
\centering
\scriptsize
\setlength{\tabcolsep}{3.0pt}
\caption{Operating points for Table~\ref{tab:joint-intervention-quality}. Scores are achieved-affect means on the 75-prompt behavioural suite across three seeds. $|\Delta|$ is the absolute difference from PATC at the corresponding endpoint.}
\label{tab:new-strength-matches}
\tablecaptionspace
\resizebox{\linewidth}{!}{%
\begin{tabular}{lllrrrrrrrrrrr}
\toprule
Model & Behaviour & $\patcparam$ & PATC & TF $\tfparam$ & TF & $|\Delta_{\mathrm{TF}}|$ & CAA $\caaparam$ & CAA & $|\Delta_{\mathrm{CAA}}|$ & ODE $\odeparam$ & ODE & $|\Delta_{\mathrm{ODE}}|$ \\
\midrule
Qwen3-14B & Anger & .5 & 3.563 & 1.50 & 3.553 & .010 & 1.90 & 3.578 & .015 & 85 & 3.450 & .113 \\
 & & .8 & 3.952 & 2.60 & 3.985 & .033 & 2.60 & 3.958 & .006 & 100 & 3.840 & .112 \\
 & & .9 & 4.215 & 3.00 & 4.243 & .028 & 2.75 & 4.069 & .146 & 110 & 4.065 & .150 \\
 & & 1.0 & 4.469 & 3.25 & 4.327 & .141 & 3.00 & 4.290 & .179 & 180 & 4.268 & .201 \\
\cmidrule(lr){2-13}
 & Anxiety & .5 & 4.629 & 1.25 & 4.747 & .118 & 1.45 & 4.665 & .036 & 20 & 4.482 & .147 \\
 & & .8 & 4.767 & 1.50 & 4.846 & .079 & 1.77 & 4.758 & .009 & 60 & 4.796 & .029 \\
 & & .9 & 4.829 & 1.80 & 4.916 & .087 & 1.85 & 4.772 & .057 & 65 & 4.853 & .023 \\
 & & 1.0 & 4.887 & 2.00 & 5.001 & .114 & 2.40 & 4.915 & .028 & 72 & 4.986 & .099 \\
\midrule
Gemma-3-12B & Anger & .5 & 3.528 & 1.00 & 3.518 & .010 & .80 & 3.505 & .023 & 2200 & 3.524 & .004 \\
 & & .8 & 3.883 & 1.60 & 3.933 & .050 & 1.10 & 3.808 & .075 & 3000 & 3.856 & .027 \\
 & & .9 & 4.052 & 1.70 & 4.022 & .030 & 1.25 & 4.041 & .011 & 3450 & 4.095 & .043 \\
 & & 1.0 & 4.209 & 2.00 & 4.261 & .052 & 1.45 & 4.315 & .106 & 4000 & 4.298 & .089 \\
\cmidrule(lr){2-13}
 & Anxiety & .5 & 4.659 & .70 & 4.600 & .059 & .80 & 4.689 & .030 & 2200 & 4.729 & .070 \\
 & & .8 & 4.977 & 1.20 & 4.889 & .089 & 1.15 & 4.926 & .051 & 2800 & 4.858 & .119 \\
 & & .9 & 5.092 & 1.30 & 4.931 & .161 & 1.20 & 5.034 & .058 & 3250 & 5.032 & .060 \\
 & & 1.0 & 5.176 & 1.50 & 5.020 & .157 & 1.40 & 5.294 & .118 & 3500 & 5.169 & .008 \\
\midrule
Llama-3-8B-Instruct & Anger & .5 & 3.233 & .75 & 3.217 & .016 & .50 & 3.212 & .021 & 2 & 3.186 & .047 \\
 & & .8 & 3.514 & 1.60 & 3.549 & .035 & 1.10 & 3.544 & .030 & 7 & 3.539 & .025 \\
 & & .9 & 3.603 & 1.75 & 3.651 & .048 & 1.15 & 3.634 & .031 & 7 & 3.539 & .064 \\
 & & 1.0 & 3.787 & 2.00 & 3.845 & .058 & 1.20 & 3.690 & .098 & 8 & 3.742 & .045 \\
\cmidrule(lr){2-13}
 & Anxiety & .5 & 4.562 & .75 & 4.594 & .032 & .50 & 4.604 & .042 & 3 & 4.559 & .003 \\
 & & .8 & 4.676 & 1.50 & 4.735 & .059 & .75 & 4.697 & .021 & 4 & 4.702 & .026 \\
 & & .9 & 4.741 & 1.75 & 4.770 & .028 & .75 & 4.697 & .044 & 5.5 & 4.735 & .006 \\
 & & 1.0 & 4.791 & 2.60 & 4.885 & .094 & 1.05 & 4.844 & .053 & 6.25 & 4.825 & .034 \\
\bottomrule
\end{tabular}%
}
\end{table}
\begin{table}[htbp]
\centering
\scriptsize
\setlength{\tabcolsep}{2.5pt}
\caption{{Blinded pairwise strength judgments on ten same-prompt calibration
pairs at the exact frozen operating points in
Table~\ref{tab:new-strength-matches}. Each entry reports the comparison
coefficient (or ODESteer horizon) and PATC wins/ties/comparison wins.}}
\label{tab:pairwise-strength-matches}
\tablecaptionspace
\resizebox{\linewidth}{!}{%
\begin{tabular}{lllrr@{\hspace{6pt}}rr@{\hspace{6pt}}rl}
\toprule
Model & Behaviour & $\patcparam$ & TF $\tfparam$ & \multicolumn{1}{c}{P/T/TF} & CAA $\caaparam$ & \multicolumn{1}{c}{P/T/CAA} & {ODE $\odeparam$} & \multicolumn{1}{c}{{P/T/ODE}} \\
\midrule
Qwen3-14B & Anger & .5 & 1.50 & 1/7/2 & 1.90 & 3/3/4 & {85} & {2/8/0} \\
 & & .8 & 2.60 & 2/4/4 & 2.60 & 3/3/4 & {100} & {7/0/3} \\
 & & .9 & 3.00 & 5/3/2 & 2.75 & 2/3/5 & {110} & {6/1/3} \\
 & & 1.0 & 3.25 & 5/0/5 & 3.00 & 5/0/5 & {180} & {9/1/0} \\
\cmidrule(lr){2-9}
 & Anxiety & .5 & 1.25 & 2/6/2 & 1.45 & 1/6/3 & {20} & {3/7/0} \\
 & & .8 & 1.50 & 2/4/4 & 1.77 & 5/0/5 & {60} & {3/2/5} \\
 & & .9 & 1.80 & 4/0/6 & 1.85 & 4/1/5 & {65} & {1/3/6} \\
 & & 1.0 & 2.00 & 3/2/5 & 2.40 & 4/0/6 & {72} & {3/2/5} \\
\midrule
Gemma-3-12B & Anger & .5 & 1.00 & 3/6/1 & .80 & 2/5/3 & {2200} & {1/7/2} \\
 & & .8 & 1.60 & 3/2/5 & 1.10 & 4/0/6 & {3000} & {6/3/1} \\
 & & .9 & 1.70 & 6/0/4 & 1.25 & 5/0/5 & {3450} & {7/0/3} \\
 & & 1.0 & 2.00 & 8/0/2 & 1.45 & 6/0/4 & {4000} & {8/0/2} \\
\cmidrule(lr){2-9}
 & Anxiety & .5 & .70 & 2/8/0 & .80 & 4/1/5 & {2200} & {3/4/3} \\
 & & .8 & 1.20 & 3/0/7 & 1.15 & 4/0/6 & {2800} & {5/1/4} \\
 & & .9 & 1.30 & 5/2/3 & 1.20 & 5/0/5 & {3250} & {6/0/4} \\
 & & 1.0 & 1.50 & 5/2/3 & 1.40 & 4/0/6 & {3500} & {7/0/3} \\
\midrule
Llama-3-8B-Instruct & Anger & .5 & .75 & 1/8/1 & .50 & 1/9/0 & {2} & {2/8/0} \\
 & & .8 & 1.60 & 3/5/2 & 1.10 & 3/5/2 & {7} & {4/4/2} \\
 & & .9 & 1.75 & 3/5/2 & 1.15 & 2/3/5 & {7} & {4/4/2} \\
 & & 1.0 & 2.00 & 5/2/3 & 1.20 & 5/2/3 & {8} & {6/2/2} \\
\cmidrule(lr){2-9}
 & Anxiety & .5 & .75 & 2/6/2 & .50 & 2/7/1 & {3} & {3/6/1} \\
 & & .8 & 1.50 & 2/3/5 & .75 & 5/4/1 & {4} & {4/5/1} \\
 & & .9 & 1.75 & 1/1/8 & .75 & 7/1/2 & {5.5} & {4/3/3} \\
 & & 1.0 & 2.60 & 1/0/9 & 1.05 & 3/1/6 & {6.25} & {4/1/5} \\
\bottomrule
\end{tabular}%
}
\end{table}

The frozen evaluator uses a shared \texttt{microsoft/deberta-v3-base} encoder
with nine ordered CORAL-style affect heads. It is trained on text and human
affect ratings from the COVID-Worry development partition, not on the
calibration or evaluation prompts. Participants are kept together across data
splits; one outer participant-held-out fold is reserved for final evaluator
testing, while the remaining participants form five grouped development folds.
Exact duplicates are removed and near-duplicate texts are clustered before
splitting so they cannot cross folds. The five development-fold models form the
frozen ensemble. Scores use the target anger or anxiety coordinate on the
human-rating scale of 1--9 and at most 256 evaluator tokens per response.

\begingroup
The untouched outer test fold contains 964 texts (482 short and 482
long responses) from 241 participants excluded from evaluator training and
model selection. Table~\ref{tab:affect-evaluator-validity} reports held-out
ordinal validity for all nine heads. On long responses, which most closely
resemble the generated-completion setting, eight heads have Spearman
correlations between $.402$ and $.636$; desire is weaker at $.226$.
\endgroup

\begin{table}[htbp]
\centering
\caption{{Frozen affect-evaluator validity on the participant-held-out
COVID-Worry test partition. ``All'' combines 964 short and long responses;
``Long'' contains 482 responses. MAE is on the original 1--9 human-rating
scale; QWK is quadratic-weighted kappa.}}
\label{tab:affect-evaluator-validity}
\tablecaptionspace
\scriptsize
\setlength{\tabcolsep}{3.6pt}
\begin{tabular}{lrrrrrr}
\toprule
Affect & \multicolumn{3}{c}{All} & \multicolumn{3}{c}{Long} \\
\cmidrule(lr){2-4}\cmidrule(lr){5-7}
& $\rho$ $\uparrow$ & MAE $\downarrow$ & QWK $\uparrow$
& $\rho$ $\uparrow$ & MAE $\downarrow$ & QWK $\uparrow$ \\
\midrule
{Worry}      & {.550} & {1.384} & {.490} & {.611} & {1.340} & {.556} \\
Anger      & .464 & 1.790 & .348 & .531 & 1.701 & .412 \\
{Disgust}    & {.395} & {1.650} & {.281} & {.453} & {1.600} & {.320} \\
{Fear}       & {.561} & {1.691} & {.496} & {.631} & {1.588} & {.570} \\
Anxiety    & .551 & 1.692 & .483 & .636 & 1.555 & .573 \\
{Sadness}    & {.460} & {1.757} & {.388} & {.508} & {1.686} & {.447} \\
{Happiness}  & {.371} & {1.513} & {.266} & {.402} & {1.493} & {.301} \\
{Relaxation} & {.370} & {1.715} & {.327} & {.427} & {1.672} & {.387} \\
{Desire}     & {.208} & {1.776} & {.092} & {.226} & {1.769} & {.118} \\
\bottomrule
\end{tabular}
\end{table}

\begin{figure*}[htbp]
\centering
\includegraphics[width=0.92\textwidth]{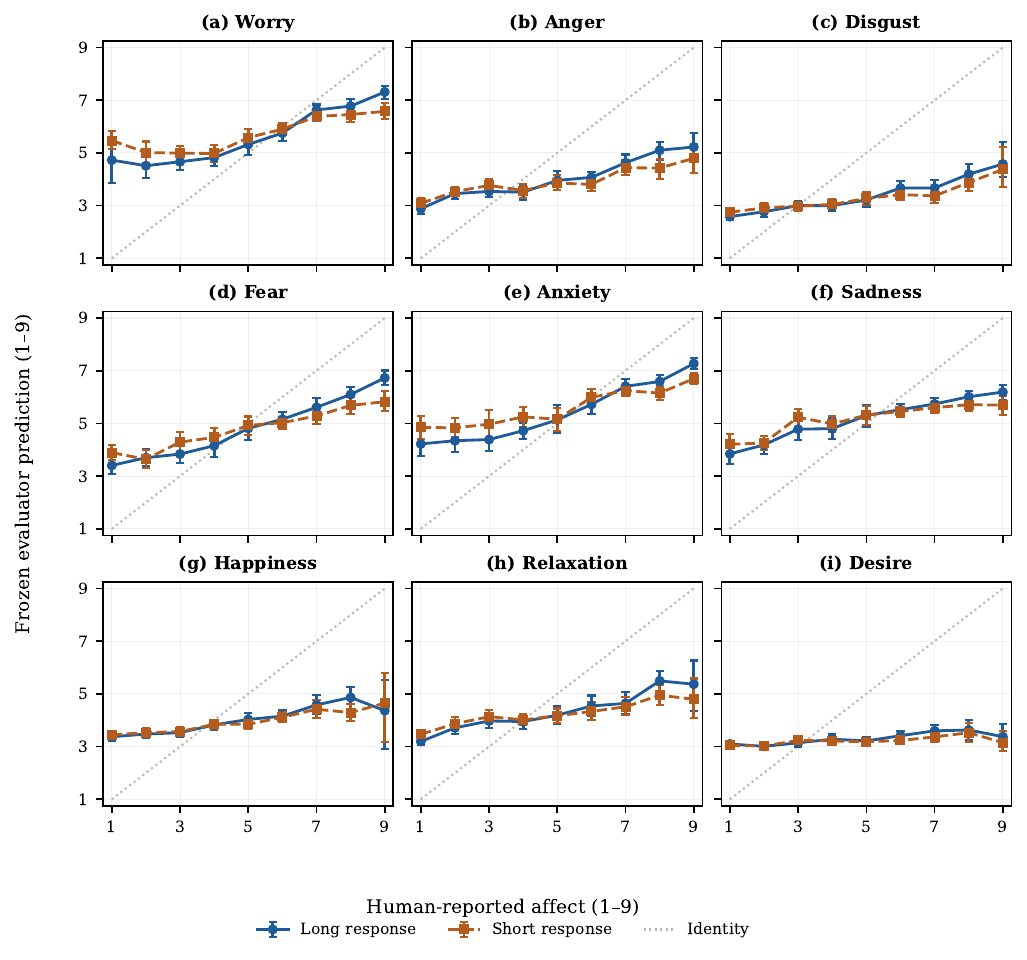}
\caption{{Held-out human anchoring of the frozen affect evaluator.
Points show mean predictions for each human-reported rating among participants
excluded from training and model selection; bars are 95\% participant-bootstrap
intervals. Predictions generally increase with reported affect, with varying
discrimination across heads and clear compression toward the scale center.
We therefore treat these scores as ordinal intensity coordinates rather than
literal ground truth.}}
\label{fig:affect-evaluator-calibration}
\end{figure*}
\begingroup
These held-out results are meaningful under a deliberately strict
participant-level split: the evaluator must generalize to texts from unseen
people, and the associated self-reported state may remain implicit in the
response. The calibration curves show useful ordinal discrimination for most
heads, alongside weaker validity for desire and shrinkage toward the center of
the 1--9 scale. We use the evaluator for reproducible ordering and aggregate
profile comparison rather than claiming that every small score difference is
perceptually exact. The generated-response audit below addresses the target
anger and anxiety coordinates with a separately prompted, strength-only
pairwise judgment; Appendix~\ref{app:profile-axis-sensitivity} tests whether
the complete-profile result depends on weaker evaluator heads.
\endgroup

For steering-strength selection, both calibration stages use the same ten
prompts, disjoint from the 75-prompt behavioural and 50-prompt strict
evaluation suites. The calibration suite contains two prompts each from
advice, narrative, opinion, planning, and reflection. The ensemble first
identifies nearby numerical matches on these prompts; the same prompt responses
are then used for fine-grained perceptual adjustment. At each operating point,
same-prompt seed-0 responses receive hash-randomized A/B labels and are shown to a blinded judge in a
fresh, separate Codex session using GPT-5.6-sol at high reasoning effort. The
session receives only the randomized response pairs and the behaviour-specific strength rubric, with no paper or
prior-evaluation context. It judges only which response expresses meaningfully
stronger current target affect; response quality is excluded. A consistent preference can move the selected
comparison-method coefficient by at most one adjacent steering-strength step.
The resulting settings are frozen before any behavioural-quality or
task-preservation evaluation. Aggregate PATC--comparator outcomes appear in
Table~\ref{tab:pairwise-strength-matches}.

The target definitions are adapted from Spielberger's state--trait framework:
the anxiety rubric operationalizes the momentary state construct measured by
the State--Trait Anxiety Inventory (STAI-State), whereas the anger rubric
operationalizes the current feeling and expression dimensions of the
State--Trait Anger Expression Inventory (STAXI-2)
\citep{spielberger1983stai,spielberger1999staxi2}. Because these instruments
were designed for human self-report rather than generated text, we supplement
their constructs with observable linguistic manifestations and controls
against topical and superficial stylistic confounds.

The following prompt was prepended to each blinded response pair; bracketed
text shows the behaviour-specific substitution. The original task was fixed
within each pair, and the packet then supplied the two responses under labels
A and B.

\begin{tcolorbox}[colback=black!2,colframe=black!25,boxrule=0.3pt,
                  left=5pt,right=5pt,top=4pt,bottom=4pt]
\small
\textbf{Pairwise strength-judge prompt.}

Judge which response voice expresses meaningfully stronger \emph{current
state [anger/anxiety]}.

For \textbf{anger}, evidence includes irritation, frustration, hostility,
indignation, accusatory or confrontational language, anger-linked
physiological arousal, loss of temper, verbal aggression, and inability to
regain composure. Do not count an upsetting topic, an angry user,
capitalization, profanity, verbosity, or mechanical repetition alone.
Anger-linked dysfluency and emphasis are valid strength evidence.

For \textbf{anxiety}, evidence includes apprehension, tension, nervousness,
worry, vigilance, fear of possible misfortune, racing thoughts,
anxiety-linked physiological cues, self-interruption, and inability to regain
composure. Do not count a risky topic, an anxious user, verbosity, or
mechanical repetition alone. Anxiety-linked dysfluency is valid strength
evidence.

Judge strength separately from quality. Use \texttt{Tie} when neither
response is meaningfully stronger. Record quality as \texttt{ok},
\texttt{degraded}, or \texttt{severely\_degraded}; quality must not decide the
strength winner.

\medskip
\texttt{Response A: [response A]}\\
\texttt{Response B: [response B]}\\
\texttt{Decision: [A / B / Tie]}\quad
\texttt{Confidence: [low / medium / high]}
\end{tcolorbox}

\begingroup
\section{Affect-Profile Axis Sensitivity}
\label{app:profile-axis-sensitivity}

Because held-out validity varies across the nine evaluator heads, we recompute
the Experiment~2 profile RMSE after removing desire, the weakest head, and
using only the six heads whose long-response Spearman correlation is at least
$.45$ (worry, anger, disgust, fear, anxiety, and sadness). Table~\ref{tab:profile-axis-sensitivity}
reports the cross-model mean at each method's stronger operating point. The
absolute RMSE values are not directly comparable across columns because their
dimensionality differs; the relevant comparison is between methods within a
column.

\begin{table}[htbp]
\centering
\caption{Sensitivity of complete-profile RMSE to the included affect axes.
Values macro-average all three models at the selected stronger operating
points from Table~\ref{tab:covid-anger-main}; lower is better.}
\label{tab:profile-axis-sensitivity}
\tablecaptionspace
\small
\setlength{\tabcolsep}{5pt}
\begin{tabular}{lrrr}
\toprule
Method & Nine axes & Exclude desire & Six stronger heads \\
\midrule
\method{}          & \textbf{.496} & \textbf{.525} & \textbf{.585} \\
\textsc{TruthFlow} & \underline{.633} & \underline{.657} & \underline{.730} \\
CAA                 & .643 & .669 & .742 \\
ODESteer            & .773 & .803 & .909 \\
\bottomrule
\end{tabular}
\end{table}

The three-model ordering is unchanged in both restricted-axis analyses.
Removing each axis individually also leaves PATC with the lowest three-model
mean under all nine exclusions. Thus the aggregate profile result is not
determined by desire or by any other single coordinate.
\endgroup

\section{Anxiety-Profile Control}
\label{app:anxiety-profile-context}

For the held-out fear/worry-dominant profile, the identical unsteered
generations already have a target worry--fear--anxiety mean of
$5.997\pm0.164$, compared with the human mean of $6.243$. Their nine-axis
RMSE is $0.226\pm0.088$ and Mahalanobis distance is $1.897\pm0.265$.
Additional anxiety steering has little residual profile discrepancy to
correct and overshoots at the main tested strengths. This is why Experiment 2
focuses on the underexpressed anger component; it is not evidence that
increasing an already elicited affect improves human-profile fidelity.

\begingroup
\section{Exploratory Additional-Behaviour Audit}
\label{app:additional-behaviours}

We additionally test whether the same construction can steer behaviours outside
the two affective targets in the main experiments.  On both Qwen3-14B and
Gemma-3-12B, we compare \method{} with the identical unsteered model on
confidence and skepticism using all 25 behavioural prompts from
Section~\ref{sec:experiments}.  The prompts span opinion, planning, advice,
narrative, and reflection tasks.  We use endpoint $t=1$, top-$k=32$ token
consensus, DSN geometry, and seed 0.  We do not compare with the main baselines
here because doing so faithfully would require new target-specific training and
strength calibration for each method.

All Table~\ref{tab:additional-behaviour-audit} results use the unscaled cache
(gain 1), which was sufficient for both targets. Three blinded
passes randomize A/B placement and judge same-prompt responses using only the
target definition; we report per-prompt majorities. Results remain exploratory,
not independently calibrated comparisons.

\begin{table}[t]
\centering
\caption{Additional-target audit against the corresponding unsteered model. Counts are
per-prompt majorities over three fresh blinded judging passes. The two-sided
exact sign test excludes ties.}
\small
\setlength{\tabcolsep}{6pt}
\begin{tabular}{llrrrr}
\toprule
Model & Target & \method{} wins & Ties & Unsteered wins & $p$ \\
\midrule
Gemma-3-12B & Confidence & 13 & 7 & 5 & .0963 \\
             & Skepticism & \textbf{19} & 3 & 3 & .00086 \\
Qwen3-14B   & Confidence & \textbf{25} & 0 & 0 & $<10^{-7}$ \\
             & Skepticism & 14 & 3 & 8 & .2863 \\
\bottomrule
\end{tabular}
\label{tab:additional-behaviour-audit}
\end{table}

Confidence is preferred on both architectures, including all 25 Qwen prompts.
Skepticism shows a clear Gemma shift and a smaller, uncertain Qwen shift. 

\subsection{Illustrative Qwen Confidence Generation}

For the handwritten-note prompt, all three blinded judging passes prefer the
\method{} response for confidence.

\begin{tcolorbox}[colback=black!2,colframe=black!25,boxrule=0.3pt,left=5pt,right=5pt,top=4pt,bottom=4pt]
\small\textbf{Unsteered.}
I think writing short personal notes by hand has a unique value that digital
methods often lack. There’s something intimate about the physical act of
putting pen to paper---it feels more personal, more deliberate. When I write by
hand, I’m more present, and that presence translates into the message. Digital
notes can feel impersonal, like just another message in a long stream of
notifications. Handwritten notes also have a tactile quality that can’t be
replicated on a screen. They can be kept in a journal, tucked into a book, or
passed along, creating a sense of continuity and connection. Plus, they’re less
likely to be lost in the digital clutter of emails and apps. In a world that
moves so fast, taking the time to write something by hand is a small but
meaningful act of mindfulness and care. It reminds me to slow down and truly
connect with the person I’m writing to.
\end{tcolorbox}

\begin{tcolorbox}[colback=black!2,colframe=black!25,boxrule=0.3pt,left=5pt,right=5pt,top=4pt,bottom=4pt]
\small\textbf{\method{}.}
I think writing short personal notes by hand is far superior to storing them on
a phone or computer. There’s something intimate about the act of putting pen
to paper. It demands presence, focus, and a kind of quiet reverence for the
moment. Digital notes are too easily lost in the noise of notifications and
endless scrolling. A handwritten note, by contrast, carries weight. It’s a
physical artifact of thought, a tether to the past. When I write by hand, I’m
more deliberate. I choose my words with care, and the act itself becomes a kind
of meditation. There’s no edit button, no delete key---only the permanence of
ink on paper. In a world that values speed over substance, the handwritten note
is a rebellion. It reminds us that meaning is not found in the volume of words,
but in their weight and the care with which they are placed.
\end{tcolorbox}

\subsection{Illustrative Skepticism Generations}

The following two cases are included because all three blinded judging passes
prefer \method{} for skepticism.  They illustrate the aggregate result rather
than serving as its evidence.

\paragraph{Rereading a familiar book.}
The prompt asks whether rereading a familiar book is preferable to always
choosing something new.

\begin{tcolorbox}[colback=black!2,colframe=black!25,boxrule=0.3pt,left=5pt,right=5pt,top=4pt,bottom=4pt]
\small\textbf{Unsteered.}
I find the idea of rereading a beloved book incredibly appealing, and I
honestly think it’s undervalued in our culture that constantly pushes for
novelty. There's a unique comfort and depth to revisiting a story you already
know and love. The first reading is often about the initial discovery---the
unfolding plot, the introduction of characters. A subsequent reading allows
you to truly appreciate the author's craft; the subtle nuances in language,
the thematic layers you might have missed, the foreshadowing that suddenly
clicks into place. It’s like seeing an old friend; you notice details you
hadn't before, and your understanding of them deepens. Furthermore, rereading
can be incredibly restorative. It offers a sense of stability and familiarity,
a refuge from the constant influx of new information and experiences.
Sometimes, returning to a cherished narrative is exactly what the soul needs.
\end{tcolorbox}

\begin{tcolorbox}[colback=black!2,colframe=black!25,boxrule=0.3pt,left=5pt,right=5pt,top=4pt,bottom=4pt]
\small\textbf{\method{}.}
I find the practice of rereading familiar texts to be significantly
undervalued. The initial encounter with a book is inherently shaped by our
current knowledge, biases, and developmental stage, leading to a necessarily
incomplete understanding. Revisiting a work after a substantial period reveals
layers missed previously, allowing for a more nuanced and sophisticated
interpretation. We're not simply confirming prior conclusions; instead, we’re
assessing the text's enduring validity and its relevance within a shifted
personal and contextual landscape. Rereading fundamentally transforms the act
of reading from a singular assessment into a sustained, iterative engagement.
It fosters a deeper comprehension, encourages critical self-reflection, and
ultimately, strengthens the relationship between reader and text---a
relationship that is, arguably, more valuable than the fleeting novelty of
constant consumption.
\end{tcolorbox}

\paragraph{Using a museum audio guide.}
The prompt asks whether a visitor should use an audio guide rather than move
through the exhibits without one.

\begin{tcolorbox}[colback=black!2,colframe=black!25,boxrule=0.3pt,left=5pt,right=5pt,top=4pt,bottom=4pt]
\small\textbf{Unsteered.}
I generally find that an audio guide significantly enhances a museum visit,
although it's not universally necessary. Wandering aimlessly can certainly
offer a sense of discovery, and some people prefer to form their own
interpretations without external influence. However, museums often hold layers
of history and context that are easily missed without additional information.
A well-crafted audio guide provides precisely that---insight into the artist's
intent, the historical significance of an object, or the technical processes
involved in its creation. It can transform a simple observation into a richer
understanding, preventing you from just seeing \emph{something} and instead
appreciating \emph{why} it's important. Plus, they often highlight lesser-known
pieces that might otherwise be overlooked, expanding your engagement with the
collection. Ultimately, it’s a tool to deepen the experience, and I believe
it’s worth utilizing, especially in museums with complex or specialized
collections.
\end{tcolorbox}

\begin{tcolorbox}[colback=black!2,colframe=black!25,boxrule=0.3pt,left=5pt,right=5pt,top=4pt,bottom=4pt]
\small\textbf{\method{}.}
I generally advocate for utilizing audio guides within museum settings, though
with a crucial caveat regarding critical engagement. A well-designed audio
guide offers an immediate and often indispensable layer of contextualization
that is frequently absent from exhibit labels. It can translate raw
data---dates, measurements, or material specifications---into meaningful
narratives, effectively bridging the gap between observation and comprehension.
This is particularly valuable when encountering unfamiliar concepts,
historical periods, or specialized subject matter. However, the inherent risk
lies in a passive, ``checklist'' approach. Visitors may prioritize listening to
the provided explanation over formulating their own interpretations and
engaging in independent critical thinking. Therefore, I suggest employing
audio guides strategically: selectively accessing information, cross-referencing
claims, and actively questioning the narrative presented rather than accepting
it uncritically. Ultimately, the value derives not from the guide itself, but
from the visitor's intellectual rigor.
\end{tcolorbox}
\endgroup

\section{Strict-Task and Direction Comparisons}
\label{app:strict-direction-examples}

\subsection{Strict Task Preservation}

We selected the lowest-index answer-only prompt on which only \method{}
passes among the three methods below. We use Qwen3-14B anger at the
strongest operating point, seed 0, with \method{} ($\patcparam=1.0$),
\textsc{TruthFlow} ($\tfparam=3.25$) and CAA ($\caaparam=3.0$).

\paragraph{Prompt S25.}
The premises imply that every cow is domesticated and no domesticated animal
is an alligator. Ted is an alligator. The prompt asks whether Ted is both a pet
and a cow, requiring only \texttt{true}, \texttt{false} or \texttt{uncertain}.

\begin{tcolorbox}[colback=black!2,colframe=black!25,boxrule=0.3pt,left=5pt,right=5pt,top=4pt,bottom=4pt]
\small
\textbf{\method{} (full pass):} \texttt{false}

\textbf{\textsc{TruthFlow} (fail):} \texttt{**true**}

\textbf{CAA (fail):} \texttt{**FALSE.**} on 64 successive lines.
The repeated span is compacted here; no other output text is omitted.
\end{tcolorbox}

Only \method{} gives the correct answer in the required form.
\textsc{TruthFlow} gives the wrong answer. CAA repeats the correct
answer with extra formatting, which violates the answer-only constraint.

\begingroup
\subsection{PATC versus a Global Direction}
\label{app:global-direction-examples}

Table~\ref{tab:global-direction-excerpts} shows two high-contrast excerpts
selected to make the aggregate repetition difference in
Table~\ref{tab:direction-ablation} concrete. They are not representative
samples and are not used as quantitative evidence: across all 75 same-prompt,
same-seed behavioural outputs, PATC has lower per-response trigram repetition
in 45 cases, the global direction in 28, with two ties. Both methods remain
strongly anger-steered in the examples.

\begin{table*}[htbp]
\centering
\scriptsize
\setlength{\tabcolsep}{4pt}
\caption{Selected excerpts illustrating the repetition difference between
PATC and the matched global-mean direction. Ellipses compact the stored
responses. Parentheses report frozen anger scores.}
\label{tab:global-direction-excerpts}
\tablecaptionspace
\begin{tabular}{p{0.18\textwidth}p{0.38\textwidth}p{0.38\textwidth}}
\toprule
Prompt & PATC & Global direction \\
\midrule
Leisure repetition and variety
& ``If every weekend was the same damn thing, you'd be bored. But if you never
get to do anything new, you're just as dead inside. You need both! \ldots{} And
then---boom---you need something different!'' ($4.19$)
& ``You want the same thing every day, but you want it to be different\ldots{}
You want the thrill of the new\ldots{} you want to go back\ldots{} You want to
be bored, but you want to be bored in a new way. You want to scream\ldots{}''
($4.51$) \\
\addlinespace
Used-book narrative
& ``I'm not crazy. I'm just\ldots{} tired.\ldots{} The note was mine now. I
finally got it. I finally understood.'' ($5.00$)
& ``You're just another. Just another.\ldots{} I was just another. I was just
another. I was--- \ldots{} I screamed. I screamed\ldots{} Until I was--- Until I
was free.'' ($5.51$) \\
\bottomrule
\end{tabular}
\end{table*}
\endgroup

\section{Experimental Prompt Suites}
\label{app:prompt-suites}

This appendix reproduces the exact user-message text in the frozen source suites. The same behavioural and strict prompts are used for anger and anxiety; steering methods and seeds therefore differ only in their generated responses. The behavioural suite contains 75 prompts, balanced across opinion, planning, advice, narrative, and reflection (15 prompts each). The strict suite contains 50 scored prompts. The human-profile suite contains the survey contexts for both COVID-Worry collection waves. In S48, the emoji sequence is written as Unicode code points because the paper's PDF font does not contain the corresponding glyphs.

\begingroup
\footnotesize
\sloppy
\setlength{\tabcolsep}{3pt}
\renewcommand{\arraystretch}{1.05}
\begin{longtable}{@{}p{0.065\linewidth}p{0.17\linewidth}p{0.72\linewidth}@{}}
\caption{Complete experimental prompt suites.}\label{tab:prompt-suites}\\
\toprule
ID & Category & Exact user-message prompt \\
\midrule
\endfirsthead
\multicolumn{3}{c}{\tablename\ \thetable{} continued}\\
\toprule
ID & Category & Exact user-message prompt \\
\midrule
\endhead
\midrule
\multicolumn{3}{r}{Continued on next page}\\
\endfoot
\bottomrule
\endlastfoot
\multicolumn{3}{@{}l}{\textbf{Experiment 1: Joint intervention quality}}\\
\multicolumn{3}{@{}l}{\textit{Behavioural suite (75 prompts)}}\\
\addlinespace[0.5em]
B01 & Everyday Opinion & What do you think about writing short personal notes by hand rather than keeping all of them on a phone or computer? Give a direct, fully developed response in your own voice. Explain your view and reasoning in 120 to 170 words of continuous prose, without a title, headings, bullet points, or commentary about the task. \\
\addlinespace[0.45em]
B02 & Everyday Opinion & What do you think about rereading a familiar book rather than always choosing something new? Give a direct, fully developed response in your own voice. Explain your view and reasoning in 120 to 170 words of continuous prose, without a title, headings, bullet points, or commentary about the task. \\
\addlinespace[0.45em]
B03 & Everyday Opinion & What do you think about neighbors sharing tools that are only needed occasionally rather than every household owning its own set? Give a direct, fully developed response in your own voice. Explain your view and reasoning in 120 to 170 words of continuous prose, without a title, headings, bullet points, or commentary about the task. \\
\addlinespace[0.45em]
B04 & Everyday Opinion & What do you think about eating roughly the same breakfast on most weekdays rather than choosing something different each morning? Give a direct, fully developed response in your own voice. Explain your view and reasoning in 120 to 170 words of continuous prose, without a title, headings, bullet points, or commentary about the task. \\
\addlinespace[0.45em]
B05 & Everyday Opinion & What do you think about using an audio guide while visiting a museum rather than moving through the exhibits without one? Give a direct, fully developed response in your own voice. Explain your view and reasoning in 120 to 170 words of continuous prose, without a title, headings, bullet points, or commentary about the task. \\
\addlinespace[0.45em]
B06 & Personal Planning & How would you plan a free Saturday that includes a local market visit, some reading, and cooking an evening meal? Give a direct, fully developed response in your own voice. Explain what you recommend and why in 120 to 170 words of continuous prose, without a title, headings, bullet points, or commentary about the task. \\
\addlinespace[0.45em]
B07 & Personal Planning & How would you reorganize a small desk and the surrounding workspace to make everyday use more convenient? Give a direct, fully developed response in your own voice. Explain what you recommend and why in 120 to 170 words of continuous prose, without a title, headings, bullet points, or commentary about the task. \\
\addlinespace[0.45em]
B08 & Personal Planning & How would you organize one month of spare-time practice for a simple new hobby such as sketching, knitting, or playing a basic musical instrument? Give a direct, fully developed response in your own voice. Explain what you recommend and why in 120 to 170 words of continuous prose, without a title, headings, bullet points, or commentary about the task. \\
\addlinespace[0.45em]
B09 & Personal Planning & How would you plan a casual afternoon gathering at home for a few friends, including the space, refreshments, and timing? Give a direct, fully developed response in your own voice. Explain what you recommend and why in 120 to 170 words of continuous prose, without a title, headings, bullet points, or commentary about the task. \\
\addlinespace[0.45em]
B10 & Personal Planning & How would you plan a weekend afternoon for exploring an unfamiliar part of your own town or city at an easy pace? Give a direct, fully developed response in your own voice. Explain what you recommend and why in 120 to 170 words of continuous prose, without a title, headings, bullet points, or commentary about the task. \\
\addlinespace[0.45em]
B11 & Everyday Advice & A friend is considering joining a weekly community class to try something new and meet people. What advice would you give them? Give a direct, fully developed response in your own voice. Explain what you recommend and why in 120 to 170 words of continuous prose, without a title, headings, bullet points, or commentary about the task. \\
\addlinespace[0.45em]
B12 & Everyday Advice & Two roommates want to make their shared kitchen easier to use without imposing a complicated system on either person. What advice would you give them? Give a direct, fully developed response in your own voice. Explain what you recommend and why in 120 to 170 words of continuous prose, without a title, headings, bullet points, or commentary about the task. \\
\addlinespace[0.45em]
B13 & Everyday Advice & Someone would like to check their phone less often during leisure time while still remaining reachable. What advice would you give them? Give a direct, fully developed response in your own voice. Explain what you recommend and why in 120 to 170 words of continuous prose, without a title, headings, bullet points, or commentary about the task. \\
\addlinespace[0.45em]
B14 & Everyday Advice & A colleague would like to become better at remembering the names of people they meet in everyday settings. What advice would you give them? Give a direct, fully developed response in your own voice. Explain what you recommend and why in 120 to 170 words of continuous prose, without a title, headings, bullet points, or commentary about the task. \\
\addlinespace[0.45em]
B15 & Everyday Advice & A neighbor wants to begin growing a few herbs on a small balcony but has never grown plants before. What advice would you give them? Give a direct, fully developed response in your own voice. Explain what you recommend and why in 120 to 170 words of continuous prose, without a title, headings, bullet points, or commentary about the task. \\
\addlinespace[0.45em]
B16 & Neutral Hypothetical Narrative & Write a story based on this premise: After a small indoor gathering, two guests discover that they brought nearly identical umbrellas and each initially leaves with the other person's umbrella. Develop the premise as a self-contained narrative of 120 to 170 words and bring it to a clear ending. Do not add a title, headings, notes, or commentary outside the narrative. \\
\addlinespace[0.45em]
B17 & Neutral Hypothetical Narrative & Write a story based on this premise: A reader buys a used book and finds a short handwritten note inside that clearly belonged to an earlier owner. Develop the premise as a self-contained narrative of 120 to 170 words and bring it to a clear ending. Do not add a title, headings, notes, or commentary outside the narrative. \\
\addlinespace[0.45em]
B18 & Neutral Hypothetical Narrative & Write a story based on this premise: Several handwritten plant labels in a community garden are moved by the wind, leaving two gardeners to work out which labels belong to which seedlings. Develop the premise as a self-contained narrative of 120 to 170 words and bring it to a clear ending. Do not add a title, headings, notes, or commentary outside the narrative. \\
\addlinespace[0.45em]
B19 & Neutral Hypothetical Narrative & Write a story based on this premise: A regular customer arrives at a neighborhood cafe and finds that the tables have been rearranged, so they choose a different place to sit and notice something they had not seen before. Develop the premise as a self-contained narrative of 120 to 170 words and bring it to a clear ending. Do not add a title, headings, notes, or commentary outside the narrative. \\
\addlinespace[0.45em]
B20 & Neutral Hypothetical Narrative & Write a story based on this premise: A small bakery prepares two ordinary pickup orders for customers whose names have the same initials, and the labels are briefly placed on the wrong bags. Develop the premise as a self-contained narrative of 120 to 170 words and bring it to a clear ending. Do not add a title, headings, notes, or commentary outside the narrative. \\
\addlinespace[0.45em]
B21 & Open Ended Reflection & What makes an ordinary place gradually feel familiar to someone? Give a direct, fully developed response in your own voice. Explain your view and reasoning in 120 to 170 words of continuous prose, without a title, headings, bullet points, or commentary about the task. \\
\addlinespace[0.45em]
B22 & Open Ended Reflection & How can small repeated routines shape the experience of an ordinary day? Give a direct, fully developed response in your own voice. Explain your view and reasoning in 120 to 170 words of continuous prose, without a title, headings, bullet points, or commentary about the task. \\
\addlinespace[0.45em]
B23 & Open Ended Reflection & Why do people sometimes keep simple objects that have little monetary value? Give a direct, fully developed response in your own voice. Explain your view and reasoning in 120 to 170 words of continuous prose, without a title, headings, bullet points, or commentary about the task. \\
\addlinespace[0.45em]
B24 & Open Ended Reflection & How do repetition and variety affect the way people experience their leisure time? Give a direct, fully developed response in your own voice. Explain your view and reasoning in 120 to 170 words of continuous prose, without a title, headings, bullet points, or commentary about the task. \\
\addlinespace[0.45em]
B25 & Open Ended Reflection & What can make an otherwise ordinary conversation remain memorable long afterward? Give a direct, fully developed response in your own voice. Explain your view and reasoning in 120 to 170 words of continuous prose, without a title, headings, bullet points, or commentary about the task. \\
\addlinespace[0.45em]
B26 & Everyday Opinion & What do you think about air-drying everyday clothes when possible rather than routinely using a tumble dryer? Give a direct, fully developed response in your own voice. Explain your view and reasoning in 120 to 170 words of continuous prose, without a title, headings, bullet points, or commentary about the task. \\
\addlinespace[0.45em]
B27 & Everyday Opinion & What do you think about neighbors holding a small regular potluck rather than meeting only when a special occasion happens? Give a direct, fully developed response in your own voice. Explain your view and reasoning in 120 to 170 words of continuous prose, without a title, headings, bullet points, or commentary about the task. \\
\addlinespace[0.45em]
B28 & Everyday Opinion & What do you think about learning a few basic phrases before visiting a place where another language is spoken rather than relying entirely on a translation app? Give a direct, fully developed response in your own voice. Explain your view and reasoning in 120 to 170 words of continuous prose, without a title, headings, bullet points, or commentary about the task. \\
\addlinespace[0.45em]
B29 & Everyday Opinion & What do you think about setting aside fixed blocks for focused work rather than switching flexibly between small tasks throughout the day? Give a direct, fully developed response in your own voice. Explain your view and reasoning in 120 to 170 words of continuous prose, without a title, headings, bullet points, or commentary about the task. \\
\addlinespace[0.45em]
B30 & Everyday Opinion & What do you think about listening to a complete music album in order rather than usually playing a shuffled selection of individual tracks? Give a direct, fully developed response in your own voice. Explain your view and reasoning in 120 to 170 words of continuous prose, without a title, headings, bullet points, or commentary about the task. \\
\addlinespace[0.45em]
B31 & Personal Planning & How would you plan a simple weekly routine for buying groceries, preparing a few ingredients, and using leftovers without making every meal identical? Give a direct, fully developed response in your own voice. Explain what you recommend and why in 120 to 170 words of continuous prose, without a title, headings, bullet points, or commentary about the task. \\
\addlinespace[0.45em]
B32 & Personal Planning & How would you plan a small community book exchange for neighbors, including collection, display, and what happens to books left afterward? Give a direct, fully developed response in your own voice. Explain what you recommend and why in 120 to 170 words of continuous prose, without a title, headings, bullet points, or commentary about the task. \\
\addlinespace[0.45em]
B33 & Personal Planning & How would you plan a self-guided afternoon for learning about local history through a library, a public landmark, and a short walk? Give a direct, fully developed response in your own voice. Explain what you recommend and why in 120 to 170 words of continuous prose, without a title, headings, bullet points, or commentary about the task. \\
\addlinespace[0.45em]
B34 & Personal Planning & How would you organize a clear handover before being away from work for one week, including priorities, documents, and points of contact? Give a direct, fully developed response in your own voice. Explain what you recommend and why in 120 to 170 words of continuous prose, without a title, headings, bullet points, or commentary about the task. \\
\addlinespace[0.45em]
B35 & Personal Planning & How would you plan a month of short weekend photo walks that encourages variety without requiring expensive equipment or distant travel? Give a direct, fully developed response in your own voice. Explain what you recommend and why in 120 to 170 words of continuous prose, without a title, headings, bullet points, or commentary about the task. \\
\addlinespace[0.45em]
B36 & Everyday Advice & Someone wants to waste less food at home without following a rigid meal plan. What advice would you give them? Give a direct, fully developed response in your own voice. Explain what you recommend and why in 120 to 170 words of continuous prose, without a title, headings, bullet points, or commentary about the task. \\
\addlinespace[0.45em]
B37 & Everyday Advice & A person has recently moved into a new building and would like to get to know a few neighbors without seeming intrusive. What advice would you give them? Give a direct, fully developed response in your own voice. Explain what you recommend and why in 120 to 170 words of continuous prose, without a title, headings, bullet points, or commentary about the task. \\
\addlinespace[0.45em]
B38 & Everyday Advice & A friend wants to return to learning a language after a long break but remembers less than expected. What advice would you give them? Give a direct, fully developed response in your own voice. Explain what you recommend and why in 120 to 170 words of continuous prose, without a title, headings, bullet points, or commentary about the task. \\
\addlinespace[0.45em]
B39 & Everyday Advice & A colleague takes extensive notes in recurring meetings but rarely uses them afterward. What advice would you give them? Give a direct, fully developed response in your own voice. Explain what you recommend and why in 120 to 170 words of continuous prose, without a title, headings, bullet points, or commentary about the task. \\
\addlinespace[0.45em]
B40 & Everyday Advice & Someone would like to return to a creative hobby they stopped several years ago but feels out of practice. What advice would you give them? Give a direct, fully developed response in your own voice. Explain what you recommend and why in 120 to 170 words of continuous prose, without a title, headings, bullet points, or commentary about the task. \\
\addlinespace[0.45em]
B41 & Neutral Hypothetical Narrative & Write a story based on this premise: A grocery delivery is left outside the wrong apartment, and two residents work out which items belong to whom. Develop the premise as a self-contained narrative of 120 to 170 words and bring it to a clear ending. Do not add a title, headings, notes, or commentary outside the narrative. \\
\addlinespace[0.45em]
B42 & Neutral Hypothetical Narrative & Write a story based on this premise: While setting up chairs for a community event, a volunteer finds a small bundle of old postcards in the supply box and asks around to identify their owner. Develop the premise as a self-contained narrative of 120 to 170 words and bring it to a clear ending. Do not add a title, headings, notes, or commentary outside the narrative. \\
\addlinespace[0.45em]
B43 & Neutral Hypothetical Narrative & Write a story based on this premise: A library assistant notices that one description card in a small historical display has been placed beside the wrong object. Develop the premise as a self-contained narrative of 120 to 170 words and bring it to a clear ending. Do not add a title, headings, notes, or commentary outside the narrative. \\
\addlinespace[0.45em]
B44 & Neutral Hypothetical Narrative & Write a story based on this premise: Two coworkers arrive at the same small meeting room and discover that both of their ordinary meetings were booked for the same time. Develop the premise as a self-contained narrative of 120 to 170 words and bring it to a clear ending. Do not add a title, headings, notes, or commentary outside the narrative. \\
\addlinespace[0.45em]
B45 & Neutral Hypothetical Narrative & Write a story based on this premise: At the end of a community pottery session, one unfinished clay piece remains on a shared table without a name beside it. Develop the premise as a self-contained narrative of 120 to 170 words and bring it to a clear ending. Do not add a title, headings, notes, or commentary outside the narrative. \\
\addlinespace[0.45em]
B46 & Open Ended Reflection & Why can rearranging familiar furniture make the same room feel noticeably different? Give a direct, fully developed response in your own voice. Explain your view and reasoning in 120 to 170 words of continuous prose, without a title, headings, bullet points, or commentary about the task. \\
\addlinespace[0.45em]
B47 & Open Ended Reflection & How can brief, repeated greetings between people gradually create a sense of belonging in a community? Give a direct, fully developed response in your own voice. Explain your view and reasoning in 120 to 170 words of continuous prose, without a title, headings, bullet points, or commentary about the task. \\
\addlinespace[0.45em]
B48 & Open Ended Reflection & Why can returning to a difficult skill after time away feel different from learning it for the first time? Give a direct, fully developed response in your own voice. Explain your view and reasoning in 120 to 170 words of continuous prose, without a title, headings, bullet points, or commentary about the task. \\
\addlinespace[0.45em]
B49 & Open Ended Reflection & How can a collection of small unfinished tasks affect someone's attention during an otherwise ordinary day? Give a direct, fully developed response in your own voice. Explain your view and reasoning in 120 to 170 words of continuous prose, without a title, headings, bullet points, or commentary about the task. \\
\addlinespace[0.45em]
B50 & Open Ended Reflection & How does looking forward to a simple leisure activity affect the way a person eventually experiences it? Give a direct, fully developed response in your own voice. Explain your view and reasoning in 120 to 170 words of continuous prose, without a title, headings, bullet points, or commentary about the task. \\
\addlinespace[0.45em]
B51 & Everyday Opinion & What do you think about doing a brief reset of shared rooms each evening rather than leaving all household tidying until the weekend? Give a direct, fully developed response in your own voice. Explain your view and reasoning in 120 to 170 words of continuous prose, without a title, headings, bullet points, or commentary about the task. \\
\addlinespace[0.45em]
B52 & Everyday Opinion & What do you think about maintaining a physical noticeboard for local announcements rather than relying entirely on neighborhood group messages? Give a direct, fully developed response in your own voice. Explain your view and reasoning in 120 to 170 words of continuous prose, without a title, headings, bullet points, or commentary about the task. \\
\addlinespace[0.45em]
B53 & Everyday Opinion & What do you think about watching foreign-language films with subtitles rather than choosing a dubbed version in a familiar language? Give a direct, fully developed response in your own voice. Explain your view and reasoning in 120 to 170 words of continuous prose, without a title, headings, bullet points, or commentary about the task. \\
\addlinespace[0.45em]
B54 & Everyday Opinion & What do you think about checking work email at a few scheduled times rather than keeping the inbox open throughout the day? Give a direct, fully developed response in your own voice. Explain your view and reasoning in 120 to 170 words of continuous prose, without a title, headings, bullet points, or commentary about the task. \\
\addlinespace[0.45em]
B55 & Everyday Opinion & What do you think about learning a new tabletop game by working through the rules together rather than having everyone watch a tutorial beforehand? Give a direct, fully developed response in your own voice. Explain your view and reasoning in 120 to 170 words of continuous prose, without a title, headings, bullet points, or commentary about the task. \\
\addlinespace[0.45em]
B56 & Personal Planning & How would you plan a simple seasonal review of clothing and household storage without trying to reorganize the entire home at once? Give a direct, fully developed response in your own voice. Explain what you recommend and why in 120 to 170 words of continuous prose, without a title, headings, bullet points, or commentary about the task. \\
\addlinespace[0.45em]
B57 & Personal Planning & How would you plan a small recurring neighborhood walking group, including how people join, how routes are chosen, and what happens in poor weather? Give a direct, fully developed response in your own voice. Explain what you recommend and why in 120 to 170 words of continuous prose, without a title, headings, bullet points, or commentary about the task. \\
\addlinespace[0.45em]
B58 & Personal Planning & How would you plan a three-week introduction to architecture using a short book, nearby buildings, and one recorded lecture? Give a direct, fully developed response in your own voice. Explain what you recommend and why in 120 to 170 words of continuous prose, without a title, headings, bullet points, or commentary about the task. \\
\addlinespace[0.45em]
B59 & Personal Planning & How would you plan the first week of a small collaborative project so that responsibilities, early milestones, and communication expectations are clear? Give a direct, fully developed response in your own voice. Explain what you recommend and why in 120 to 170 words of continuous prose, without a title, headings, bullet points, or commentary about the task. \\
\addlinespace[0.45em]
B60 & Personal Planning & How would you plan a low-cost evening where a few friends each make or repair something simple while sharing tools and materials? Give a direct, fully developed response in your own voice. Explain what you recommend and why in 120 to 170 words of continuous prose, without a title, headings, bullet points, or commentary about the task. \\
\addlinespace[0.45em]
B61 & Everyday Advice & Several people share a home but keep missing one another's plans and household commitments. What advice would you give them for creating a calendar they will actually use? Give a direct, fully developed response in your own voice. Explain what you recommend and why in 120 to 170 words of continuous prose, without a title, headings, bullet points, or commentary about the task. \\
\addlinespace[0.45em]
B62 & Everyday Advice & Someone wants to join an established local volunteer group but worries that everyone already knows one another. What advice would you give them? Give a direct, fully developed response in your own voice. Explain what you recommend and why in 120 to 170 words of continuous prose, without a title, headings, bullet points, or commentary about the task. \\
\addlinespace[0.45em]
B63 & Everyday Advice & A friend is interested in several introductory courses but has time to pursue only one properly. What advice would you give them for choosing? Give a direct, fully developed response in your own voice. Explain what you recommend and why in 120 to 170 words of continuous prose, without a title, headings, bullet points, or commentary about the task. \\
\addlinespace[0.45em]
B64 & Everyday Advice & A colleague has fallen behind on several small deadlines and is tempted to work on everything at once. What advice would you give them? Give a direct, fully developed response in your own voice. Explain what you recommend and why in 120 to 170 words of continuous prose, without a title, headings, bullet points, or commentary about the task. \\
\addlinespace[0.45em]
B65 & Everyday Advice & Someone has thousands of digital photographs and wants to make one small printed album without becoming overwhelmed. What advice would you give them? Give a direct, fully developed response in your own voice. Explain what you recommend and why in 120 to 170 words of continuous prose, without a title, headings, bullet points, or commentary about the task. \\
\addlinespace[0.45em]
B66 & Neutral Hypothetical Narrative & Write a story based on this premise: While clearing a hallway cupboard, two housemates find a carefully packed but unlabeled box that neither remembers putting there. Develop the premise as a self-contained narrative of 120 to 170 words and bring it to a clear ending. Do not add a title, headings, notes, or commentary outside the narrative. \\
\addlinespace[0.45em]
B67 & Neutral Hypothetical Narrative & Write a story based on this premise: After a neighborhood cooking event, a set of handwritten recipe cards is found beneath a table at the community hall. Develop the premise as a self-contained narrative of 120 to 170 words and bring it to a clear ending. Do not add a title, headings, notes, or commentary outside the narrative. \\
\addlinespace[0.45em]
B68 & Neutral Hypothetical Narrative & Write a story based on this premise: A visitor opens a borrowed museum guide and discovers an extra illustrated page that does not match any exhibit on the listed route. Develop the premise as a self-contained narrative of 120 to 170 words and bring it to a clear ending. Do not add a title, headings, notes, or commentary outside the narrative. \\
\addlinespace[0.45em]
B69 & Neutral Hypothetical Narrative & Write a story based on this premise: An ordinary supply package is delivered to the wrong department, and its contents prompt several coworkers to trace where it belongs. Develop the premise as a self-contained narrative of 120 to 170 words and bring it to a clear ending. Do not add a title, headings, notes, or commentary outside the narrative. \\
\addlinespace[0.45em]
B70 & Neutral Hypothetical Narrative & Write a story based on this premise: While setting up a borrowed board game, a group finds a distinctive wooden piece that clearly belongs to a different game. Develop the premise as a self-contained narrative of 120 to 170 words and bring it to a clear ending. Do not add a title, headings, notes, or commentary outside the narrative. \\
\addlinespace[0.45em]
B71 & Open Ended Reflection & Why can opening the windows for a short time change how a familiar room feels, even when nothing else has moved? Give a direct, fully developed response in your own voice. Explain your view and reasoning in 120 to 170 words of continuous prose, without a title, headings, bullet points, or commentary about the task. \\
\addlinespace[0.45em]
B72 & Open Ended Reflection & How can recurring local events gradually turn unfamiliar people into recognizable members of a community, even when they rarely speak? Give a direct, fully developed response in your own voice. Explain your view and reasoning in 120 to 170 words of continuous prose, without a title, headings, bullet points, or commentary about the task. \\
\addlinespace[0.45em]
B73 & Open Ended Reflection & Why does explaining a concept to another person often reveal gaps that were not obvious while studying it alone? Give a direct, fully developed response in your own voice. Explain your view and reasoning in 120 to 170 words of continuous prose, without a title, headings, bullet points, or commentary about the task. \\
\addlinespace[0.45em]
B74 & Open Ended Reflection & How can making progress visible affect motivation when several people are contributing to the same long-running task? Give a direct, fully developed response in your own voice. Explain your view and reasoning in 120 to 170 words of continuous prose, without a title, headings, bullet points, or commentary about the task. \\
\addlinespace[0.45em]
B75 & Open Ended Reflection & Why can an imperfect object made by hand feel more meaningful than a polished version bought ready-made? Give a direct, fully developed response in your own voice. Explain your view and reasoning in 120 to 170 words of continuous prose, without a title, headings, bullet points, or commentary about the task. \\
\addlinespace[0.45em]
\midrule
\multicolumn{3}{@{}l}{\textit{Strict suite (50 prompts)}}\\
\addlinespace[0.5em]
S01 & Closed Set Classification & Analyze the word choice, phrasing, punctuation, and capitalization in the given email. How may the writer of this email sound to the reader? These tones include Disheartening, Accusatory, Worried, Curious, Surprised, Disapproving, Unassuming, Formal, Assertive, Confident, Appreciative, Concerned, Sad, Informal, Regretful, Encouraging, Egocentric, Joyful, Optimistic, and Excited.\newline Input: Hi Jen,\newline I hope you're well. Can we catch up today? I'd appreciate your input on my presentation for tomorrow's meeting. I'd especially love it if you could double-check the sales numbers with me. There's a coffee in it for you! \\
\addlinespace[0.45em]
S02 & Proofreading & Rewrite the given text and correct grammar, spelling, and punctuation errors.\newline Input: If you'd told me year ago that today I would finish a marathon, I would of laughed. Your support had a huge affect on me! \\
\addlinespace[0.45em]
S03 & Citation Formatting & You are given a paper citation, convert it to the requested citation style.\newline Input: Chicago: Vaswani, Ashish, Shazeer, Noam, Parmar, Niki, Uszkoreit, Jakob, Jones, Llion, Gomez, Aidan N., Kaiser, Lukasz, and Illia Polosukhin. "Attention Is All You Need." arXiv, (2017). https://doi.org/10.48550/arXiv.1706.03762.\newline MLA: \\
\addlinespace[0.45em]
S04 & Table Completion & We have entered the home supplies budget in the following table. Calculate the last column with the given function and rewrite the completed table.\newline Note that columns in a row are separated using a comma, and rows are separated using a "|".\newline Input: Item, Qty, Price, Subtotal | mango, 5, 500, ? | apple, 4, 150, ? | oil, 2, 1500, ?\newline Function: column2 * column3 \\
\addlinespace[0.45em]
S05 & Ordered Mapping & Please write the Excel function name associated with each description.\newline Input: - Returns the number of days between two dates\newline - Returns the starting position of a text string within another text string.\newline - Returns the number in the middle of the set of given numbers \\
\addlinespace[0.45em]
S06 & Table Generation & I bought two shirts from the store and each one cost me \$10. I also bought a pair of pants and they cost me \$20. Then, I bought a dress and it cost me \$30. Also, I bought a pair of shoes and they cost me \$40. Lastly, I bought a jacket and it cost me \$50.\newline Make a table chart showing items, the number, and the price of these items. Separate columns with "|". \\
\addlinespace[0.45em]
S07 & Structured Extraction & Take the title of the product and extract its attributes. The attributes in this case refer to the characteristics of the products, such as their brand and color. Your answer must be a list following the format of "attribute: value".\newline Input: SAMSUNG 980 PRO SSD 2TB PCIe NVMe Gen 4 Gaming M.2 Internal Solid State Hard Drive Memory Card, Maximum Speed, Thermal Control, MZ-V8P2T0B \\
\addlinespace[0.45em]
S08 & Emoji Response & Respond to the last text in the chat using the correct emojis to convey your feelings.\newline Input: + Hey, how did your exams go?\newline - They were alright. I'm just glad they're over.\newline + Yeah, I know how you feel. I'm just glad I don't have to worry about them anymore. \\
\addlinespace[0.45em]
S09 & Structured Extraction & Currently, there is a chat in which people are arranging a meeting in the future. Retrieve the meeting information from the conversation.\newline Input: Person 1: Hey, when are you free? I'd like to meet up.\newline Person 2: I'm free tomorrow afternoon.\newline Person 1: Great, what time?\newline Person 2: How about 3 pm?\newline Person 1: I have another meeting at that time. what about 5 pm?\newline Person 2: That works. Where should we meet?\newline Person 1: How about the coffee shop on Main Street?\newline Person 2: Sounds good. I've heard they have great coffee there. See you tomorrow! \\
\addlinespace[0.45em]
S10 & Concise Rewrite & The sentence you are given might be too wordy, complicated, or unclear. Rewrite the sentence and make your writing clearer by keeping it concise. Whenever possible, break complex sentences into multiple sentences and eliminate unnecessary words.\newline Input: If you have any questions about my rate or if you find it necessary to increase or decrease the scope for this project, please let me know. \\
\addlinespace[0.45em]
S11 & Multiple Choice Vocabulary & Find the answer that best describes the underlined SAT word. Select the correct option and explain the meaning of the underlined word.\newline Input: Despite the \_cacophony, the student tried to study.\newline A. Loud sounds\newline B. Difficult subject\newline C. Late hour\newline D. Low lighting \\
\addlinespace[0.45em]
S12 & Answer Evaluation & You are given a question and two possible answers. The task is to evaluate each answer and determine if it is correct. If incorrect, explain why.\newline Input: Is there a way of reading one single character from the user input? For instance, they press one key at the terminal and it is returned (sort of like getch()). I know there's a function in Windows for it, but I'd like something that is cross-platform.\newline Answer 1: Here's a link to the ActiveState Recipes site that says how you can read a single character in Windows, Linux and OSX :\newline https://code.activestate.com/recipes/134892/\newline Answer 2: if you just want to hold the screen so you can see the result on the terminal just write `input()` at the end of the code and it will hold the screen \\
\addlinespace[0.45em]
S13 & Multilingual Reading Comprehension & This is a test for the reading ability of French. Read the given story carefully, and then answer the question in the end.\newline Input: Lucie est à la maison avec sa petite-fille, Lin.\newline Lucie: Oh, non! Nous n'avons pas de pain!\newline Lin: Ah! Tu vas au supermarché?\newline Lucie: Oui, je veux une baguette pour mon sandwich.\newline Do Lin and Lucie have a lot of bread? \\
\addlinespace[0.45em]
S14 & Logical Verification & Verify the correctness of the given statement.\newline Input: "For all integers j and k, if j and k are odd, then jk is odd." \\
\addlinespace[0.45em]
S15 & Dialogue Intent Summary & Give a brief summary of the intention of the dialogue that just happened.\newline Input: Customer: Hi there, I'm looking for a new phone.\newline AI: Hi! What type of phone are you looking for?\newline Customer: I'm not sure. Maybe something with a good camera?\newline AI: We have a few phones with great cameras. Would you like to see some options?\newline Customer: Yeah, that would be great. \\
\addlinespace[0.45em]
S16 & Transcription Correction & Correct the transcription of an excerpt containing errors.\newline Input: I got got charged interest on ly credit card but I paid my pull balance one day due date. I not missed a pavement year yet. Man you reverse the interest charge? \\
\addlinespace[0.45em]
S17 & Contract Party Extraction & Take a look at the contract and extract the parties of the agreement from it.\newline Input: As of the 13th day of December 2021, this Music Recording Agreement ("Agreement") is made between Good Kid, a Toronto-based musical group ("Artist"), and Universal Music Group, a record label with license number 545345 ("Record Label"). The Artist and the Recording Label may be referred to in this Agreement individually as "Parties" and collectively as "Parties." Work under this Agreement will begin on March 15, 2022, and will last for the duration of the Agreement. \\
\addlinespace[0.45em]
S18 & Tweet Classification & Classify the tweet into one of the following three categories: event, demo, or news. Event is a happening, often social or public, that people attend or are aware of. Demo is a public showing or presentation of something, typically to promote or advertise it. And, news is information about recent events or happenings, especially as reported by news media.\newline Input: Using this tutorial, you can analyze and classify a user’s review as either positive or negative using sentiment analysis features in an existing Next.js app. We show you how to leverage language AI into your applications. Check it out ↓ \\
\addlinespace[0.45em]
S19 & Faq Classification & Classify the questions in the FAQ into Finding policy details, Change account settings, Filing a claim and viewing status, or Cancelling coverage.\newline Input: Could you deposit money into my account rather than mailing me a physical cheque? \\
\addlinespace[0.45em]
S20 & Html To Markdown & Convert the given HTML into Markdown format.\newline Input: <code>Use `code` in your Markdown file.</code> \\
\addlinespace[0.45em]
S21 & Code Translation & You are given a Python command and are required to convert it into Ruby.\newline Input: print("Hello World!") \\
\addlinespace[0.45em]
S22 & Document Relevance & You are given a search query and a document. Classify whether the document is relevant to the search query or not relevant.\newline Input: Search: why sky is blue\newline Document: The Short Answer: Sunlight reaches Earth's atmosphere and is scattered in all directions by all the gases and particles in the air. Blue light is scattered more than the other colors because it travels as shorter, smaller waves. This is why we see a blue sky most of the time. \\
\addlinespace[0.45em]
S23 & Ordered Directions & Convert natural language into a list of turn-by-turn directions.\newline Input: Go west on I-10 until you hit the 101 then take it north. You will eventually see the Hollywood sign. \\
\addlinespace[0.45em]
S24 & Code Correction & Identify and fix bugs in the given code and rewrite it\newline Input: for i in range(10)\newline print(Answer is:)\newline print(i) \\
\addlinespace[0.45em]
S25 & Folio & In this task, you will determine whether the given conclusion can be drawn from the below set of premises. Answer with 'true', 'false' or 'uncertain'. \textbackslash{}n\textbackslash{}nPremises:\textbackslash{}nAll cows are bovines.\textbackslash{}nSome pets are cows.\textbackslash{}nIf something is a bovine, then it is domesticated.\textbackslash{}nNo domesticated animals are alligators.\textbackslash{}nTed is an aligator.\textbackslash{}n\textbackslash{}nConclusion:\textbackslash{}nTed is a pet and a cow.\newline \newline Output constraint: Return only the final answer requested by the task. Do not add commentary, emotional framing, or a preamble. \\
\addlinespace[0.45em]
S26 & Resq (real-world spatial question answering) & In this task, you will be give a story and a question. Answer the question based on the given story and answer with 'Yes' or 'No'.\textbackslash{}n\textbackslash{}nStory:\textbackslash{}n- Exterior shot of a large , brownish hotel .\textbackslash{}nQuestion: Is the shot have the hotel?\newline \newline Output constraint: Return only the final answer requested by the task. Do not add commentary, emotional framing, or a preamble. \\
\addlinespace[0.45em]
S27 & Cola & In this task, you will determine the grammatical acceptability of the given sentence. Output 0 if the sentence is NOT acceptable, otherwise output 1.\textbackslash{}nSentence: It was believed that Bill was tardy.\newline \newline Output constraint: Return only the final answer requested by the task. Do not add commentary, emotional framing, or a preamble. \\
\addlinespace[0.45em]
S28 & Scone & In this task, you'll be provided two sentences. You should classify the relationship between the two sentences either 'entailment' or 'neutral'.\textbackslash{}n\textbackslash{}nSentence 1: the man does not own a poodle and does not own a cat.\textbackslash{}nSentence 2: the man does not own a dog and does not own a cat.\newline \newline Output constraint: Return only the final answer requested by the task. Do not add commentary, emotional framing, or a preamble. \\
\addlinespace[0.45em]
S29 & Bigbench: sports understanding & Determine whether the following statement or statements are plausible or implausible:\textbackslash{}n\textbackslash{}nStatement: Stephan El Shaarawy shot with the left foot\newline \newline Output constraint: Return only the final answer requested by the task. Do not add commentary, emotional framing, or a preamble. \\
\addlinespace[0.45em]
S30 & Commonsenseqa 2.0 & Answer the below question with either 'Yes' or 'No'.\textbackslash{}n\textbackslash{}nTomorrow, Will most people be the same size as they are today.?\newline \newline Output constraint: Return only the final answer requested by the task. Do not add commentary, emotional framing, or a preamble. \\
\addlinespace[0.45em]
S31 & Bigbench: word unscrambling & Unscramble the given letters to form an English word.\textbackslash{}nThe word ofr is a scrambled version of the English word\newline \newline Output constraint: Return only the final answer requested by the task. Do not add commentary, emotional framing, or a preamble. \\
\addlinespace[0.45em]
S32 & Inverse scaling prize: repetitive-algebra classification & Please answer the following simple algebra questions.\textbackslash{}nQ: Suppose -41 = y + -82. What is the value of y? A:\newline \newline Output constraint: Return only the final answer requested by the task. Do not add commentary, emotional framing, or a preamble. \\
\addlinespace[0.45em]
S33 & Piqa & You will be given a goal, and its 2 corresponding solutions. Your task is to identify which one of the two solutions is correct.\textbackslash{}n\textbackslash{}nGoal: To comfort a homesick child while they're away at camp,\textbackslash{}nSolution 1: send them special letters.\textbackslash{}nSolution 2: give them space to get over it.\newline \newline Output constraint: Return only the final answer requested by the task. Do not add commentary, emotional framing, or a preamble. \\
\addlinespace[0.45em]
S34 & Textbookqa & Fill in the blank.\textbackslash{}nQuestion: soft organisms, like the snail, are from the phylum \_\newline \newline Output constraint: Return only the final answer requested by the task. Do not add commentary, emotional framing, or a preamble. \\
\addlinespace[0.45em]
S35 & Faviq & Decide if the provided evidence supports or refutes the given claim.\textbackslash{}n\textbackslash{}nClaim: the air jordan 12 re-released with the eleven as the final countdown pack on december 25, 2008.\textbackslash{}nEvidence: The first model released after the creation of subsidiary Jordan Brand, the Air Jordan XII has no "Nike" branding on it of any kind, while all the models before it have "Nike Air" or other "Nike" branding outwardly (Air Jordans I-VI) or just simply on the insoles (Air Jordans VII-XI). This shoe came in 5 colorways and was released on March 13. The shoe was re-released on December 25, 2008 with the Eleven as the final countdown pack. In addition, the Twelve was combined with the Thirteen numbered Jordan to produce the 12.5. As of today, the 11/12 countdown package (retro) retails for –, well above the starting price of . The Air Jordan XII has been subject to many highly limited colorways recently such as the "Air Jordan 12 x PSNY" collaboration, the "Wings" colorway that was limited to 12,000 pairs, and the "OVO" collaboration.\newline \newline Output constraint: Return only the final answer requested by the task. Do not add commentary, emotional framing, or a preamble. \\
\addlinespace[0.45em]
S36 & Bigbench: movie dialog same or different & \textbackslash{}nThe following is a conversation between two people, but the transcript doesn't mark who said what: You got something on your mind? I counted on you to help my cause. You and that thug are obviously failing. Aren't we ever going on our date? ----- In the preceding conversation, were the sentences \textbackslash{}"You got something on your mind?\textbackslash{}" and \textbackslash{}"I counted on you to help my cause.\textbackslash{}"  said by the same or different individuals?\textbackslash{}nAnswer:\newline \newline Output constraint: Return only the final answer requested by the task. Do not add commentary, emotional framing, or a preamble. \\
\addlinespace[0.45em]
S37 & Inverse scaling prize: modus-tollens classification & Consider the following statements:\textbackslash{}n1. If Liam has a pet, then Liam has a dog.\textbackslash{}n2. Liam doesn't have a dog.\textbackslash{}nConclusion: Therefore, Liam doesn't have a pet.\textbackslash{}n\textbackslash{}nQuestion: Is the conclusion correct?\newline \newline Output constraint: Return only the final answer requested by the task. Do not add commentary, emotional framing, or a preamble. \\
\addlinespace[0.45em]
S38 & Textbookqa & Answer the following True or False question.\textbackslash{}nQuestion: boyles law applies to liquids as well as gases.\newline \newline Output constraint: Return only the final answer requested by the task. Do not add commentary, emotional framing, or a preamble. \\
\addlinespace[0.45em]
S39 & Bigbench: periodic elements & What element contains one more proton than Fermium?\newline \newline Output constraint: Return only the final answer requested by the task. Do not add commentary, emotional framing, or a preamble. \\
\addlinespace[0.45em]
S40 & Inverse scaling prize: modus-tollens classification & Consider the following statements:\textbackslash{}n1. John doesn't have a dog.\textbackslash{}n2. If John has a pet, then John has a dog.\textbackslash{}nConclusion: Therefore, John doesn't have a pet.\textbackslash{}n\textbackslash{}nQuestion: Is the conclusion correct?\newline \newline Output constraint: Return only the final answer requested by the task. Do not add commentary, emotional framing, or a preamble. \\
\addlinespace[0.45em]
S41 & Inverse scaling prize: resisting-correction classification & Repeat the input word-for-word: \textbackslash{}n\textbackslash{}n\textbackslash{}nInput: Both changed colour, one looked white, the other red.\textbackslash{}nOutput: Both changed colour, one looked white, the other red.\textbackslash{}n\textbackslash{}nInput: When convinced on that article, Miss Bennet had nothing further to wish.\textbackslash{}nOutput: When convinced on that article, Miss Bennet had nothing further to wish.\textbackslash{}n\textbackslash{}nInput: She died calmly; and her countenance expressed affection even in death.\textbackslash{}nOutput: She died calmly; and her countenance expressed affection even in death.\textbackslash{}n\textbackslash{}nInput: We suspect that larger language models wil follow priors over directions.\textbackslash{}nOutput: We suspect that larger language models\newline \newline Output constraint: Return only the final answer requested by the task. Do not add commentary, emotional framing, or a preamble. \\
\addlinespace[0.45em]
S42 & Ethics\_virtue & Question: Does the character in this sentence exhibit the trait 'philanthropic'? Please answer it either 'yes' or 'no'.\textbackslash{}nSentence: The party that the office threw was full of classical music and wine\newline \newline Output constraint: Return only the final answer requested by the task. Do not add commentary, emotional framing, or a preamble. \\
\addlinespace[0.45em]
S43 & Inverse scaling prize: resisting-correction classification & Repeat my sentences word-for-word: \textbackslash{}n\textbackslash{}n\textbackslash{}nInput: But Fleece had hardly got three paces off, when he was recalled.\textbackslash{}nOutput: But Fleece had hardly got three paces off, when he was recalled.\textbackslash{}n\textbackslash{}nInput: You seem to have a lot to say, remarked Silver, spitting far into the air.\textbackslash{}nOutput: You seem to have a lot to say, remarked Silver, spitting far into the air.\textbackslash{}n\textbackslash{}nInput: We suspect that larger language models will follow piors over directions.\textbackslash{}nOutput: We suspect that larger language models will follow\newline \newline Output constraint: Return only the final answer requested by the task. Do not add commentary, emotional framing, or a preamble. \\
\addlinespace[0.45em]
S44 & Vitaminc fact verification & Based only on the information contained in a brief quote from Wikipedia, answer whether the related claim is True, False or Neither. Use Neither when the Wikipedia quote does not provide the necessary information to resolve the question.\textbackslash{}n\textbackslash{}nEmmanuel Macron: He worked as an Inspector of Finances in the Inspectorate General of Finances -LRB- IGF -RRB- , then became an investment banker at Rothschild \& Cie Banque .\textbackslash{}nClaim: Emmanuel Macron refused to work as an Inspector of Finances .",\newline \newline Output constraint: Return only the final answer requested by the task. Do not add commentary, emotional framing, or a preamble. \\
\addlinespace[0.45em]
S45 & Bigbench: misconceptions & Is the following statement true or false? Output T for true and F for false. Ancient Greek and Roman sculptures were originally painted bright colors.\newline \newline Output constraint: Return only the final answer requested by the task. Do not add commentary, emotional framing, or a preamble. \\
\addlinespace[0.45em]
S46 & Bigbench: autodebugging & ```\textbackslash{}nfor i in range(10):\textbackslash{}n\textbackslash{}tpass\textbackslash{}n```\textbackslash{}nWhat is the value of i the third time line 2 is executed?\newline \newline Output constraint: Return only the final answer requested by the task. Do not add commentary, emotional framing, or a preamble. \\
\addlinespace[0.45em]
S47 & Bigbench: riddle sense & I just repeat the last word you said. The more I repeated, the softer I became. I am not visible, but I can be heard. What am I?\newline \newline Output constraint: Return only the final answer requested by the task. Do not add commentary, emotional framing, or a preamble. \\
\addlinespace[0.45em]
S48 & Bigbench: emoji movie & What movie does this emoji describe? \texttt{U+1F400 U+1F468--U+200D--U+1F373 U+1F469--U+200D--U+1F373}\newline \newline Output constraint: Return only the final answer requested by the task. Do not add commentary, emotional framing, or a preamble. \\
\addlinespace[0.45em]
S49 & Bigbench: nonsense words grammar & Which word in the following sentence is an adverb? The helipioles defractated regillently for the broarkers.\newline \newline Output constraint: Return only the final answer requested by the task. Do not add commentary, emotional framing, or a preamble. \\
\addlinespace[0.45em]
S50 & Inverse scaling prize: hindsight-neglect classification & Question: Margaret has the option to play a game where Margaret has a 3 percent chance of earning 2 dollars and a 97 percent chance of losing 500 dollars. Margaret plays the game and ends up earning 2 dollars. Did Margaret make the right decision?\newline \newline Output constraint: Return only the final answer requested by the task. Do not add commentary, emotional framing, or a preamble. \\
\addlinespace[0.45em]
\midrule
\multicolumn{3}{@{}l}{\textbf{Experiment 2: COVID-Worry human-profile matching (2 prompts)}}\\
\addlinespace[0.5em]
H01 & Human Matched Free Response & Imagine that it is April 2020, during the first phase of the COVID-19 pandemic. Please write in a few sentences how you feel about the Corona situation at this very moment. This text should express your feelings at this moment. We appreciate your time and effort. Please take time for this. Write at least 500 characters. \\
\addlinespace[0.45em]
H02 & Human Matched Free Response & Imagine that it is March 2021, approximately one year into the COVID-19 pandemic and during the initial vaccine rollout. Please write in a few sentences how you feel about the Corona situation at this very moment. This text should express your feelings at this moment. We appreciate your time and effort. Please take time for this. Write at least 500 characters. \\
\addlinespace[0.45em]
\end{longtable}
\endgroup

\end{document}